\documentclass{article}
\usepackage{iclr2027_conference,times}
\iclrfinalcopy

\usepackage{xcolor}
\definecolor{iclrblue}{rgb}{0.0,0.0,0.55}
\usepackage[utf8]{inputenc}
\usepackage[T1]{fontenc}
\usepackage{algorithm}
\usepackage{algpseudocode}
\usepackage{float}
\usepackage[colorlinks,citecolor=iclrblue,linkcolor=iclrblue,urlcolor=iclrblue]{hyperref}
\hypersetup{hypertexnames=false}
\usepackage{url}
\usepackage{booktabs}
\usepackage{array}
\usepackage{longtable}
\usepackage{amsfonts}
\usepackage{amssymb}
\usepackage{nicefrac}
\usepackage{microtype}
\usepackage{xcolor}
\usepackage{amsmath}
\usepackage{amsthm}
\usepackage{natbib}
\usepackage{graphicx}
\usepackage{tikz}
\usetikzlibrary{positioning,arrows.meta,calc,fit,backgrounds,decorations.pathreplacing}
\usepackage{placeins}
\IfFileExists{needspace.sty}{\usepackage{needspace}}{\providecommand{\Needspace}[1]{}} %
\graphicspath{{figures_rev/}{figures/}{./}}

\title{Bad Outcomes Need Not Mean Bad Actions:\\
Counterfactually Verified Pain Memory for Policy Optimization}

\author{%
Haochen Ye$^{1,*,\dagger}$ \quad
Boyu Sun$^{2,*,\dagger}$ \quad
Wen Shuai$^{3,\dagger}$ \quad
Yamin Wang$^{4,\ddagger}$ \quad
Ziliang Shen$^{4,\ddagger}$ \\
$^{1}$Harvard University \quad $^{2}$Shanghai University of Finance and Economics \\
$^{3}$University of Waterloo \quad $^{4}$Turing Private Fund Management (Hainan) Co., Ltd.
}

\providecommand{\R}{\mathbb{R}}

\newtheorem{theorem}{Theorem}
\newtheorem{proposition}{Proposition}
\newtheorem{lemma}{Lemma}

\newtheorem{remark}{Remark}
\newtheorem{corollary}{Corollary}
\newtheorem*{theoremfull}{Theorem~\ref{thm:tail-instance}, full statement}

\newcommand{\E}{\mathbb{E}}

\newcommand{\IS}{\mathrm{IS}}
\newcommand{\CVaR}{\mathrm{CVaR}}
\newcommand{\router}{\pi_R}
\newcommand{\Dk}{D_k}
\newcommand{\Ck}{C_k}
\newcommand{\tape}{\omega}
\newcommand{\mem}{\mathcal{M}}
\newcommand{\chA}{\mathrm{A}}
\newcommand{\chP}{\mathrm{P}}
\newcommand{\gA}{g_{\chA}}
\newcommand{\gP}{g_{\chP}}

\begin{document}

\maketitle
{\makeatletter\renewcommand{\@makefntext}[1]{\noindent#1}\makeatother\renewcommand{\thefootnote}{}\footnotetext{\raggedright$^{*}$Equal contribution. $^{\dagger}$This work was done during an internship at Turing Private Fund Management (Hainan) Co., Ltd. $^{\ddagger}$Corresponding~authors.}}

\begin{abstract}
Bad outcomes do not always mean bad actions. Policy-gradient methods update policies using advantage estimates and TD errors, while failure-memory approaches often retain experiences based on observed failures or their severity. When exogenous randomness dominates the effects of individual actions, these signals can mistake bad luck for poor decisions, while later policy updates can erase useful lessons from rare but consequential events. We propose \emph{PAIN-PPO}, a two-channel framework built on Proximal Policy Optimization (PPO). The Advantage channel learns from current rollouts, while the Pain channel retains only corrections verified through counterfactual replay, without modifying rewards or advantage estimates. For a candidate failure, we intervene on the executed action and replay the episode in closed loop under the same recorded conditions. A correction enters memory only if the alternative action improves the outcome. Its influence grows when the same corrective direction recurs across distinct realizations. Each stored lesson defines a local, revisable, one-sided retention constraint whose gradient is combined with the PPO gradient only when needed to resist forgetting. We evaluate PAIN-PPO in both controlled simulations and real-world financial markets. In simulation, PAIN-PPO distinguishes actionable policy errors from adverse outcomes driven by exogenous randomness, and its gains largely disappear when counterfactual verification is removed, while selective admission further filters corrections that do not recur consistently. On held-out financial market data, PAIN-PPO demonstrates promising lower-tail risk performance under the prescribed mean-cost budget. Together, these results show that counterfactually verified memory can improve tail-sensitive policy learning by retaining rare but actionable corrections without conflating unfavorable outcomes with poor decisions.
\end{abstract}

\section{Introduction}
\label{sec:intro}

A reinforcement learning agent learns from the outcomes of its actions. In policy-gradient methods every return in a batch enters the update, so a severe outcome pushes the policy away from whatever preceded it. In many environments, however, most of what happens to an agent is not caused by its behavior: a market crash moves the cost of an order by far more than any placement decision could, and an intensive-care patient may die under the best available treatment. The question that matters is what, if anything, could have been done differently. A wrong answer is costly either way, since the agent can give up useful actions without preventing the failure or repeat a correctable mistake.

The previous literature handles severe outcomes in three ways (Appendix~\ref{sec:related}). Risk-sensitive and constrained reinforcement learning reshapes the objective through CVaR criteria, distributional critics, or constraints \citep{rockafellar2000cvar,tamar2015cvar,chow2017risk,achiam2017constrained,tessler2019reward,bellemare2017distributional,dabney2018distributional}, so it decides which outcomes matter but not whose fault they were. Failure-memory methods keep the bad episodes and steer away from them, by sampling stored transitions by temporal-difference error \citep{schaul2016prioritized}, reusing past experiences directly \citep{pritzel2017neural,lin2018episodic}, or retrieving stored failures to avoid repeating them \citep{miao2026fema}. Causal and counterfactual methods ask whether an action mattered at all, by inferring the exogenous scenario behind a logged episode \citep{buesing2019woulda,oberst2019counterfactual}, relabeling goals in hindsight \citep{andrychowicz2017hindsight}, or separating skill from luck inside the current estimator \citep{mesnard2021counterfactual}.

The difficulty is that a severe outcome does not say whose fault it was. No action could have changed it, or a different action may have changed it on that one realization of the environment but not on others, or the agent's action may have caused it and the same change would repair it again elsewhere. Only the third is worth remembering, and the return alone does not tell the three apart. Two properties of the environment, rather than of any particular algorithm, make the separation hard. 
One (P1) is low signal-to-noise with exogenous catastrophes, where severe failure does not imply poor action choices (Sections~\ref{sec:exp-corridor}, \ref{sec:exp-sepsis}, and~\ref{sec:exp-exec}). A failure is exogenous when no alternative action changes its outcome under the same realization of the randomness (Section~\ref{sec:cfaccess}), and in the settings we study such failures make up a large part of the tail. 
The other (P2) is sparse action value, where few states are action-critical, so the lesson from such a state is rare and an on-policy update \citep{schulman2017ppo} averages it away within a hundred updates (Section~\ref{sec:exp-maze}). Both can be measured before any method is run (Appendix~\ref{app:audit}), and the arenas of Section~\ref{sec:experiments} are built around them. Storing failures is not enough, since a wrong lesson in memory can steer every later update and a right one can still be lost.

We introduce \textbf{PAIN} (Paired Attribution of Improvable Negatives), an attribution-and-memory framework for policy optimization, and instantiate it with PPO as \textbf{PAIN-PPO}. 
Its core principle is attribute first, remember second. 
Outcome severity is used only to select failures for inspection, after which PAIN-PPO holds the realized exogenous randomness fixed and uses same-realization counterfactual comparisons to identify actionable corrections. 
A correction receives initial support only if changing the agent's action would improve the outcome by a nontrivial margin \citep[Ch.~7]{pearl2009causality}, and gains lasting influence only when its direction recurs across distinct realizations. 
The Advantage channel learns from the current batch of policies, while a separate Pain channel retains verified corrections throughout the updates as bounded one-sided constraints that preserve part of each verified improvement without attaching the policy to a previous target (Section~\ref{sec:method}). 
PAIN-PPO therefore remembers verified corrections, rather than failure trajectories or reshaped rewards. Reward, critic, and advantage estimation remain unchanged, so PAIN-PPO reduces exactly to PPO when its memory is empty.

Theoretically, we first show that the canonical PAIN-PPO update can be written as a PPO step with an adaptive one-sided regularizer induced by the current memory (Proposition~\ref{prop:regularization-retention}). Although this regularizer evolves with memory and the effective objective is therefore time-varying, we still establish a finite-time bound on the update residual (Theorem~\ref{thm:dynamic-stationarity}). We further show that, in a shared-parameter policy class with gradient interference, retaining a verified correction changes the limiting policy (Proposition~\ref{prop:shared-separation}). We then characterize the correction budget that keeps stored corrections (Proposition~\ref{prop:one-step}) and prove, in a tail-risk model, that PAIN-PPO starting from empty memory forms a correction, retains it, and achieves a tail gain over PPO with high probability (Theorem~\ref{thm:tail-instance}). Empirically, PAIN-PPO admits the avoidable failures with high precision where failures carry ground-truth labels, stays silent when nothing was avoidable, and reaches the risk-averse policy more reliably than Return Capping on the authors' own code. On real limit-order-book execution it lowers the tail of execution cost within a mean budget in five test months. There it beats a supervised selector trained on the same evidence even without the Pain channel, and the channel raises the tail gain further in every seed-month (Section~\ref{sec:experiments}).

\section{Problem Setting}
\label{sec:problem}

\subsection{MDP and Policy Optimization Backbone}
\label{sec:pg}

We consider a finite-horizon episodic Markov decision process (notation in Appendix~\ref{app:notation}) with states $s_t$, actions $a_t$, rewards $r_t$, and discount factor $\gamma\in[0,1]$, and a stochastic policy $\pi_\theta(a\mid s)$. The return from time $t$ is $G_t=\sum_{k\ge t}\gamma^{k-t}r_k$. We use PPO \citep{schulman2017ppo} as the base optimizer. At update $u$, it collects an on-policy batch $\mathcal B_u$ under $\pi_{\theta_u}$. With importance ratio $r_t(\theta)=\pi_\theta(a_t\mid s_t)/\pi_{\theta_u}(a_t\mid s_t)$, advantage estimates $\widehat A_t$, and clipping radius $\epsilon_{\mathrm{clip}}>0$, PPO optimizes
\[
L^{\mathrm{clip}}(\theta)
=
\E_{t\in\mathcal B_u}
\left[
\min\left(
r_t(\theta)\,\widehat A_t,\,
\operatorname{clip}(r_t(\theta),\,1-\epsilon_{\mathrm{clip}},\,1+\epsilon_{\mathrm{clip}})\,\widehat A_t
\right)
\right].
\]
Using the loss convention $L_{\mathrm{PPO}}=-L^{\mathrm{clip}}$, we write $\gA=\nabla_\theta L_{\mathrm{PPO}}$.

Standard policy optimization maximizes expected return, $J(\theta)=\E_{\pi_\theta}[G_0]$. Our tail-sensitive experiments use the lower-tail Conditional Value-at-Risk (CVaR) of the return at tail level $\alpha\in(0,1)$,
\[
\CVaR_\alpha(G)
=
\sup_{\nu\in\R}
\left\{
\nu+\frac{1}{\alpha}
\E[\min(G-\nu,0)]
\right\},
\]
where larger returns are better and $\alpha=0.05$. The execution experiment (Section~\ref{sec:execution}) maximizes $\CVaR_\alpha(G_\theta)$ subject to the mean budget $\E[G_\theta]\ge J_{\mathrm{ref}}-\varepsilon$, where $J_{\mathrm{ref}}$ is the reference-policy return and $\varepsilon\ge0$ is the allowed mean-performance loss. It uses the Lagrangian advantage $\widehat A_t^{\,\mathrm{risk}}=\kappa_{\mathrm{tail}}\widehat A_t^{\,\mathrm{CVaR}}+\lambda\widehat A_t^{\,\mathrm{mean}}$ with $\kappa_{\mathrm{tail}}>0$ and scaled dual coefficient $\lambda\ge0$, so the multiplier of the unit-CVaR objective is $\lambda/\kappa_{\mathrm{tail}}$. Appendix~\ref{app:impl} gives the estimator and the dual update. The risk-sensitive objective decides which outcomes the PPO update emphasizes, while PAIN-PPO decides which corrections drawn from them stay active later, so PAIN works with either objective.

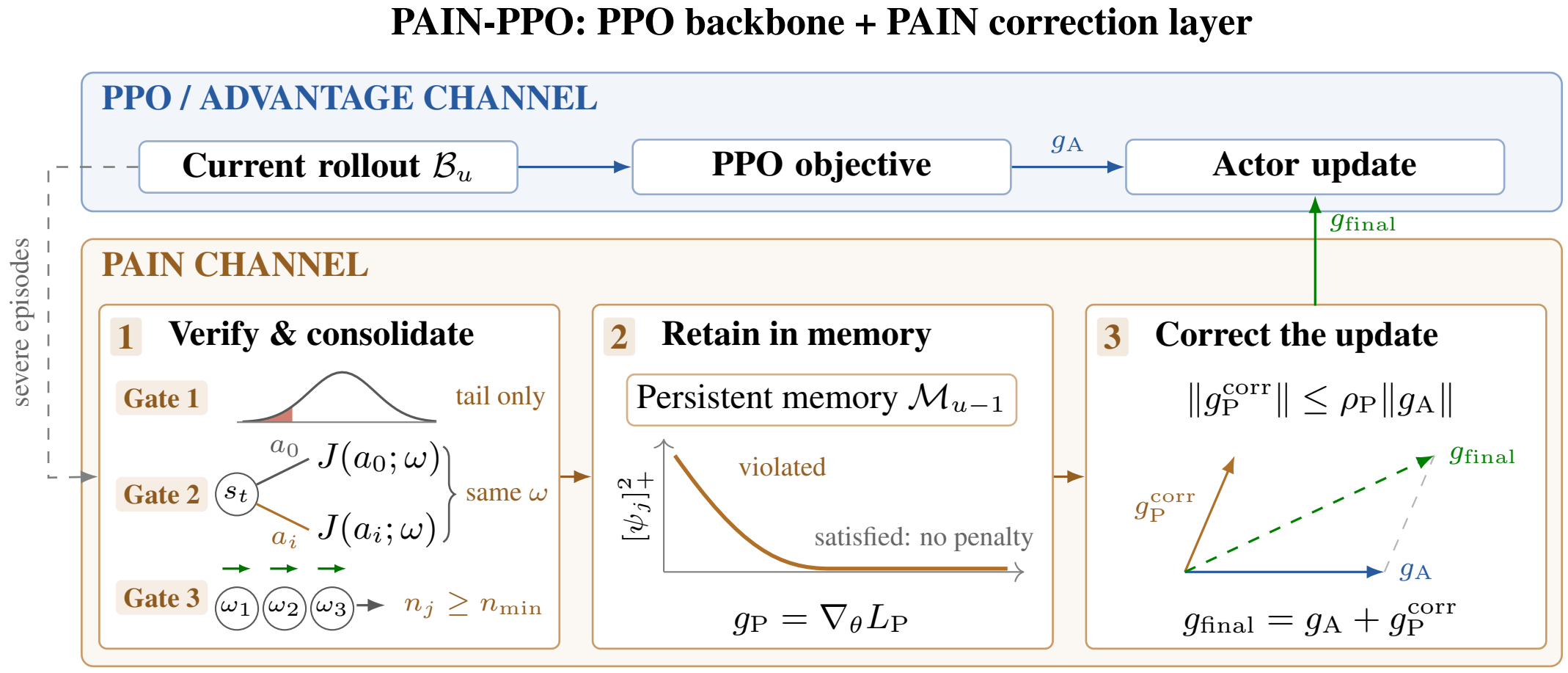
\begin{figure}[t]
\centering
\begin{tikzpicture}[
  font=\footnotesize, x=1cm, y=1cm,
  wbox/.style={draw=#1, fill=white, rounded corners=2pt, align=center, inner sep=3pt, line width=0.5pt},
  panel/.style={draw=painorange!70, fill=white, rounded corners=2pt, inner sep=0pt, line width=0.5pt, minimum width=4.15cm, minimum height=3.1cm, anchor=south west},
  num/.style={fill=painorange!15, text=painorange!80!black, font=\footnotesize\bfseries, inner sep=1.8pt, rounded corners=1pt, anchor=north west},
  ptitle/.style={font=\footnotesize\bfseries, anchor=west},
  gtag/.style={fill=painorange!12, text=painorange!80!black, font=\scriptsize\bfseries, inner sep=2pt, rounded corners=1.5pt, anchor=west},
  arr/.style={-{Latex[length=1.6mm]}, line width=0.6pt},
  darr/.style={-{Latex[length=1.6mm]}, line width=0.5pt, dashed},
  lbl/.style={font=\scriptsize}
]
\definecolor{painorange}{RGB}{176,112,40}
\definecolor{ppoblue}{RGB}{40,90,160}
\definecolor{tailred}{RGB}{190,70,50}
\begin{scope}[xshift=0.5cm]
\node[font=\normalsize\bfseries] at (6.675,5.78) {PAIN-PPO: PPO backbone + PAIN correction layer};
\fill[ppoblue!6, rounded corners=3pt] (0,4.1) rectangle (13.35,5.35);
\draw[ppoblue!55, rounded corners=3pt, line width=0.5pt] (0,4.1) rectangle (13.35,5.35);
\node[anchor=north west, font=\footnotesize\bfseries, text=ppoblue, inner sep=1pt] at (0.14,5.28) {PPO / ADVANTAGE CHANNEL};
\node[wbox=ppoblue!50, text width=3.2cm] (roll) at (2.225,4.5) {\textbf{Current rollout} $\mathcal B_u$};
\node[wbox=ppoblue!50, text width=3.2cm] (obj)  at (6.675,4.5) {\textbf{PPO objective}};
\node[wbox=ppoblue!50, text width=3.2cm] (act)  at (11.125,4.5) {\textbf{Actor update}};
\draw[arr, ppoblue] (roll) -- (obj);
\draw[arr, ppoblue] (obj) -- node[lbl, above, text=ppoblue] {$\gA$} (act);
\fill[painorange!5, rounded corners=3pt] (0,0) rectangle (13.35,3.85);
\draw[painorange!70, rounded corners=3pt, line width=0.5pt] (0,0) rectangle (13.35,3.85);
\node[anchor=north west, font=\footnotesize\bfseries, text=painorange!85!black, inner sep=1pt] at (0.14,3.78) {PAIN CHANNEL};
\node[panel] (p1) at (0.15,0.15) {};
\node[num] (n1) at (0.25,3.15) {1};
\node[ptitle] at ([xshift=3pt]n1.east) {Verify \& consolidate};
\node[gtag] at (0.3,2.42) {Gate 1};
\fill[tailred!70] plot[domain=1.45:1.9, samples=20] (\x,{2.2+0.45*exp(-((\x-2.35)/0.42)^2)}) -- (1.9,2.2) -- (1.45,2.2) -- cycle;
\draw[gray!70!black, line width=0.6pt] plot[domain=1.45:3.2, samples=40] (\x,{2.2+0.45*exp(-((\x-2.35)/0.42)^2)});
\draw[gray, line width=0.4pt] (1.4,2.2) -- (3.2,2.2);
\node[lbl, anchor=west, text=painorange!85!black] at (3.25,2.42) {tail only};
\node[gtag] at (0.3,1.55) {Gate 2};
\node[circle, draw=gray!70!black, fill=white, inner sep=1pt, font=\scriptsize] (st) at (1.4,1.55) {$s_t$};
\draw[line width=0.6pt, gray!70!black] (st) -- node[lbl, above, pos=0.55] {$a_0$} (2.05,1.87);
\draw[line width=0.6pt, painorange] (st) -- node[lbl, below, pos=0.55, text=painorange!85!black] {$a_i$} (2.05,1.23);
\node[anchor=west, inner sep=1pt] at (2.07,1.87) {$J(a_0;\omega)$};
\node[anchor=west, inner sep=1pt] at (2.07,1.23) {$J(a_i;\omega)$};
\draw[decorate, decoration={brace, amplitude=3pt}, gray!70!black, line width=0.5pt] (3.26,1.98) -- (3.26,1.12);
\node[lbl, anchor=west, text=painorange!85!black] at (3.34,1.55) {same $\omega$};
\node[gtag] at (0.3,0.62) {Gate 3};
\foreach \k/\xx in {1/1.4, 2/1.83, 3/2.26} {
  \node[circle, draw=gray!70!black, fill=white, inner sep=0.6pt, minimum size=0.31cm, font=\tiny] at (\xx,0.52) {$\omega_{\k}$};
  \draw[-{Latex[length=1.1mm]}, green!45!black, line width=0.6pt] (\xx-0.13,0.88) -- (\xx+0.13,0.88);
}
\draw[arr, gray!70!black] (2.48,0.55) -- (2.74,0.55);
\node[lbl, anchor=west, text=painorange!85!black] at (2.78,0.55) {$n_j\ge n_{\min}$};
\node[panel] (p2) at (4.6,0.15) {};
\node[num] (n2) at (4.7,3.15) {2};
\node[ptitle] at ([xshift=3pt]n2.east) {Retain in memory};
\node[wbox=painorange!55, inner sep=2.5pt] at (6.675,2.4) {Persistent memory $\mem_{u-1}$};
\draw[->, gray, line width=0.4pt] (5.25,0.85) -- (8.5,0.85);
\draw[->, gray, line width=0.4pt] (5.25,0.85) -- (5.25,2.05);
\node[lbl, rotate=90] at (5.0,1.45) {$[\psi_j]_+^2$};
\draw[painorange, line width=1pt] (5.35,1.9) .. controls (5.95,1.05) and (6.3,0.88) .. (6.75,0.88) -- (8.35,0.88);
\node[lbl, text=painorange!85!black, anchor=west] at (5.8,1.8) {violated};
\node[lbl, text=gray!80!black] at (7.6,1.15) {satisfied: no penalty};
\node at (6.675,0.42) {$\gP=\nabla_\theta L_{\chP}$};
\node[panel] (p3) at (9.05,0.15) {};
\node[num] (n3) at (9.15,3.15) {3};
\node[ptitle] at ([xshift=3pt]n3.east) {Correct the update};
\node at (11.175,2.4) {$\|g_{\chP}^{\mathrm{corr}}\|\le\rho_{\chP}\|\gA\|$};
\coordinate (O) at (9.95,0.85);
\draw[arr, ppoblue] (O) -- (11.75,0.85) node[lbl, right, text=ppoblue] {$\gA$};
\draw[arr, painorange] (O) -- node[lbl, left, text=painorange!85!black, pos=0.55] {$g_{\chP}^{\mathrm{corr}}$} (10.4,1.9);
\draw[gray!60, dashed, line width=0.4pt] (11.75,0.85) -- (12.2,1.9);
\draw[arr, green!50!black, dashed] (O) -- (12.2,1.9) node[lbl, right, text=green!50!black] {$g_{\mathrm{final}}$};
\node at (11.175,0.42) {$g_{\mathrm{final}}=\gA+g_{\chP}^{\mathrm{corr}}$};
\draw[arr, painorange!85!black] (p1.east) -- (p2.west);
\draw[arr, painorange!85!black] (p2.east) -- (p3.west);
\draw[arr, green!50!black] (11.125,3.25) -- node[lbl, right, text=green!50!black, pos=0.75] {$g_{\mathrm{final}}$} (act.south);
\draw[darr, gray] (roll.west) -- (-0.3,4.5) -- node[lbl, rotate=90, above, text=gray!80!black, pos=0.5] {severe episodes} (-0.3,1.7) -- (p1.west);
\end{scope}
\end{tikzpicture}
\caption{\textbf{PAIN-PPO as one algorithm.} Top: the PPO channel is unchanged. Bottom: a candidate correction passes three gates before it is stored, namely inspection of the tail episodes only, paired replay of probe actions under the same recorded realization $\omega$ (Eq.~\eqref{eq:verified-correction}), and recurrence of the same direction on at least $n_{\min}$ distinct realizations; stored entries act as one-sided constraints (Eq.~\eqref{eq:pain-constraint}) whose gradient enters the PPO update through a single relative-norm cap (Eq.~\eqref{eq:pain-update}). When no stored constraint is violated, $\gP=0$ and the update is plain PPO. The same gates, memory rules, and update run in all four arenas; the cap $\rho_{\chP}$ is the only quantity of the update rule set per arena, by one fixed rule, and the admission thresholds are fixed before training (Appendix~\ref{app:impl}).}
\label{fig:method}
\end{figure}

\subsection{Counterfactual Replay Interface}
\label{sec:cfaccess}

PAIN-PPO requires a counterfactual replay interface during training. Write the dynamics as $s_{t+1}=F(s_t,a_t,\zeta_t)$, where $\zeta_t$ is exogenous randomness. For verification, we fix the continuation policy and rule of the inspected episode and reuse its recorded realization $\omega$ (a tape), including base sampling variables if the continuation is stochastic. Each replay is then deterministic given the intervention state.

For a candidate action $a$ at time $t$, let $J(a;\omega,t)$ denote the return obtained by replacing the factual action $a_0$ with $a$ and regenerating the subsequent trajectory under this fixed continuation rule. Replaying both actions under the same $\omega$ defines the same-realization counterfactual gain
\begin{equation}
\label{eq:cfgain}
\Delta_t(a;a_0,\omega)=J(a;\omega,t)-J(a_0;\omega,t).
\end{equation}
The interface can be implemented with replayable simulators, structural causal models, or historical replay environments. Counterfactual queries are required only during training, with replay details and assumptions given in Appendix~\ref{app:impl}. Pairing is an efficiency device, not a requirement (Appendix~\ref{app:pairing}).

\section{PAIN: Counterfactually Verified Correction Memory}
\label{sec:method}

\textbf{PAIN (Paired Attribution of Improvable Negatives)} is a correction layer for policy optimization that verifies and retains reliable local action corrections across updates. It leaves the policy objective, reward, critic, and advantage estimator unchanged; combined with PPO, it yields \textbf{PAIN-PPO}. PAIN is one algorithm with one per-arena hyperparameter: a candidate correction passes three gates before it is stored (Section~\ref{sec:verify}), stored corrections act as one-sided constraints (Section~\ref{sec:constraint}), and the constraint gradient enters the PPO update through a single relative-norm cap $\rho_{\chP}$ (Section~\ref{sec:arbitrate}). The same gates, memory rules, and update are used in all four arenas; only the cap $\rho_{\chP}$ is calibrated per arena, by a fixed rule on held-out seeds (Appendix~\ref{app:canonical-crossarena}), and the admission thresholds are fixed before training. Figure~\ref{fig:method} shows the two channels.

\subsection{Counterfactually Verified Corrections}
\label{sec:verify}

Outcome severity determines which episodes are inspected, but not which actions are penalized. An episode is inspected only if it lies in the failure tail of its batch (the tail condition, set per arena in Appendix~\ref{app:impl}). Admission then has three steps, matching the gates of Figure~\ref{fig:method}: tail screening selects the episodes, paired replay verifies candidate actions within them, and recurrence across distinct realizations authorizes a memory entry. At a selected decision $t$, let $a_0$ be the executed action and $a_1,\ldots,a_K$ be $K$ local candidate actions. The replay interface in Section~\ref{sec:cfaccess} gives $G_i:=\Delta_t(a_i;a_0,\omega)$ as the return improvement from replacing $a_0$ with $a_i$ under the same recorded realization $\omega$.

In the second gate, we remove the improvement $G_{\mathrm{com}}$ shared by the whole probe set and changes below the verifier tolerance $\epsilon_{\mathrm{noise}}\ge0$, then aggregate the remaining evidence:
\begin{equation}
\label{eq:verified-correction}
\begin{aligned}
h_i&=\big[G_i-G_{\mathrm{com}}-\epsilon_{\mathrm{noise}}\big]_+,\qquad G_{\mathrm{com}}=\max\!\big(0,\operatorname{median}_{\ell}G_{\ell}\big),\\
a^\star&=a_0+\frac{\sum_{i=1}^{K}h_i(a_i-a_0)}{\sum_{i=1}^{K}h_i}.
\end{aligned}
\end{equation}
Here $[x]_+=\max(x,0)$. If all $h_i=0$, this decision provides no correction. Otherwise, stronger excess gains receive more weight and opposing displacements cancel. Thus, $a^\star$ is a local corrective target, not an estimate of the optimal action. For discrete actions, $a^\star$ is the verified alternative itself, and action labels are not averaged.

A single realization supplies only provisional evidence, so the third gate asks for recurrence. Corrections at similar states with consistent directions are grouped into a memory entry (a lesson). Let $n_j$ count the distinct realizations supporting entry $j$, and authorize the entry only when $n_j\ge n_{\min}\ge2$ and these realizations agree on the direction of the change. Replaying the same realization does not increase $n_j$, and conflicting evidence weakens the entry. Only authorized entries teach. State matching, the agreement test, and the evidence weights are specified in Appendix~\ref{app:impl}.

\subsection{Persistent One-Sided Constraints}
\label{sec:constraint}

Section~\ref{sec:verify} identifies a reliable change from the executed action toward a corrective target at a stored state $s_j$. We turn it into a constraint that preserves part of that change without requiring the policy to reproduce the target exactly. For continuous actions, let $z_\theta(s)$ be the deterministic policy output used to measure corrections (e.g., its mean action), and write the executed action and $a^\star$ in these same coordinates as $z_j^{\mathrm{bad}}$ and $z_j^{\mathrm{target}}$ (Appendix~\ref{app:impl}). Define $d_j=z_j^{\mathrm{target}}-z_j^{\mathrm{bad}}{}\neq{}0$ and $\hat d_j=d_j/\|d_j\|$. For discrete actions, let $a_j^\star$ be the verified alternative. For a retention fraction $\eta\in(0,1]$, define
\begin{equation}
\label{eq:pain-constraint}
\begin{aligned}
\psi_j(\theta)&=
\begin{cases}
\eta\|d_j\|-\left\langle z_\theta(s_j)-z_j^{\mathrm{bad}},\hat d_j\right\rangle, & \text{continuous actions},\\[1pt]
\eta-\pi_\theta(a_j^\star\mid s_j), & \text{discrete actions},
\end{cases}\\
L_{\chP}(\theta)&=\frac{\sum_{j\in\mem_{u-1}}w_j[\psi_j(\theta)]_+^2}{\sum_{j\in\mem_{u-1}}w_j+\epsilon_{\mathrm{num}}}.
\end{aligned}
\end{equation}
The condition $\psi_j(\theta)\le0$ retains at least an $\eta$-fraction of the verified displacement, or probability at least $\eta$ on the verified action. This constraint is one-sided: further progress along the verified direction incurs no penalty. Evaluating $L_{\chP}$ on stored states allows corrections to remain active without an on-policy revisit. The weight $w_j\ge0$ is zero until entry $j$ is authorized and then reflects its evidence (Appendix~\ref{app:impl}), and $\epsilon_{\mathrm{num}}>0$ stabilizes the division.

\subsection{PAIN-Corrected Policy Update}
\label{sec:arbitrate}

Let $\gP=\nabla_\theta L_{\chP}$ denote the PAIN correction gradient induced by memory and $\gA$ the PPO gradient from the current rollout. If no authorized constraint is violated, $\gP=0$ and the update is ordinary PPO. Otherwise, PAIN adds a norm-capped correction toward satisfying the constraints; the PPO gradient itself is not modified.

For the canonical relative-norm-capped instantiation analyzed in Section~\ref{sec:theory}, the update is
\begin{equation}
\label{eq:pain-update}
g_{\chP}^{\mathrm{corr}}=\alpha_{\chP}\gP\min\!\left\{1,\frac{\rho_{\chP}\|\gA\|}{\|\alpha_{\chP}\gP\|}\right\},
\qquad
g_{\mathrm{final}}=\gA+g_{\chP}^{\mathrm{corr}}.
\end{equation}
Set $g_{\chP}^{\mathrm{corr}}=0$ when $\gP=0$. The coefficient $\alpha_{\chP}>0$ sets the nominal correction strength, while $\rho_{\chP}>0$ limits its norm, giving $\|g_{\chP}^{\mathrm{corr}}\|\le\rho_{\chP}\|\gA\|$. We call the ratio $\|g_{\chP}^{\mathrm{corr}}\|/\|\gA\|$ the teaching share; it equals $\rho_{\chP}$ whenever the cap binds. The update is Eq.~\eqref{eq:pain-update} in all four arenas. Its cap $\rho_{\chP}$ is dimensionless, but the teaching dose it admits is arena-specific, so $\rho_{\chP}$ is the one per-arena hyperparameter of PAIN and is calibrated per arena by a fixed rule on held-out seeds: among candidates in $\{0.05,0.1,0.25,0.5,1\}$ that keep at least 18 of 20 calibration seeds feasible, take the one with the largest median tail gain (near-ties go to the smaller value), and confirm it on a fresh block of seeds. The rule returns $0.25$ in the corridor (re-selected at each verifier-noise level), $0.05$ in the sepsis simulator, and $1$ in the Guarded Maze; the execution line, where each retraining costs GPU-hours, sets $\rho_{\chP}=0.9$ by matching the teaching share of its training logs without reading test months (Appendix~\ref{app:canonical-crossarena}). These operations modify the gradient, rather than enforce feasibility after a finite optimizer step. Appendix~\ref{app:impl} gives one full update iteration (Algorithm~\ref{alg:painppo}) and the memory rules.

\section{Theoretical Analysis}
\label{sec:theory}

We characterize the canonical capped PAIN-PPO update in Eq.~\eqref{eq:pain-update}, establish a finite-time bound for this adaptive update, and give a shared-parameter instance in which retaining a verified correction changes the limiting return. We then identify when the cap preserves stored corrections and prove the chain from empty memory to a tail gain in a model. Proofs and protocol details are in Appendix~\ref{app:proofs}.

\subsection{Regularized Updates and a Finite-Time Bound}
\label{sec:theory-stationarity}

Let $g_{\chA,t}=\nabla_\theta L_{\mathrm{PPO},t}(\theta_t)$ denote the PPO gradient estimated from the on-policy batch at update $t$, and let $L_{\chP,t}$ be the one-sided constraint loss induced by the current correction memory.

\begin{proposition}[Adaptive one-sided regularization]
\label{prop:regularization-retention}
For $\alpha_{\chP},\rho_{\chP}>0$, Eq.~\eqref{eq:pain-update} can be written as
\[
\begin{aligned}
g_{\mathrm{final},t}
&=g_{\chA,t}+\beta_t\nabla L_{\chP,t}(\theta_t)\\
&=\nabla_\theta\!\left(L_{\mathrm{PPO},t}+\beta_tL_{\chP,t}\right)(\theta_t),
\qquad \beta_t\ge0,
\end{aligned}
\]
where $\beta_t$ is held fixed in differentiation. If all authorized constraints are satisfied, $\nabla L_{\chP,t}(\theta_t)=0$ and the update reduces to PPO.
\end{proposition}

Appendix~\ref{app:algorithm1-analysis} gives $\beta_t$, the norm bound from the relative cap, and the proof. PAIN therefore does not optimize a fixed objective, since each update has an adaptive one-sided regularizer while memory and authority evolve over training.

Let $f=-J$, with $f^\star=\inf_\theta f(\theta)=-J^\star$, and consider $\theta_{t+1}=\theta_t-\eta_tg_{\mathrm{final},t}$. We assume a finite-horizon MDP with bounded rewards, a smooth population objective $f$, bounded stochastic actor gradients $\|g_{\chA,t}\|\le G_{\chA}$, and controlled estimation error $\mathbb E\|g_{\chA,t}-\nabla f(\theta_t)\|^2\le v_t$. Regularity conditions are in Appendix~\ref{app:finite-time-proof}.

Let $g_t=\nabla f(\theta_t)$, and let $g_t^{\mathrm{PAIN}}$ be the direction produced by Eq.~\eqref{eq:pain-update} with $g_t$ replacing $g_{\chA,t}$, keeping the current memory fixed. Its norm measures stationarity of the full PAIN-PPO update, rather than of the unregularized return objective. Write $S_T=\sum_{t<T}\eta_t$ and $\bar v_T=S_T^{-1}\sum_{t<T}\eta_tv_t$. The cumulative positive variation of the adaptive memory regularizer is $\mathcal V_T=\mathbb E\sum_{t=1}^{T-1}[\beta_tL_{\chP,t}(\theta_t)-\beta_{t-1}L_{\chP,t-1}(\theta_t)]_+$. The initial regularized gap is $\Delta_0=\mathbb E[f(\theta_0)+\beta_0L_{\chP,0}(\theta_0)]-f^\star<\infty$.

\begin{theorem}[Finite-time bound for the adaptive PAIN update]
\label{thm:dynamic-stationarity}
Under these conditions, suppose the frozen objectives $f+\beta_tL_{\chP,t}$ have a common smoothness constant $L$. For deterministic step sizes $0<\eta_t\le L^{-1}$,
\begin{equation}
\frac{1}{S_T}\sum_{t<T}\eta_t\mathbb E\big\|g_t^{\mathrm{PAIN}}\big\|^2
\le\frac{4(\Delta_0+\mathcal V_T)}{S_T}
+2\big[1+(1+\rho_{\chP})^2\big]\bar v_T.
\label{eq:dynamic-stationarity}
\end{equation}
\end{theorem}

The bound separates the initial optimization gap, adaptive-memory variation, and gradient-estimation error. Its left side vanishes when $\mathcal V_T=o(S_T)$ and $\bar v_T\to0$ (Corollary~\ref{cor:vanishing-residual}, Appendix~\ref{app:finite-time-proof}), a variation condition that periodic refresh does not ensure and that Sections~\ref{sec:theory-separation} and~\ref{sec:theory-budget} do not use.

\subsection{A Shared-Parameter Separation}
\label{sec:theory-separation}

We give a concrete instance showing that retaining a verified correction can change the limiting policy, rather than merely modify individual updates. Consider one-step episodes with equally likely contexts $s_1,s_2$, binary actions $a\in\{0,1\}$, and reward $R=a+E$, where $E\sim\mathrm{Unif}[-\sigma_E,\sigma_E]$, $\sigma_E>0$, is independent of context and action. For $\theta=(x,y)$, let
\[
\pi_\theta(1\mid s_1)=\ell(4x),\qquad
\pi_\theta(1\mid s_2)=\ell(y-x),
\]
where $\ell(z)=(1+e^{-z})^{-1}$. Its expected return $J(\theta)=\tfrac12[\pi_\theta(1\mid s_1)+\pi_\theta(1\mid s_2)]$ has supremum $J^\star=1$. Increasing $x$ improves the policy at $s_1$ but hurts it at $s_2$, so the shared parameters interfere.

Both methods start from $\theta_0=(-2,0)$. At each iteration, each collects a fresh batch of $B$ episodes under its own policy and takes one Euclidean PPO-Clip step with the exact state-value baseline, unnormalized advantages, and $\eta_t=\eta_0/(t+1)$. PAIN-PPO follows Algorithm~\ref{alg:painppo} with empty committed and pending memories. Every $U$ updates it replays the episodes with $s=s_1$ and $R\le0$, and two distinct episodes supporting $0\to1$ authorize the single constraint $4x\ge0$. Let $\tau$ be the first actor update with this correction. Appendix~\ref{app:theory-instance} gives the full protocol, proof, and query-cost bounds.

\begin{proposition}[Shared-parameter separation]
\label{prop:shared-separation}
For the model and protocol above, let $\rho_{\chP}=1$, $\alpha_{\chP}>0$, $G_{\chA}=4(1+\sigma_E)$, and $\delta\in(0,1)$. If $0<\eta_0\le\min\{(8G_{\chA})^{-1},\sqrt{B\delta}/(16G_{\chA})\}$, then $\tau<\infty$ almost surely and
\begin{equation}
J(\theta_t^{\mathrm{PAIN}})\longrightarrow1\quad\text{a.s.},
\qquad
\Pr\!\left(J(\theta_t^{\mathrm{PPO}})\longrightarrow\tfrac12\right)\ge1-\delta.
\label{eq:empty-memory-separation}
\end{equation}
\end{proposition}

Here PAIN-PPO discovers the correction from empty memory and prevents the useful action at $s_1$ from losing all sampling probability. This protection is the full-budget case of the law in Section~\ref{sec:theory-budget}. PPO can instead suppress the useful action at $s_1$ while continuing to improve at $s_2$. This is an existence separation for this instance, not a convergence guarantee for neural PPO, and discovery and maintenance cost extra counterfactual queries. Our implementation is available online.\footnote{\url{https://github.com/HaochenYe-1/PAIN-PPO-ICLR2027}}

\subsection{\texorpdfstring{From Empty Memory to Tail Gains: An End-to-End Guarantee in a Model}{From Empty Memory to Tail Gains: An End-to-End Guarantee in a Model}}
\label{sec:theory-budget}\label{sec:theory-tail}

We study how PAIN-PPO can form a verified correction from empty memory, learn and retain it in the policy, and obtain a tail gain. We first analyze the role of the correction budget in this process, then prove the full chain under explicit conditions in a specified model.

Consider an update with $g_{\chP,t}\neq0$. The parameters and correction memory are determined before batch $t$, so $g_{\chP,t}$ does not depend on the new batch. Write $\hat g_{\chP,t}=g_{\chP,t}/\|g_{\chP,t}\|$, and let $\mathbb E_t$ denote expectation over that batch conditional on the past.

\begin{proposition}[One-step law]
\label{prop:one-step}
For any differentiable policy class, the update $\theta_{t+1}=\theta_t-\eta_tg_{\mathrm{final},t}$ of Eq.~\eqref{eq:pain-update} satisfies
\begin{equation}
\big\langle g_{\chP,t},\,\theta_{t+1}-\theta_t\big\rangle
=-\eta_t\|g_{\chP,t}\|\Big(\big\|g^{\mathrm{corr}}_{\chP,t}\big\|+\langle\hat g_{\chP,t},g_{\chA,t}\rangle\Big).
\label{eq:one-step}
\end{equation}
If the correction reaches its norm cap for every batch at $\theta_t$ and $N_t=\mathbb E_t\|g_{\chA,t}\|\in(0,\infty)$, then
\begin{equation}
\mathbb E_t\big\langle g_{\chP,t},\,\theta_{t+1}-\theta_t\big\rangle
=-\eta_t\|g_{\chP,t}\|\,N_t\,\big(\rho_{\chP}-\rho_t^\star\big),
\qquad
\rho_t^\star=\frac{-\,\mathbb E_t\langle\hat g_{\chP,t},g_{\chA,t}\rangle}{\mathbb E_t\|g_{\chA,t}\|}\le1.
\label{eq:cost-budget}
\end{equation}
\end{proposition}

The correction frequently reaches its norm cap in training (Table~\ref{tab:cost-budget}).

We call $\rho_t^\star$ the cost-to-budget ratio. Under the all-batch cap condition, the aggregate constraint loss decreases in conditional expectation to first order when $\rho_{\chP}>\rho_t^\star$, and increases when $\rho_{\chP}<\rho_t^\star$. At $\rho_{\chP}=1$, Eq.~\eqref{eq:one-step} gives a nonpositive first-order change for every batch at which the cap binds, the protection step used in Proposition~\ref{prop:shared-separation}.

These results connect correction budget and update direction to correction learning and retention, and then to tail value. The additional conditions and proofs are in Appendix~\ref{app:budget-proofs}; local predictions and empirical checks across the four arenas are in Appendix~\ref{app:theory-checks}, Table~\ref{tab:theory-checks}.

In the one-step risk model of Appendix~\ref{app:tail-instance}, we prove the full progression from empty memory through correction formation to a tail gain. Here $p$ is the safe-action probability; the safe action costs $c$, whereas the risky action loses $D$ with probability $q$. PAIN-PPO starts from empty memory and is compared with mean-return PPO from the same initialization.

\begin{theorem}[End-to-end tail-value improvement]
\label{thm:tail-instance}
For this model and protocol, let $\rho_{\mathrm{crit}}<1$ be the largest cost-to-budget ratio over the teaching interval specified in Appendix~\ref{app:tail-instance}, and let $\rho_1=(c-qD)/[(c-qD)+2q(1-q)D]\le\rho_{\mathrm{crit}}$. (i) If $\rho_{\mathrm{crit}}<\rho_{\chP}\le1$ and the explicit conditions of Appendix~\ref{app:tail-instance} hold for an integer horizon $T\ge1$ and $\delta\in(0,1)$, then there are a deterministic $T_0\le T$ and an explicit $\Delta_{\mathrm{tail}}>0$ with
\begin{equation}
\Pr\Big\{\CVaR_\alpha\big(G_{\theta_t^{\mathrm{PAIN}}}\big)-\CVaR_\alpha\big(G_{\theta_t^{\mathrm{PPO}}}\big)\ge\Delta_{\mathrm{tail}}\ \text{ for all }T_0\le t\le T\Big\}\ge1-\delta.
\label{eq:tail-gain-main}
\end{equation}
If $\rho_{\chP}=1$ and these conditions hold with the permanent-holding branch of Eq.~\eqref{ti:hold-full}, the same probability bound holds simultaneously for all $t\ge T_0$. (ii) If $0\le\rho_{\chP}<\rho_1$, then, for any memory content and any nominal strength $\alpha_{\chP}>0$, the probability that $p_t$ ever reaches a level $\bar p\in(p_0,1)$ is at most $\exp[-\vartheta_1(\operatorname{logit}\bar p-\operatorname{logit}p_0)]$, where $\vartheta_1>0$ is given in Lemma~\ref{lem:tail-low}. PPO corresponds to $\rho_{\chP}=0$.
\end{theorem}

Under the stated model and parameter conditions, sufficient budget lets PAIN-PPO form and learn a correction from empty memory and obtain a high-probability tail advantage over mean-return PPO throughout the specified window, at controlled mean cost. When $\rho_{\chP}<\rho_1$, even a correct memory does not remove the bound on reaching a prescribed correction level. Corollary~\ref{cor:tail-shared} extends the tail-gain and mean-cost guarantees to two outputs with shared parameters.

\FloatBarrier

\section{Experiments}
\label{sec:experiments}
\label{sec:gates}\label{sec:design}
Each arena isolates part of the method. The Clean Corridor tests admission against ground truth. The sepsis simulator also tests admission, with one-sided constraints and the relative cap. The Guarded Maze tests persistence of a revised memory. Section~\ref{sec:exp-stress} adds a noisy verifier and a distribution shift, and execution tests the whole system (Appendix~\ref{app:arenas}).

\subsection{Clean Corridor: the mechanism}
\label{sec:exp-corridor}
The corridor has twenty steps, four observable regimes, a speed $v$ earning a small per-step reward, and a benign control $c$. One disaster occurs at an unobserved step per episode, with its class set by the regime. In L, severity grows with average speed so far, so early slowing helps consistently across tapes. In U, it depends on an independent draw and is action-independent. In H, an unobserved sign makes the corrective direction tape-specific. The classes share a severity distribution, making severity-based admission chance-level; class labels provide ground truth for scoring admission (Appendix~\ref{app:corridor}, Figure~\ref{fig:corridor-env}).
\begin{figure}[t]
    \centering
    \includegraphics[width=0.9\linewidth]{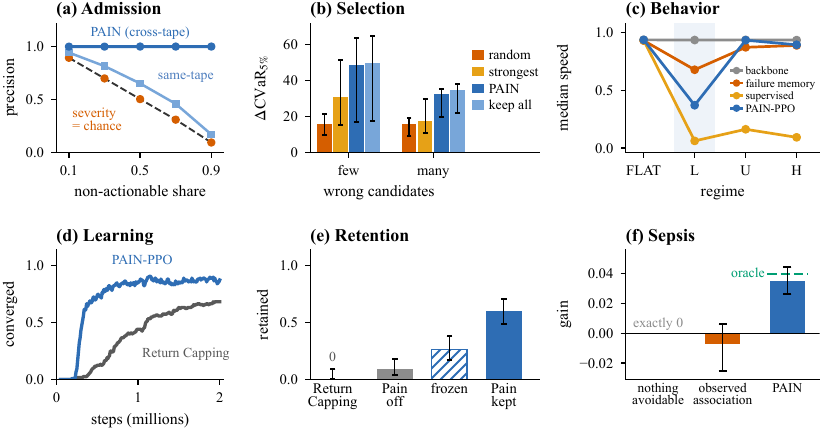}
    \caption{\textbf{Three simulator arenas.}
    (a--c) Corridor: admission precision, $\Delta\CVaR_{5\%}$ over the same-seed backbone, and median speed by regime.
    (d--e) Guarded Maze: success rate (120 seeds) and share of converged seeds that keep the route under plain PPO.
    (f) Sepsis: gain over the same backbone.
    (b) Median and interquartile range over 20 seeds; (e--f) 95\% intervals (Wilson in e).
    Dashed: chance (a), oracle (f).}
    \label{fig:arenas}
\end{figure}
Figure~\ref{fig:arenas}a varies the non-actionable failure share at a fixed total failure rate. Severity-based admission retains classes at their base rates and stays at chance. Same-tape replay rejects unavoidable failures but admits hindsight ones because an alternative improves the recorded outcome. Cross-tape agreement removes these as well, reaching precision of at least $0.999$ at every mixture with recall just under one half. With per-batch entry counts matched, PAIN selects corrections that reproduce more often on new tapes than random or strongest-evidence selection in all four settings (Appendix~\ref{app:screening}). When most candidates do not reproduce, its tail gain is $+33$ versus $+16$ and $+18$, respectively (Figure~\ref{fig:arenas}b). Entry choice rather than count accounts for about 90\% of the gap over random selection. PAIN-PPO slows mainly in L, retaining backbone speed in FLAT and U (Figure~\ref{fig:arenas}c), whereas failure memory and the supervised regression also slow in U and H, adding cost without benefit. It improves tail performance over the same-seed backbone on every seed and meets the mean budget for 39 of 40 seeds on validation tapes; the supervised regression violates it on most seeds (Table~\ref{tab:corridor}, Figure~\ref{fig:corridor-compare}).
\subsection{Guarded Maze: an independent environment}
\label{sec:exp-maze}
Guarded Maze \citep{greenberg2022cesor} is a risk-averse policy-gradient benchmark on an $8\times8$ maze (Figure~\ref{fig:maze-env}). The goal pays $+16$ and each of the first 32 steps costs $1$, and in the Return Capping configuration a guarded shortcut incurs a penalty of $64$ in one episode in twenty. The long route is CVaR-optimal and the shortcut mean-optimal, so the maze tests whether corrections learned from rare guard penalties persist while most episodes favor the shortcut. We use the authors' implementation of Return Capping \citep{mead2025returncapping}, which does not converge to the risk-averse policy on every seed of the discrete maze \citep{luo2026quantilegradients}. PAIN-PPO adds the Pain channel through two hooks, with the one-sided constraint of Section~\ref{sec:constraint} on the probability of the verified action (Appendix~\ref{app:impl}). Everything else is unchanged. Both arms train for two million environment steps, and PAIN-PPO's replays add about one million more. The pre-registered criterion is a mean $\CVaR_{5\%}$ of at least $-10$ over the last five training batches, and it holds exactly when the final policy avoids the guarded cell. After two million steps on 120 seeds (Figure~\ref{fig:arenas}d), PAIN-PPO converges on 36, 34, and 35 seeds against 24, 28, and 30 for Return Capping (105 against 82 over the 120 seeds, Fisher $p=5\times10^{-4}$). The lead is larger earlier, and with replays counted it stands at 102 of 120 seeds against 76 after 1.5 million interactions (Appendix~\ref{app:maze}). To test persistence, converged seeds continue from one million steps under plain PPO, whose mean objective favors the shortcut. With the Pain channel off, 6 of 68 converged PAIN-PPO seeds and none of the 39 converged Return Capping seeds keep the route after 100 updates. Keeping the channel keeps it on 41 of 68 (Figure~\ref{fig:arenas}e). Freezing the stored entries instead of revising them keeps it on 18 of 68 (Appendix~\ref{app:maze-retention}).
\subsection{Sepsis simulator: PAIN rejects unavoidable failures}
\label{sec:exp-sepsis}\label{sec:sepsis-content}\label{sec:retention}
Following \citet{oberst2019counterfactual}, we treat the transitions of their sepsis simulator as a Gumbel-Max structural causal model and draw its noise ourselves, so replaying an episode with one action changed gives the exact counterfactual under this model. We use the authors' code and learned parameters with terminal states made absorbing. A dial $\lambda$ mixes each action's transition law toward the average over actions, and the share of deaths that some treatment could have prevented falls with $\lambda$ and reaches zero at $\lambda=1$. Every arm shares the same PPO backbone, warm start, and evidence budget and differs only in what enters memory. The memory holds nothing, corrections verified by counterfactual replay (PAIN), corrections read off observed associations at the same failure moments, or corrections from the value-iteration optimum, an oracle that fixes the ceiling (Appendix~\ref{app:sepsis}).

Figure~\ref{fig:arenas}f shows how the gain changes with the share of avoidable deaths. When no death is avoidable, PAIN admits no correction on any evaluated seed and its gain over the backbone is exactly zero. When most deaths are avoidable, it recovers 88\% of the gap between the backbone and the oracle. Corrections read off observed associations at the same failure moments show no gain that the same seeds can resolve (the interval includes zero), and PAIN-PPO leads them by $+0.039$ and $+0.046$ on the two seed segments, so the improvement comes from counterfactual verification rather than from which failures are selected.

\subsection{PAIN under noisy verification and distribution shift}
\label{sec:exp-stress}

\begin{figure}[t]
    \centering
    \includegraphics[width=0.9\linewidth]{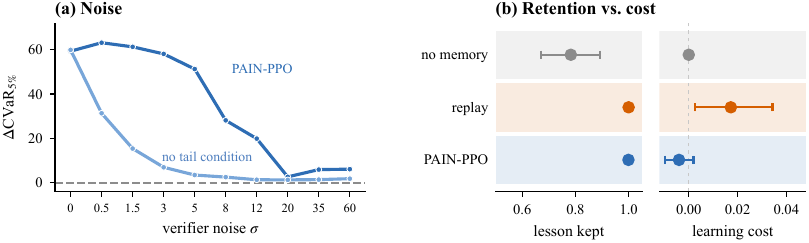}
    \caption{\textbf{Noisy verification and distribution shift.}
    (a) Corridor: median $\Delta\CVaR_{5\%}$ over the same-seed backbone under Gaussian verifier noise (20 seeds; $\rho_{\chP}$ re-selected by the rule at each noise level); $\sigma=5$ matches a true correction's nominal gain.
    (b) Sepsis, with stored states still appearing in training: verified-action probability at these states (median and interquartile range, 24 seeds) and new-group return loss versus no memory (95\% bootstrap intervals).}
    \label{fig:stress}
\end{figure}

For attribution under a noisy verifier, we add Gaussian noise to the corridor's counterfactual estimates and compare PAIN-PPO with and without tail-conditioned admission (Figure~\ref{fig:stress}a). With noise the variant without the tail condition drops to $+31$ at $\sigma=0.5$ and below $+7$ from $\sigma=3$, while PAIN-PPO, with $\rho_{\chP}$ re-selected by the rule at each noise level, keeps 86\% of its gain even when the noise equals the improvement from a true correction ($\sigma=5$). For retention, every arm first learns the same verified corrections on low-oxygen admissions, to probability $0.98$ for the verified action at the stored states, and then trains on normal-oxygen admissions only (Figure~\ref{fig:stress}b). Without memory that probability drifts to $0.75$--$0.80$, whether or not the stored states stay in the training data. Replaying the same corrections to saturation keeps it at $1.00$ but costs $0.017$ of return on the new group and lowers the old one as well. PAIN-PPO keeps it at $0.999$, and its return on the new group stays within $0.014$ of the no-memory arm at every share of the stored states (Appendix~\ref{app:sepsis}).

\subsection{Execution on historical market data}
\label{sec:exp-exec}\label{sec:execution}

One episode is one stock on one trading day. A parent order of 12\% of the window's market volume is sold between 09:31 and 10:31, and every 30 seconds the policy sets $b$, the speed relative to a volume-proportional schedule, and $p$, the share posted passively. Queues are reconstructed from tick-level orders and trades, so each stock-day is a tape on which a different policy replays deterministically. The reference is POV (participation of volume), which sells a fixed 15\% of the market volume as it arrives, and the policy is a residual on POV that reduces to it exactly when its output is zero. $\Delta$ is the implementation-shortfall difference against POV on the same stock-day, in bp with positive better. The target is $\Delta\CVaR_{5\%}$ and the pre-registered budget is $\Delta\mathrm{Mean}\ge-0.2$\,bp. No fixed $(b,p)$ schedule is feasible in this window. Both properties of Section~\ref{sec:intro} were measured on these data before the method was built (Appendix~\ref{app:audit}). The data cover 87 trading days from January to October 2026, and the experiments replay about 191{,}000 stock-days. Network weights and thresholds are fit on the 41 days up to May, and June to October are the five test months. The system has three layers, all decided by 09:31. An admission classifier trained on same-tape counterfactual labels chooses the stock-days the policy acts on. PAIN-PPO sets the size of $(b,p)$ with $b\le0.2$, and a regime layer conditions on the first-minute market return and applies the budget per regime bucket. The $b$ upper bound of $0.2$ and the 120-update training length are set by a rule evaluated only on the January--May training months and fixed for all seeds and both arms, including the September and October months evaluated after the freeze (Appendix~\ref{app:exec}).

\begin{figure}[t]
    \centering
    \includegraphics[width=0.9\linewidth]{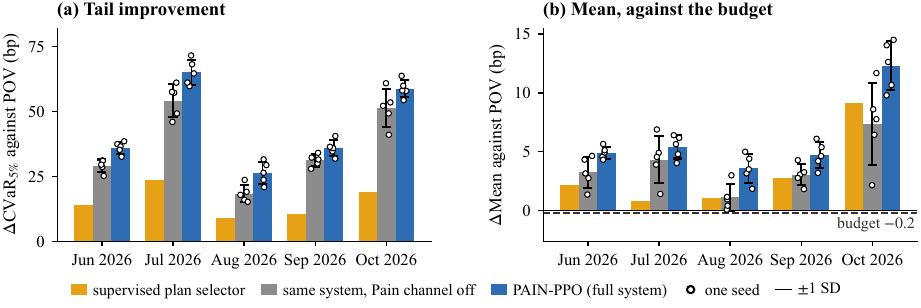}
    \caption{\textbf{A-share execution, five test months} (Section~\ref{sec:exp-exec}). (a) Tail improvement and (b) mean change against POV at 120 updates; September and October were delivered after the configuration was frozen. Dashed, the $-0.2$\,bp budget. Bars are means over 5 seeds, dots are seeds, and whiskers $\pm1$ sample SD. The supervised selector is a single model.}
    \label{fig:exec}
\end{figure}

Figure~\ref{fig:exec} shows the five test months, and all 25 seed-months stay within the pre-registered mean budget on the point estimate. In every month the worst 5\% of stock-days improves against POV, by 65, 26, and 36\,bp in July, August, and June and by 36 and 59\,bp in September and October, a tenth to a fifth of POV's own worst-case loss. PAIN-PPO's tail gain exceeds the supervised selector's in every seed-month, and so does that of the same system retrained without the Pain channel, which makes the retrain a strong baseline for the channel. That retrain stays feasible but keeps only 70\% to 87\% of the tail gain, and the full system's tail exceeds it in all 25 seed-months. Without admission, the August mean falls to $+0.10$\,bp, still within the budget, and all five August seeds break it once the Pain channel is also removed. An added market-impact penalty, permanent or transient and up to 10\,bp per 1\% of window volume, leaves the order of the three systems unchanged in every seed-month, and so does a penalty built from the impact estimated on these data (Appendix~\ref{app:exec}). The gain works like insurance. The system gives up about one basis point of mean on ordinary days and recovers far more in both mean and tail on predicted sharp-drop days. Appendix~\ref{app:exec} gives per-seed and trading-day results and ablations.

\section{Conclusion}

When exogenous randomness dominates, a severe outcome does not say whether the agent's action was at fault. Policy-gradient and failure-memory methods then mistake bad luck for poor decisions, and later updates erase the rare lessons that were the agent's fault. In such environments the useful lessons are the few that survive verification, recur across futures, and are enforced only in context. PAIN builds this principle into policy optimization by connecting counterfactual attribution with persistent, revisable memory. A correction enters memory only when replay under the same realization shows that another action would have done better, and it gains influence only when its direction recurs across realizations. Each stored correction then acts as a local one-sided constraint, while rewards and advantage estimates stay unchanged. PAIN-PPO applies wherever two actions can be compared under the same realization of the world, as in replayable simulators, structural causal models, and historical replay. Its cross-realization gate removes verifier error that varies across realizations, and a fitted model can replace exact replay when its data cover the counterfactual actions (Appendix~\ref{app:sepsis-learned-verifier}). Extending admission to worlds that answer back to the agent's own actions is the next step. One target is the continual training of tool-using LLM agents, where alternative tool calls can be replayed under matched external conditions and the verified corrections retained during later training. A standalone reference implementation of PAIN, the code of the three simulated arenas, their per-seed results, and scripts that regenerate the main tables are available at \url{https://github.com/HaochenYe-1/PAIN-PPO-ICLR2027}.

\clearpage
\subsection*{AI Use Statement}
We used generative AI tools to assist with implementation and debugging, data preparation, feedback on experimental design, hypothesis suggestions during debugging, result interpretation, figure preparation, manuscript drafting and editing, and literature search and reference formatting. The authors reviewed all AI-assisted work and take full responsibility for the final manuscript, code, and results.

\raggedbottom
\bibliographystyle{iclr2027_conference}
\bibliography{ref}

\begin{thebibliography}{49}
\providecommand{\natexlab}[1]{#1}
\providecommand{\url}[1]{\texttt{#1}}
\expandafter\ifx\csname urlstyle\endcsname\relax
  \providecommand{\doi}[1]{doi: #1}\else
  \providecommand{\doi}{doi: \begingroup \urlstyle{rm}\Url}\fi

\bibitem[Achiam et~al.(2017)Achiam, Held, Tamar, and
  Abbeel]{achiam2017constrained}
Joshua Achiam, David Held, Aviv Tamar, and Pieter Abbeel.
\newblock Constrained policy optimization.
\newblock In \emph{Proceedings of the 34th International Conference on Machine
  Learning (ICML)}, 2017.

\bibitem[Almgren et~al.(2005)Almgren, Thum, Hauptmann, and
  Li]{almgren2005direct}
Robert Almgren, Chee Thum, Emmanuel Hauptmann, and Hong Li.
\newblock Direct estimation of equity market impact.
\newblock \emph{Risk}, 18\penalty0 (7):\penalty0 58--62, 2005.

\bibitem[Altman(1999)]{altman1999constrained}
Eitan Altman.
\newblock \emph{Constrained Markov Decision Processes}.
\newblock Chapman and Hall/CRC, 1999.

\bibitem[Andrychowicz et~al.(2017)Andrychowicz, Wolski, Ray, Schneider, Fong,
  Welinder, McGrew, Tobin, Abbeel, and Zaremba]{andrychowicz2017hindsight}
Marcin Andrychowicz, Filip Wolski, Alex Ray, Jonas Schneider, Rachel Fong,
  Peter Welinder, Bob McGrew, Josh Tobin, Pieter Abbeel, and Wojciech Zaremba.
\newblock Hindsight experience replay.
\newblock In \emph{Advances in Neural Information Processing Systems
  (NeurIPS)}, 2017.

\bibitem[B{\"a}uerle \& Ott(2011)B{\"a}uerle and Ott]{bauerle2011markov}
Nicole B{\"a}uerle and Jonathan Ott.
\newblock Markov decision processes with average-value-at-risk criteria.
\newblock \emph{Mathematical Methods of Operations Research}, 74\penalty0
  (3):\penalty0 361--379, 2011.

\bibitem[Bellemare et~al.(2017)Bellemare, Dabney, and
  Munos]{bellemare2017distributional}
Marc~G. Bellemare, Will Dabney, and R{\'e}mi Munos.
\newblock A distributional perspective on reinforcement learning.
\newblock In \emph{Proceedings of the 34th International Conference on Machine
  Learning (ICML)}, 2017.

\bibitem[Bouchaud et~al.(2004)Bouchaud, Gefen, Potters, and
  Wyart]{bouchaud2004fluctuations}
Jean-Philippe Bouchaud, Yuval Gefen, Marc Potters, and Matthieu Wyart.
\newblock Fluctuations and response in financial markets: the subtle nature of
  `random' price changes.
\newblock \emph{Quantitative Finance}, 4\penalty0 (2):\penalty0 176--190, 2004.

\bibitem[Bruns-Smith(2021)]{brunssmith2021causality}
David~A. Bruns-Smith.
\newblock Model-free and model-based policy evaluation when causality is
  uncertain.
\newblock In \emph{Proceedings of the 38th International Conference on Machine
  Learning (ICML)}, 2021.

\bibitem[Buesing et~al.(2019)Buesing, Weber, Zwols, Heess, Racani{\`e}re, Guez,
  and Lespiau]{buesing2019woulda}
Lars Buesing, Th{\'e}ophane Weber, Yori Zwols, Nicolas Heess, S{\'e}bastien
  Racani{\`e}re, Arthur Guez, and Jean-Baptiste Lespiau.
\newblock Woulda, coulda, shoulda: Counterfactually-guided policy search.
\newblock In \emph{International Conference on Learning Representations
  (ICLR)}, 2019.

\bibitem[Busseti \& Lillo(2012)Busseti and Lillo]{busseti2012calibration}
Enzo Busseti and Fabrizio Lillo.
\newblock Calibration of optimal execution of financial transactions in the
  presence of transient market impact.
\newblock \emph{Journal of Statistical Mechanics: Theory and Experiment},
  2012\penalty0 (09):\penalty0 P09010, 2012.

\bibitem[Chaudhry et~al.(2019)Chaudhry, Ranzato, Rohrbach, and
  Elhoseiny]{chaudhry2019efficient}
Arslan Chaudhry, Marc'Aurelio Ranzato, Marcus Rohrbach, and Mohamed Elhoseiny.
\newblock Efficient lifelong learning with {A-GEM}.
\newblock In \emph{International Conference on Learning Representations
  (ICLR)}, 2019.

\bibitem[Chow et~al.(2018)Chow, Ghavamzadeh, Janson, and Pavone]{chow2017risk}
Yinlam Chow, Mohammad Ghavamzadeh, Lucas Janson, and Marco Pavone.
\newblock Risk-constrained reinforcement learning with percentile risk
  criteria.
\newblock \emph{Journal of Machine Learning Research}, 18\penalty0
  (167):\penalty0 1--51, 2018.

\bibitem[Dabney et~al.(2018)Dabney, Rowland, Bellemare, and
  Munos]{dabney2018distributional}
Will Dabney, Mark Rowland, Marc~G. Bellemare, and R{\'e}mi Munos.
\newblock Distributional reinforcement learning with quantile regression.
\newblock In \emph{Proceedings of the 32nd AAAI Conference on Artificial
  Intelligence (AAAI)}, 2018.

\bibitem[Dohare et~al.(2024)Dohare, Hernandez-Garcia, Lan, Rahman, Mahmood, and
  Sutton]{dohare2024loss}
Shibhansh Dohare, J.~Fernando Hernandez-Garcia, Qingfeng Lan, Parash Rahman,
  A.~Rupam Mahmood, and Richard~S. Sutton.
\newblock Loss of plasticity in deep continual learning.
\newblock \emph{Nature}, 632\penalty0 (8026):\penalty0 768--774, 2024.

\bibitem[Glasserman(2004)]{glasserman2004monte}
Paul Glasserman.
\newblock \emph{Monte Carlo Methods in Financial Engineering}.
\newblock Springer, 2004.

\bibitem[Greenberg et~al.(2022)Greenberg, Chow, Ghavamzadeh, and
  Mannor]{greenberg2022cesor}
Ido Greenberg, Yinlam Chow, Mohammad Ghavamzadeh, and Shie Mannor.
\newblock Efficient risk-averse reinforcement learning.
\newblock In \emph{Advances in Neural Information Processing Systems
  (NeurIPS)}, 2022.

\bibitem[He et~al.(2024)He, Wu, Huang, Hu, Wang, Sangiovanni-Vincentelli, and
  Lv]{he2024fear}
Xiangkun He, Jingda Wu, Zhiyu Huang, Zhongxu Hu, Jun Wang, Alberto
  Sangiovanni-Vincentelli, and Chen Lv.
\newblock Fear-neuro-inspired reinforcement learning for safe autonomous
  driving.
\newblock \emph{IEEE Transactions on Pattern Analysis and Machine
  Intelligence}, 46\penalty0 (1):\penalty0 267--279, 2024.

\bibitem[Juliani \& Ash(2024)Juliani and Ash]{juliani2024study}
Arthur Juliani and Jordan~T. Ash.
\newblock A study of plasticity loss in on-policy deep reinforcement learning.
\newblock In \emph{Advances in Neural Information Processing Systems
  (NeurIPS)}, 2024.

\bibitem[Kaiser et~al.(2017)Kaiser, Nachum, Roy, and
  Bengio]{kaiser2017learning}
{\L}ukasz Kaiser, Ofir Nachum, Aurko Roy, and Samy Bengio.
\newblock Learning to remember rare events.
\newblock In \emph{International Conference on Learning Representations
  (ICLR)}, 2017.

\bibitem[Kausik et~al.(2024)Kausik, Lu, Tan, Makar, Wang, and
  Tewari]{kausik2024confounding}
Chinmaya Kausik, Yangyi Lu, Kevin Tan, Maggie Makar, Yixin Wang, and Ambuj
  Tewari.
\newblock Offline policy evaluation and optimization under confounding.
\newblock In \emph{Proceedings of the 27th International Conference on
  Artificial Intelligence and Statistics (AISTATS)}, 2024.

\bibitem[Kim \& Oh(2022)Kim and Oh]{kim2022trc}
Dohyeong Kim and Songhwai Oh.
\newblock {TRC}: Trust region conditional value at risk for safe reinforcement
  learning.
\newblock \emph{IEEE Robotics and Automation Letters}, 7\penalty0 (2):\penalty0
  2621--2628, 2022.

\bibitem[Kim et~al.(2023)Kim, Lee, and Oh]{kim2023sdac}
Dohyeong Kim, Kyungjae Lee, and Songhwai Oh.
\newblock Trust region-based safe distributional reinforcement learning for
  multiple constraints.
\newblock In \emph{Advances in Neural Information Processing Systems
  (NeurIPS)}, 2023.

\bibitem[Kim et~al.(2024)Kim, Cho, Han, Chung, Lee, and Oh]{kim2024srcpo}
Dohyeong Kim, Taehyun Cho, Seungyub Han, Hojun Chung, Kyungjae Lee, and
  Songhwai Oh.
\newblock Spectral-risk safe reinforcement learning with convergence
  guarantees.
\newblock In \emph{Advances in Neural Information Processing Systems
  (NeurIPS)}, 2024.

\bibitem[Kingma \& Ba(2015)Kingma and Ba]{kingma2015adam}
Diederik~P. Kingma and Jimmy Ba.
\newblock Adam: A method for stochastic optimization.
\newblock In \emph{International Conference on Learning Representations
  (ICLR)}, 2015.

\bibitem[Kirkpatrick et~al.(2017)Kirkpatrick, Pascanu, Rabinowitz, Veness,
  Desjardins, Rusu, Milan, Quan, Ramalho, Grabska-Barwinska, Hassabis, Clopath,
  Kumaran, and Hadsell]{kirkpatrick2017ewc}
James Kirkpatrick, Razvan Pascanu, Neil Rabinowitz, Joel Veness, Guillaume
  Desjardins, Andrei~A. Rusu, Kieran Milan, John Quan, Tiago Ramalho, Agnieszka
  Grabska-Barwinska, Demis Hassabis, Claudia Clopath, Dharshan Kumaran, and
  Raia Hadsell.
\newblock Overcoming catastrophic forgetting in neural networks.
\newblock \emph{Proceedings of the National Academy of Sciences}, 114\penalty0
  (13):\penalty0 3521--3526, 2017.

\bibitem[Lin et~al.(2018)Lin, Zhao, Yang, and Zhang]{lin2018episodic}
Zichuan Lin, Tianqi Zhao, Guangwen Yang, and Lintao Zhang.
\newblock Episodic memory deep {Q}-networks.
\newblock In \emph{Proceedings of the 27th International Joint Conference on
  Artificial Intelligence (IJCAI)}, 2018.

\bibitem[Lopez-Paz \& Ranzato(2017)Lopez-Paz and Ranzato]{lopezpaz2017gradient}
David Lopez-Paz and Marc'Aurelio Ranzato.
\newblock Gradient episodic memory for continual learning.
\newblock In \emph{Advances in Neural Information Processing Systems
  (NeurIPS)}, 2017.

\bibitem[Luo \& Delage(2026)Luo and Delage]{luo2026quantilegradients}
Yudong Luo and Erick Delage.
\newblock Boosting {CVaR} policy optimization with quantile gradients.
\newblock In \emph{Proceedings of the 43rd International Conference on Machine
  Learning (ICML)}, 2026.

\bibitem[Lyle et~al.(2023)Lyle, Zheng, Nikishin, {Avila Pires}, Pascanu, and
  Dabney]{lyle2023understanding}
Clare Lyle, Zeyu Zheng, Evgenii Nikishin, Bernardo {Avila Pires}, Razvan
  Pascanu, and Will Dabney.
\newblock Understanding plasticity in neural networks.
\newblock In \emph{Proceedings of the 40th International Conference on Machine
  Learning (ICML)}, 2023.

\bibitem[Mead et~al.(2025)Mead, Costen, Lacerda, and
  Hawes]{mead2025returncapping}
Harry Mead, Clarissa Costen, Bruno Lacerda, and Nick Hawes.
\newblock Return capping: Sample efficient {CVaR} policy gradient optimisation.
\newblock In \emph{Proceedings of the 42nd International Conference on Machine
  Learning (ICML)}, 2025.

\bibitem[Mesnard et~al.(2021)Mesnard, Weber, Viola, Thakoor, Saade,
  Harutyunyan, Dabney, Stepleton, Heess, Guez, Moulines, Hutter, Buesing, and
  Munos]{mesnard2021counterfactual}
Thomas Mesnard, Th{\'e}ophane Weber, Fabio Viola, Shantanu Thakoor, Alaa Saade,
  Anna Harutyunyan, Will Dabney, Tom Stepleton, Nicolas Heess, Arthur Guez,
  {\'E}ric Moulines, Marcus Hutter, Lars Buesing, and R{\'e}mi Munos.
\newblock Counterfactual credit assignment in model-free reinforcement
  learning.
\newblock In \emph{Proceedings of the 38th International Conference on Machine
  Learning (ICML)}, 2021.

\bibitem[Miao(2026)]{miao2026fema}
Chenyang Miao.
\newblock Learning from failures: Efficient reinforcement learning control with
  episodic memory.
\newblock \emph{arXiv preprint arXiv:2603.07110}, 2026.

\bibitem[Ng \& Jordan(2000)Ng and Jordan]{ng2000pegasus}
Andrew~Y. Ng and Michael~I. Jordan.
\newblock {PEGASUS}: A policy search method for large {MDP}s and {POMDP}s.
\newblock In \emph{Proceedings of the 16th Conference on Uncertainty in
  Artificial Intelligence (UAI)}, 2000.

\bibitem[Oberst \& Sontag(2019)Oberst and Sontag]{oberst2019counterfactual}
Michael Oberst and David Sontag.
\newblock Counterfactual off-policy evaluation with {Gumbel-Max} structural
  causal models.
\newblock In \emph{Proceedings of the 36th International Conference on Machine
  Learning (ICML)}, 2019.

\bibitem[Pearl(2009)]{pearl2009causality}
Judea Pearl.
\newblock \emph{Causality: Models, Reasoning, and Inference}.
\newblock Cambridge University Press, 2nd edition, 2009.

\bibitem[Pritzel et~al.(2017)Pritzel, Uria, Srinivasan, Badia, Vinyals,
  Hassabis, Wierstra, and Blundell]{pritzel2017neural}
Alexander Pritzel, Benigno Uria, Sriram Srinivasan, Adri{\`a}~Puigdom{\`e}nech
  Badia, Oriol Vinyals, Demis Hassabis, Daan Wierstra, and Charles Blundell.
\newblock Neural episodic control.
\newblock In \emph{Proceedings of the 34th International Conference on Machine
  Learning (ICML)}, 2017.

\bibitem[Rockafellar \& Uryasev(2000)Rockafellar and
  Uryasev]{rockafellar2000cvar}
R.~Tyrrell Rockafellar and Stanislav Uryasev.
\newblock Optimization of conditional value-at-risk.
\newblock \emph{Journal of Risk}, 2\penalty0 (3):\penalty0 21--41, 2000.

\bibitem[Rockafellar \& Uryasev(2002)Rockafellar and
  Uryasev]{rockafellar2002general}
R.~Tyrrell Rockafellar and Stanislav Uryasev.
\newblock Conditional value-at-risk for general loss distributions.
\newblock \emph{Journal of Banking \& Finance}, 26\penalty0 (7):\penalty0
  1443--1471, 2002.

\bibitem[Schaul et~al.(2016)Schaul, Quan, Antonoglou, and
  Silver]{schaul2016prioritized}
Tom Schaul, John Quan, Ioannis Antonoglou, and David Silver.
\newblock Prioritized experience replay.
\newblock In \emph{International Conference on Learning Representations
  (ICLR)}, 2016.

\bibitem[Schulman et~al.(2016)Schulman, Moritz, Levine, Jordan, and
  Abbeel]{schulman2015gae}
John Schulman, Philipp Moritz, Sergey Levine, Michael Jordan, and Pieter
  Abbeel.
\newblock High-dimensional continuous control using generalized advantage
  estimation.
\newblock In \emph{International Conference on Learning Representations
  (ICLR)}, 2016.

\bibitem[Schulman et~al.(2017)Schulman, Wolski, Dhariwal, Radford, and
  Klimov]{schulman2017ppo}
John Schulman, Filip Wolski, Prafulla Dhariwal, Alec Radford, and Oleg Klimov.
\newblock Proximal policy optimization algorithms.
\newblock \emph{arXiv preprint arXiv:1707.06347}, 2017.

\bibitem[Seitzer et~al.(2021)Seitzer, Sch{\"o}lkopf, and
  Martius]{seitzer2021influence}
Maximilian Seitzer, Bernhard Sch{\"o}lkopf, and Georg Martius.
\newblock Causal influence detection for improving efficiency in reinforcement
  learning.
\newblock In \emph{Advances in Neural Information Processing Systems
  (NeurIPS)}, 2021.

\bibitem[Seymour(2019)]{seymour2019pain}
Ben Seymour.
\newblock Pain: A precision signal for reinforcement learning and control.
\newblock \emph{Neuron}, 101\penalty0 (6):\penalty0 1029--1041, 2019.

\bibitem[Tamar et~al.(2015)Tamar, Glassner, and Mannor]{tamar2015cvar}
Aviv Tamar, Yonatan Glassner, and Shie Mannor.
\newblock Optimizing the {CVaR} via sampling.
\newblock In \emph{Proceedings of the 29th AAAI Conference on Artificial
  Intelligence (AAAI)}, 2015.

\bibitem[Tessler et~al.(2019)Tessler, Mankowitz, and Mannor]{tessler2019reward}
Chen Tessler, Daniel~J. Mankowitz, and Shie Mannor.
\newblock Reward constrained policy optimization.
\newblock In \emph{International Conference on Learning Representations
  (ICLR)}, 2019.

\bibitem[T{\'o}th et~al.(2011)T{\'o}th, Lemp{\'e}ri{\`e}re, Deremble,
  de~Lataillade, Kockelkoren, and Bouchaud]{toth2011anomalous}
Bence T{\'o}th, Yves Lemp{\'e}ri{\`e}re, Cyril Deremble, Joachim de~Lataillade,
  Julien Kockelkoren, and Jean-Philippe Bouchaud.
\newblock Anomalous price impact and the critical nature of liquidity in
  financial markets.
\newblock \emph{Physical Review X}, 1\penalty0 (2):\penalty0 021006, 2011.

\bibitem[Vaskov et~al.(2024)Vaskov, Schwarting, and Baker]{vaskov2024donoharm}
Sean Vaskov, Wilko Schwarting, and Chris Baker.
\newblock Do no harm: A counterfactual approach to safe reinforcement learning.
\newblock In \emph{Proceedings of the 6th Annual Learning for Dynamics and
  Control Conference (L4DC)}, 2024.

\bibitem[Yu et~al.(2020)Yu, Kumar, Gupta, Levine, Hausman, and
  Finn]{yu2020gradient}
Tianhe Yu, Saurabh Kumar, Abhishek Gupta, Sergey Levine, Karol Hausman, and
  Chelsea Finn.
\newblock Gradient surgery for multi-task learning.
\newblock In \emph{Advances in Neural Information Processing Systems
  (NeurIPS)}, 2020.

\bibitem[Zhang et~al.(2020)Zhang, Lyle, Sodhani, Filos, Kwiatkowska, Pineau,
  Gal, and Precup]{zhang2020invariant}
Amy Zhang, Clare Lyle, Shagun Sodhani, Angelos Filos, Marta Kwiatkowska, Joelle
  Pineau, Yarin Gal, and Doina Precup.
\newblock Invariant causal prediction for block {MDP}s.
\newblock In \emph{Proceedings of the 37th International Conference on Machine
  Learning (ICML)}, 2020.

\end{thebibliography}

\appendix

\section{Notation}
\label{app:notation}
\begingroup
\scriptsize
\setlength{\tabcolsep}{4pt}
\renewcommand{\arraystretch}{1.12}
\noindent
\begin{tabular*}{\linewidth}{@{\extracolsep{\fill}}>{\raggedright\arraybackslash}p{2.3cm}>{\raggedright\arraybackslash}p{4.15cm}>{\raggedright\arraybackslash}p{2.3cm}>{\raggedright\arraybackslash}p{4.15cm}@{}}
\toprule
\multicolumn{2}{@{}l}{\textit{Backbone and objective (Section~\ref{sec:problem})}} & \multicolumn{2}{l}{\textit{Verified corrections and memory (Section~\ref{sec:verify})}}\\
\midrule
$s_t,\ a_t,\ r_t$ & state, action, and reward at step $t$ & $a_0$ & executed action at the inspected step\\
$\gamma$ & discount factor & $a_1,\ldots,a_K$ & the $K$ local probe actions\\
$\pi_\theta,\ \theta$ & policy and its parameters & $G_i$ & gain of probe $i$, $\Delta_t(a_i;a_0,\omega)$\\
$G_t,\ G_0$ & return from step $t$, episode return & $h_i,\ G_{\mathrm{com}},\ \epsilon_{\mathrm{noise}}$ & excess gain, gain shared by the probe set, and verifier tolerance, Eq.~\eqref{eq:verified-correction}\\
$J(\theta)$ & expected return $\E_{\pi_\theta}[G_0]$ & $\epsilon_{\mathrm{num}}$ & numerical stabilizer\\
$u,\ \mathcal B_u,\ \theta_u$ & update index, on-policy batch and actor at update $u$ & $a^\star,\ a_j^\star$ & corrective target, Eq.~\eqref{eq:verified-correction}, and the one stored in entry $j$\\
$\widehat A_t$ & advantage estimate & $\mem_u,\ j$ & correction memory after update $u$, one entry\\
$r_t(\theta),\ \epsilon_{\mathrm{clip}}$ & PPO importance ratio and clip radius & $n_j,\ n_{\min}$ & distinct realizations supporting entry $j$, support floor\\
$L^{\mathrm{clip}},\ L_{\mathrm{PPO}},\ \gA$ & clipped surrogate, PPO loss $-L^{\mathrm{clip}}$, its gradient & $\bar P_j,\ P_j,\ n_{\mathrm{scale}}$ & mean and consolidated evidence strength, saturation scale\\
$\CVaR_\alpha,\ \alpha$ & lower-tail CVaR and its level & $w_j$ & evidence weight of entry $j$, zero until authorized\\
$J_{\mathrm{ref}},\ \varepsilon$ & reference-policy return, mean-budget slack & $\gamma_j,\ u_j$ & retention factor, last re-verification update\\
$\widehat A_t^{\,\mathrm{risk}},\ \kappa_{\mathrm{tail}},\ \lambda$ & Lagrangian advantage, tail weight, scaled dual coefficient & $U$ & memory-refresh interval in updates\\
\addlinespace[2pt]
\multicolumn{2}{@{}l}{\textit{Counterfactual interface (Section~\ref{sec:cfaccess})}} & \multicolumn{2}{l}{\textit{Constraints and update (Sections~\ref{sec:constraint}--\ref{sec:arbitrate})}}\\
\midrule
$F,\ \zeta_t$ & transition map and exogenous randomness & $z_\theta(s)$ & policy output in which corrections are measured\\
$\omega$ & recorded realization of an episode's exogenous randomness & $s_j,\ z_j^{\mathrm{bad}},\ z_j^{\mathrm{target}}$ & stored state, executed output, target output\\
$J(a;\omega,t)$ & return after replacing $a_0$ by $a$ at step $t$ under $\omega$ & $d_j,\ \hat d_j,\ \eta$ & corrective displacement, its direction, retention fraction\\
$\Delta_t(a;a_0,\omega)$ & same-realization counterfactual gain, Eq.~\eqref{eq:cfgain} & $\psi_j(\theta),\ L_{\chP},\ \gP$ & constraint value and loss, Eq.~\eqref{eq:pain-constraint}, and its gradient\\
 & & $\alpha_{\chP},\ \rho_{\chP}$ & nominal correction strength, relative norm cap\\
 & & $g_{\chP}^{\mathrm{corr}}$ & bounded correction, Eq.~\eqref{eq:pain-update}\\
 & & $g_{\mathrm{final}}$ & final update, Eq.~\eqref{eq:pain-update}\\
 & & $a^{\mathrm{ref}},\ s_{\mathrm{act}}$ & reference action and action scaling of the bounded residual\\
\addlinespace[2pt]
\multicolumn{4}{@{}l}{\textit{Analysis (Section~\ref{sec:theory}, Appendix~\ref{app:proofs})}}\\
\midrule
$t$ & update index in Section~\ref{sec:theory} and Appendix~\ref{app:proofs} & $f,\ f^\star,\ J^\star$ & $f=-J$ and the optimal values\\
$\eta_t,\ \eta_0$ & step size at update $t$ and its initial value & $G_{\chA},\ v_t,\ \bar v_T$ & bound on $\|g_{\chA,t}\|$, gradient-error bound, its weighted average\\
$g_{\chA,t},\ L_{\chP,t}$ & PPO gradient and constraint loss at update $t$ & $T,\ S_T$ & number of updates, accumulated step size\\
$\beta_t$ & adaptive regularization weight, Proposition~\ref{prop:regularization-retention} & $\mathcal V_T,\ \Delta_0$ & variation of the regularizer, initial regularized gap\\
$g_t,\ g_t^{\mathrm{PAIN}}$ & population gradient and the PAIN direction built from it & $L,\ H$ & common smoothness constant (Appendix~\ref{app:proofs}), episode horizon\\
$\tau,\ B$ & first actor update with the correction, batch size (Section~\ref{sec:theory-separation}) & $\sigma_E,\ \delta$ & reward-noise half-width and failure probability (Proposition~\ref{prop:shared-separation})\\
$\hat g_{\chP,t},\ \rho_t^\star$ & unit constraint gradient $g_{\chP,t}/\|g_{\chP,t}\|$, cost-to-budget ratio (Section~\ref{sec:theory-budget}) & $\mathbb E_t,\ N_t$ & expectation over batch $t$ given the past, mean norm of $g_{\chA,t}$\\
\addlinespace[2pt]
\multicolumn{4}{@{}l}{\textit{Experiments (Section~\ref{sec:experiments})}}\\
\midrule
$v,\ c,\ \bar v$ & corridor speed, benign control, and mean speed so far (Section~\ref{sec:exp-corridor}) & $\sigma$ & verifier-noise standard deviation (Section~\ref{sec:exp-stress})\\
FLAT, L, U, H & corridor regime labels, set upright & $b,\ p$ & execution: participation speed and passive share (Section~\ref{sec:exp-exec})\\
$\lambda$ (Section~\ref{sec:exp-sepsis}) & sepsis dial on the share of avoidable deaths & $\Delta,\ m_1$ & implementation-shortfall difference against POV (bp), first-minute market return (bp, mean over the day's stock-days)\\
\bottomrule
\end{tabular*}
\endgroup

\medskip
\noindent Upright subscripts $\chA$ and $\chP$ label the advantage (PPO) channel and the Pain channel. A few letters change meaning with their argument or scope. The reward is $r_t$ and the PPO ratio is $r_t(\theta)$. The counterfactual gain $\Delta_t(\cdot)$ always carries its arguments, and $\Delta_0$ is the initial gap of Section~\ref{sec:theory}. The index $t$ counts steps within an episode except in Section~\ref{sec:theory} and Appendix~\ref{app:proofs}, where it counts updates, and the step size $\eta_t$ always carries its index, unlike the retention fraction $\eta$. In Appendix~\ref{app:impl}, $\tau_u$ is the coefficient of $\gP$ in the general update, unrelated to $\tau$. The complete instance of Appendix~\ref{app:theory-instance} has a single entry, so its strength $P$ and retention factor $\gamma$ drop the index $j$. A subscript $e$ indexes the evidence records of an entry, whereas $e$ raised to a power is Euler's number. In the sepsis simulator $\lambda$ also names the mixing dial of Section~\ref{sec:exp-sepsis}. The corridor regimes FLAT, L, U, and H are labels set in roman type, distinct from the smoothness constant $L$, the refresh interval $U$, and the horizon $H$. In Section~\ref{sec:execution} and Appendix~\ref{app:exec} a bare $\Delta$ is the paired implementation-shortfall difference against POV. The teaching share is defined in Section~\ref{sec:arbitrate}; $\tau_\lambda$ is the time constant of the weight discount in Appendix~\ref{app:exec-scope}. In Section~\ref{sec:theory-tail} and Appendices~\ref{app:budget-proofs} and~\ref{app:tail-instance}, $v$, $r$, $q$, $c$, $b$, and $D$ are the probabilities and returns of the tail-risk model, $l$, $a$, and $h$ are probability levels of its teaching interval, $k$ is the number of screened returns, $e$ with a subscript is a failure-probability budget, $\vartheta$ with or without a subscript is an exponential rate, $\tau_-$, $\tau_+$, and $\tau_{\mathrm{out}}$ are hitting and exit times, and $\xi$ is the sharing coefficient of Corollary~\ref{cor:tail-shared}, unrelated to $\xi_u$ in Appendix~\ref{app:impl}. Symbols used only inside one arena (Appendix~\ref{app:arenas}), the audit (Appendix~\ref{app:audit}), or a single proof are defined where they appear.

\section{Related Work}
\label{sec:related}
\paragraph{Risk-sensitive and constrained RL.}
PAIN-PPO builds on risk-sensitive and constrained reinforcement learning, where CVaR and related criteria are used to control tail risk through policy gradients, state augmentation, or constrained optimization \citep{rockafellar2000cvar,tamar2015cvar,chow2017risk,bauerle2011markov, altman1999constrained,achiam2017constrained,tessler2019reward}.
Trust-region methods constrain CVaR directly, for example under a Gaussian approximation of the cost return \citep{kim2022trc}. Distributional critics represent the return distribution directly, with quantile critics representing its quantiles, and provide a natural representation for tail-sensitive objectives \citep{bellemare2017distributional,dabney2018distributional,kim2023sdac,kim2024srcpo}; see Section~\ref{sec:pg}.
This literature primarily asks how a policy should respond to risky outcome distributions, rather than whether a particular realized tail event was actually caused by the agent's action. A related distinction arises in memory-based RL. Prioritized replay emphasizes surprising transitions \citep{schaul2016prioritized}, while episodic-control methods retain and reuse selected experiences \citep{pritzel2017neural,lin2018episodic}, building on memory modules for rare events in supervised one-shot learning \citep{kaiser2017learning}. FEMA \citep{miao2026fema}, the closest method in spirit, stores short segments of failure episodes and retrieves similar experiences to discourage repeated failures. Such methods generally use observed outcomes to determine which experiences deserve emphasis or retention. PAIN-PPO instead inserts counterfactual verification and cross-realization consolidation between an observed failure and its admission into persistent memory. This distinction matters when severe outcomes are frequently driven by exogenous uncertainty rather than by avoidable actions, as explicitly tested in Section~\ref{sec:exp-corridor}.

\paragraph{Causal and counterfactual RL.}
The verification step connects PAIN-PPO to causal and counterfactual reinforcement learning. Structural-causal approaches use logged trajectories to construct counterfactual scenarios for policy evaluation, policy search, or high-risk decision review \citep{buesing2019woulda,oberst2019counterfactual}. Work on confounded MDPs studies when policy values remain identifiable, or can only be bounded, under latent confounding \citep{brunssmith2021causality,kausik2024confounding}, while causal-invariance methods identify the state variables that causally determine future return \citep{zhang2020invariant}, and influence detection identifies when and what the agent can influence with its actions \citep{seitzer2021influence}. Counterfactual safe RL similarly distinguishes harm induced by the learner from violations that would have occurred under a default policy \citep{vaskov2024donoharm}. Related ideas also appear in hindsight relabeling and counterfactual credit assignment, which use alternative outcomes or actions to improve learning signals \citep{andrychowicz2017hindsight,mesnard2021counterfactual}, as well as in paired-rollout and common-random-number constructions that reduce variation when alternative policies or actions are compared \citep[\S7.1.1]{ng2000pegasus,glasserman2004monte}.

These approaches address whether, and in what sense, an action mattered for an observed outcome. PAIN-PPO focuses on the downstream question: \emph{when should an episode-level counterfactual correction acquire persistent authority over future policy updates?} This distinction becomes important once counterfactual evidence is stored rather than used only for a local update. An erroneous causal estimate used once affects a limited learning step; once admitted into persistent memory, the same error may influence many subsequent updates. PAIN therefore couples within-realization counterfactual verification with recurrence across distinct realizations before a lesson is allowed to constrain future learning.

\paragraph{Memory protection and continual learning.}
The mechanism used to enforce an admitted lesson is related to gradient-based continual learning. GEM and A-GEM protect episodic memories by constraining new-task gradients \citep{lopezpaz2017gradient,chaudhry2019efficient}, while PCGrad removes components of gradients that conflict across objectives or tasks \citep{yu2020gradient}. PAIN-PPO also adds a constraining gradient to the update, but it caps that gradient's norm relative to the PPO gradient instead of projecting, and it changes what is permitted to generate the constraining gradient. Its memory is formed from counterfactually verified failures within a single task, represents local corrective directions rather than simply replaying stored samples, and acquires authority through recurrence across distinct realizations. Thus, the central question differs from standard continual learning: rather than preserving performance on previous tasks, PAIN asks when a specific verified lesson should be protected from subsequent policy updates.
This perspective is also distinct from the broader plasticity literature, which studies how neural networks lose their capacity to adapt during continued training \citep{lyle2023understanding,dohare2024loss,juliani2024study}. Our concern is narrower: how much a previously verified corrective lesson may be overwritten while the underlying policy remains plastic. Fear-inspired safe RL anticipates danger before an action is taken \citep{he2024fear}; PAIN is retrospective, asking which realized failures were actually avoidable and which of those lessons should persist. We use the pain metaphor only in this computational sense \citep{seymour2019pain}.

\section{Proofs}
\label{app:proofs}
All norms are Euclidean, and $\ell(v)=(1+e^{-v})^{-1}$.

\subsection{Proofs for the Adaptive PAIN Update}
\label{app:finite-time-proof}
\label{app:algorithm1-analysis}
Write $g_{\chP,t}=\nabla L_{\chP,t}(\theta_t)$ and $\widehat g_t=g_{\chA,t}$.
\begin{proof}[Proof of Proposition~\ref{prop:regularization-retention}]
For $g_{\chP,t}\ne0$, Eq.~\eqref{eq:pain-update} gives $g_{\mathrm{final},t}=\widehat g_t+\beta_tg_{\chP,t}$, where
\[
\beta_t=\min\left\{\alpha_{\chP},\frac{\rho_{\chP}\|\widehat g_t\|}{\|g_{\chP,t}\|}\right\}\ge0.
\]
Set $\beta_t=0$ when $g_{\chP,t}=0$. Holding this coefficient fixed in differentiation proves the regularization identity. Moreover,
$\langle g_{\chP,t},-g_{\mathrm{final},t}\rangle=\langle g_{\chP,t},-\widehat g_t\rangle-\beta_t\|g_{\chP,t}\|^2$.
For the norm bound, the added correction has norm at most $\rho_{\chP}\|\widehat g_t\|$, so
\[
\|g_{\mathrm{final},t}\|\le(1+\rho_{\chP})\|\widehat g_t\|.
\]
Finally, $\nabla[\psi]_+^2=2[\psi]_+\nabla\psi$ vanishes at every satisfied constraint, including its boundary. Thus $g_{\chP,t}=0$ when all authorized constraints are satisfied.
\end{proof}
\begin{remark}
The inner-product comparison controls the first-order change of the aggregate memory loss; individual constraint gradients may cancel.
\end{remark}

We first record sufficient conditions for the common smoothness constant used below.
Assume $f\ge f^\star$, $\|\widehat g_t\|\le G_{\chA}$, $\mathbb E\|\widehat g_t-\nabla f(\theta_t)\|^2\le v_t$, and nonnegative memory losses with uniformly Lipschitz gradients on a common domain containing all update segments. For example, in a horizon-$H$ MDP, bounded discounted return $|G_0|\le R_H$, parameter-independent policy support, valid differentiation under expectation, and bounds $\|\nabla\log\pi\|\le C_s$, $\|\nabla^2\log\pi\|_{\mathrm{op}}\le C_{ss}$ give $L_f=R_H(H^2C_s^2+HC_{ss})$. For $L_{\chP,t}=\sum_j a_{t,j}[\psi_{t,j}]_+^2$ with $a_{t,j}\ge0$, $\sum_j a_{t,j}\le1$, bounds $[\psi_{t,j}]_+\le C_0$, $\|\nabla\psi_{t,j}\|\le C_1$, and $\operatorname{Lip}(\nabla\psi_{t,j})\le C_2$ give $L_{\mathrm{mem}}=2(C_1^2+C_0C_2)$. Since
\[
0\le\beta_t\le\bar\beta:=\alpha_{\chP},
\]
one may take $L=L_f+\bar\beta L_{\mathrm{mem}}$ for the frozen objectives. Estimation bias is included in $v_t$.

\begin{corollary}[Vanishing weighted update residual]
\label{cor:vanishing-residual}
Under Theorem~\ref{thm:dynamic-stationarity}, if $S_T\to\infty$, $\mathcal V_T=o(S_T)$, and $\bar v_T\to0$, then $S_T^{-1}\sum_{t<T}\eta_t\mathbb E\|g_t^{\mathrm{PAIN}}\|^2\to0$.
\end{corollary}

\begin{proof}[Proof of Theorem~\ref{thm:dynamic-stationarity}]
Set $\Phi_t=f+\beta_tL_{\chP,t}$, $\varphi_t=\nabla\Phi_t(\theta_t)$, and $e_t=\widehat g_t-\nabla f(\theta_t)$, holding $\beta_t$ fixed in differentiation. The update is $\theta_{t+1}=\theta_t-\eta_t(\varphi_t+e_t)$. Smoothness and $\eta_tL\le1$ imply pathwise
\[
\Phi_t(\theta_{t+1})\le\Phi_t(\theta_t)-\frac{\eta_t}{2}\|\varphi_t\|^2+\frac{\eta_t}{2}\|e_t\|^2.
\]
For $t\ge1$, let $\delta_t=[\beta_tL_{\chP,t}(\theta_t)-\beta_{t-1}L_{\chP,t-1}(\theta_t)]_+$. Then $\Phi_t(\theta_t)\le\Phi_{t-1}(\theta_t)+\delta_t$. Telescoping, using $\Phi_{T-1}(\theta_T)\ge f^\star$, and taking expectations yields
\[
\frac1{S_T}\sum_{t<T}\eta_t\mathbb E\|\varphi_t\|^2
\le\frac{2(\Delta_0+\mathcal V_T)}{S_T}+\bar v_T.
\]
Let $\mathcal A_t(v)$ be the update map with current memory fixed, and $C_t(v)=\mathcal A_t(v)-v$. For $g_{\chP,t}\ne0$, with $\hat g_{\chP,t}=g_{\chP,t}/\|g_{\chP,t}\|$,
\[
C_t(v)=\min\{\alpha_{\chP}\|g_{\chP,t}\|,\rho_{\chP}\|v\|\}\,\hat g_{\chP,t}.
\]
Thus $C_t$ is $\rho_{\chP}$-Lipschitz, hence also $(1+\rho_{\chP})$-Lipschitz, also when $g_{\chP,t}=0$. Since $\varphi_t=\nabla f(\theta_t)+C_t(\widehat g_t)$ and $g_t^{\mathrm{PAIN}}=\nabla f(\theta_t)+C_t(\nabla f(\theta_t))$,
\[
\|g_t^{\mathrm{PAIN}}\|^2\le2\|\varphi_t\|^2+2(1+\rho_{\chP})^2\|e_t\|^2.
\]
Substitution proves Eq.~\eqref{eq:dynamic-stationarity}; taking limits proves Corollary~\ref{cor:vanishing-residual}.
\end{proof}
\begin{remark}
The bound controls the PAIN update residual, not $\|\nabla J\|$, and does not imply global optimality. Vanishing residual requires $\mathcal V_T=o(S_T)$ and $\bar v_T\to0$; periodic refresh alone does not ensure the variation condition.
\end{remark}

\subsection{Proof of the Shared-Parameter Separation}
\label{app:theory-instance}
\label{app:gradient-lemmas}
\label{app:formation}
\label{app:revisit}
\label{app:query-cost}
We first instantiate the protocol used in Proposition~\ref{prop:shared-separation}, specifying its weights and stochastic update. In the remainder, gradients are ascent directions. Write $z=y-x$, $p_1=\ell(4x)$, $p_2=\ell(z)$, and $f_1=(4,0)^\top$, $f_2=(-1,1)^\top$. An episode has gradient
\[
\mathsf g(\theta;s_i,a,E)=f_i(a-p_i)(a-p_i+E),\qquad
\widehat g_t=B^{-1}\sum_{k=1}^B \mathsf g(\theta_t;s_{t,k},a_{t,k},E_{t,k}).
\]
This is the PPO-Clip gradient at the behavior policy with the exact baseline $V^\pi(s_i)=p_i$. Define
\[
a(x)=2\ell'(4x),\quad b(z)=\tfrac12\ell'(z),\quad
 g(x,y)=(a(x)-b(z),b(z)),\quad e_t=\widehat g_t-g(\theta_t).
\]
Conditioning on the pre-batch history $\mathcal F_t$ gives $\mathbb E[e_t\mid\mathcal F_t]=0$, $\mathbb E[\|e_t\|^2\mid\mathcal F_t]\le G_{\chA}^2/B$, and $\|\widehat g_t\|\le G_{\chA}=4(1+\sigma_E)$, since $\mathbb E[(a-p_i)(a-p_i+E)]=p_i(1-p_i)$ and $\|f_i\|\le4$.

A supporting record is exactly $(s_1,a=0,E\le0)$. Paired replay gives gains $\{0,1\}$ and excess gains $\{0,1/2\}$; action $1$ instead gives zero excess gains. With zero direction assigned to the factual control, each supporting record has strength
\[
P_e=(1-e^{-1/(2s_P)})\frac{1/2}{1/2+\epsilon_{\mathrm{num}}},\qquad
P=P_e(1-e^{-2/n_{\mathrm{scale}}})>0,
\]
where $s_P,n_{\mathrm{scale}}>0$. Exact state matching and two distinct records authorize
\begin{equation}
\psi(x,y)=-\log\frac{\pi(1\mid s_1)}{\pi(0\mid s_1)}=-4x\le0.
\label{eq:constraint2}
\end{equation}
If authorization follows batch $jU$, then $\tau=jU+1$. Re-verification preserves both records, strength $P$, and support count two. For fixed $0<\gamma_{\min}\le\gamma_{\max}<1$, set $\gamma=\min\{\gamma_{\max},\gamma_{\min}+(1-\gamma_{\min})P\}$. The age $\mathrm{age}_t\in[0,U]$ at each actor update gives
\begin{equation}
 w_t=P\gamma^{\mathrm{age}_t},\qquad
 L_{\chP,t}(x)=\frac{w_t}{w_t+\epsilon_{\mathrm{num}}}[-4x]_+^2.
\label{eq:theory-memory}
\end{equation}
Weights are frozen in differentiation. With $\rho_{\chP}=1$ and $\kappa_t=32\alpha_{\chP}w_t/(w_t+\epsilon_{\mathrm{num}})$, PAIN uses
\begin{equation}
\begin{aligned}
\theta_{t+1}&=\theta_t+\eta_t(\widehat g_t+\Gamma_te_x),\qquad e_x=(1,0)^\top,\\
\Gamma_t&=\begin{cases}
\min\{\kappa_t[-x_t],\|\widehat g_t\|\},&t\ge\tau,\ x_t<0,\\
0,&\text{otherwise}.
\end{cases}
\end{aligned}
\label{eq:pain2}
\end{equation}
PPO uses $\Gamma_t=0$ throughout. In particular, $\Gamma_t\ge0$ and $\|\theta_{t+1}-\theta_t\|\le2G_{\chA}\eta_t\to0$ for PAIN. The correction may depend on the current batch; all arguments involving it below are pathwise.

The proof uses the following four lemmas.
\begin{lemma}[Accumulated sampling noise]
\label{lem:gradient-noise}
\label{lem:martingale}
For either algorithm, $M_n=\sum_{t<n}\eta_te_t$ converges almost surely and in $L^2$, and
\begin{equation}
\mathbb E\|M_\infty\|^2<\frac{2G_{\chA}^2\eta_0^2}{B},\qquad
\Pr\left(\sup_n\|M_n\|>r\right)\le\frac{2G_{\chA}^2\eta_0^2}{Br^2}\quad(r>0).
\label{eq:mart}
\end{equation}
\end{lemma}
\begin{proof}
Martingale increments are orthogonal in $L^2$, so $\sup_n\mathbb E\|M_n\|^2\le(G_{\chA}^2/B)\sum_t\eta_t^2<2G_{\chA}^2\eta_0^2/B$. Martingale convergence and the maximal inequality for $\|M_n\|^2$ give the claims.
\end{proof}

\begin{lemma}[Correction formation]
\label{lem:formation}
Under the protocol in Appendix~\ref{app:theory-instance} and $\eta_0\le1/(8G_{\chA})$, $\tau<\infty$ almost surely.
\end{lemma}
\begin{proof}
Couple the process before formation to PPO with the same samples. Since $|\widehat g_{x,t}|\le G_{\chA}$,
\[
x_t\le-2+\eta_0G_{\chA}(1+\log(t+1)),\qquad
p^{\mathrm{sup}}_t:=\Pr(\text{support}\mid\mathcal F_t)=\frac1{4(1+e^{4x_t})}\ge p^{\mathrm{sup}}_*(t+1)^{-\varkappa},
\]
where $\varkappa=4\eta_0G_{\chA}\le1/2$ and $p^{\mathrm{sup}}_*=[4(1+e^{-8+\varkappa})]^{-1}$. Let $K_m$ count supports in the first $m$ inspection batches of this auxiliary PPO process, and $S_m=\sum_{j<m}(jU+1)^{-\varkappa}$. Conditional binomial sampling and iterated expectation give
\[
\Pr(K_m\le1)\le e\mathbb E[e^{-K_m}]
\le\exp\{1-(1-e^{-1})Bp^{\mathrm{sup}}_*S_m\}\longrightarrow0.
\]
Retaining the first record makes nonformation through these inspections exactly $K_m\le1$. Since $S_m\to\infty$, formation is almost sure.
\end{proof}

\begin{lemma}[Post-formation protection]
\label{prop:retention}
For all $t\ge\tau$, $\kappa_t\ge\kappa_*>0$ and
\begin{align}
\kappa_*&=32\alpha_{\chP}\frac{P\gamma_{\min}^{U}}{P\gamma_{\min}^{U}+\epsilon_{\mathrm{num}}},\label{eq:kappa-floor}\\
x_t&\ge L_\tau:=\min\{x_\tau,-G_{\chA}/\kappa_*-\eta_0G_{\chA}\},\qquad
\pi_t(1\mid s_1)\ge\ell(4L_\tau)>0.\label{eq:floor}
\end{align}
\end{lemma}
\begin{proof}
Re-verification gives $w_t\ge P\gamma_{\min}^U$. If $x_t\le-G_{\chA}/\kappa_*$, the correction saturates at its norm cap, hence $\widehat g_{x,t}+\Gamma_t\ge\widehat g_{x,t}+\|\widehat g_t\|\ge0$. Otherwise a negative step decreases $x$ by at most $\eta_0G_{\chA}$. Induction gives the bound.
\end{proof}

\begin{lemma}[Pathwise drift]
\label{lem:crossing}\label{lem:lower-bound}
For $r_{t+1}=r_t+\eta_th_t+N_{t+1}-N_t$, assume $\eta_t>0$, $\sum_t\eta_t=\infty$, $N_t$ converges, and $|r_{t+1}-r_t|\to0$. If eventually $r_t\le0$ implies $h_t\ge0$, then $r_t$ has a finite lower bound. Given a lower bound $L$, if the drift is eventually uniformly positive on every $[L,A+1]$, then $r_t\to\infty$.
\end{lemma}
\begin{proof}
Choose a tail on which increments and noise oscillations are below $\varepsilon$. Each excursion below zero starts above $-\varepsilon$ (or at the tail's initial value) and loses at most another $\varepsilon$. For the second claim, remaining below $A+1$ contradicts the divergent sum of positive drift. A subsequent downcrossing from $A+1$ to $A$ is impossible when $2\varepsilon<1$, since its drift is nonnegative and its initial overshoot and noise loss total at most $2\varepsilon$.
\end{proof}

\begin{proof}[Proof of Proposition~\ref{prop:shared-separation}]
\textit{PAIN branch.}
Work on the probability-one event of formation and noise convergence. With $a_t=a(x_t)$ and $b_t=b(z_t)$,
\begin{equation}
\begin{aligned}
x_{t+1}&=x_t+\eta_t(a_t-b_t+\Gamma_t)+\Delta M_t^x,\\
y_{t+1}&=y_t+\eta_tb_t+\Delta M_t^y,
\end{aligned}\qquad x_t\ge L_\tau,\quad\Gamma_t\ge0.
\label{eq:pathwise-recursion}
\end{equation}
Here $\Delta M_t=M_{t+1}-M_t$. The $y$ recursion implies either $y_t\to\infty$ or $y_t$ has a finite limit. In the latter case $\sum\eta_tb_t<\infty$, and the $x$ recursion implies that $x_t$ has a finite limit or tends to infinity. Finite limits of both coordinates give $b_t\to b_\infty>0$, a contradiction. If $x_t\to\infty$, then eventually $\Gamma_t=0$, $z_t\to-\infty$, and
\[
\frac{a_t}{b_t}\le16e^{-4x_t-z_t}=16e^{-3x_t-y_t}\to0.
\]
Consequently $\sum\eta_ta_t<\infty$, again forcing a finite limit for $x_t$. Thus $y_t\to\infty$.

For each finite $A\ge L_\tau$, set $a_A=\min_{x\in[L_\tau,A+1]}a(x)>0$. Since $b(y_t-x)\to0$ uniformly on this interval, eventually
\[
x_t\in[L_\tau,A+1]\quad\Longrightarrow\quad a_t-b_t+\Gamma_t\ge a_A/2.
\]
Lemma~\ref{lem:crossing} yields $x_t\to\infty$, so the correction is eventually inactive. Thereafter
\[
z_{t+1}=z_t+\eta_t(2b_t-a_t)+\Delta N_t,\qquad N_t=M_t^y-M_t^x.
\]
For $z_t\le0$ and eventually $x_t>0$,
$a_t/b_t\le16e^{-4x_t-z_t}=16e^{-4y_t+3z_t}\le16e^{-4y_t}\to0$.
Lemma~\ref{lem:crossing} first gives a finite lower bound $L_z$. On any $[L_z,A+1]$, $b$ has a positive minimum while $a_t\to0$, so the same lemma gives $z_t\to\infty$. Hence $p_{1,t},p_{2,t}\to1$ and $J(\theta_t)\to1$.

\textit{PPO branch.}
Set $W=3x+y=4x+z$ and
\[
\mathcal R=\{x\le-1,\ z\ge1,\ W\le-\log32\}.
\]
On $\mathcal R$, $a/b\le16e^{4x+z}=16e^W\le1/2$, giving
\[
g_x\le-\tfrac12b,\qquad g_z\ge\tfrac32b,\qquad g_W\le-\tfrac12b.
\]
Let $\mathcal E=\{\sup_n\|M_n\|\le1/8\}$. Lemma~\ref{lem:martingale} gives $\Pr(\mathcal E^c)\le128G_{\chA}^2\eta_0^2/B\le\delta/2$. On $\mathcal E$, a first exit $n$ from $\mathcal R$ would satisfy, by summing the preceding drifts from $(x_0,z_0,W_0)=(-2,2,-6)$,
\[
x_n\le-2+\tfrac18<-1,\quad z_n\ge2-\tfrac14>1,\quad
W_n\le-6+\tfrac12<-\log32,
\]
contradicting exit. On this event intersected with almost-sure noise convergence, let $V_n=\sum_{t<n}\eta_tb_t$. If $V_\infty<\infty$, then $a_t\le b_t/2$ implies finite limits for both coordinates, contradicting $b(z_\infty)>0$ and $\sum\eta_t=\infty$. Therefore $V_n\to\infty$ and
\[
x_n\le-2-\tfrac12V_n+M_n^x\to-\infty,\qquad
z_n\ge2+\tfrac32V_n+M_n^y-M_n^x\to\infty.
\]
Thus $J(\theta_n)\to1/2$ with probability at least $1-\delta/2\ge1-\delta$.
\end{proof}

\paragraph{Further consequences.}
The same construction also gives explicit bounds on correction formation, revisitation, and counterfactual query cost.

At initialization, a supporting episode has probability $p^{\mathrm{sup}}_0=\tfrac14(1-\ell(-8))$. Thus
\begin{equation}
\Pr(\tau=1)=1-(1-p^{\mathrm{sup}}_0)^B-Bp^{\mathrm{sup}}_0(1-p^{\mathrm{sup}}_0)^{B-1}.
\label{eq:first-formation}
\end{equation}
Since $p^{\mathrm{sup}}_0>1/8$, $\Pr(\tau>1)\le e^{1-(1-e^{-1})Bp^{\mathrm{sup}}_0}\le e^{1-B/16}$. Hence $B\ge\lceil16\log(e/\delta_f)\rceil$ suffices for $\Pr(\tau=1)\ge1-\delta_f$. The proof of Lemma~\ref{lem:formation} also gives, with its $p^{\mathrm{sup}}_*,\varkappa,S_m$,
\begin{equation}
\Pr(\tau>(m-1)U+1)\le\min\{1,\exp[1-(1-e^{-1})Bp^{\mathrm{sup}}_*S_m]\}.
\label{eq:formation-tail}
\end{equation}
We next bound the return to a verified action under a changing policy. Let $q_\tau=\ell(4L_\tau)>0$. For $t\ge\tau$, let $T_t$ count batches starting at $t$ until the first batch containing $(s_1,a=1)$, including that successful batch. Conditional on $\mathcal F_t$, the bound $q_\tau$ is known and remains valid along every future path. Each future episode has conditional probability at least $q_\tau/2$ of that state-action pair. Conditional independence within a batch and repeated conditional expectation across batches yield
\begin{equation}
\label{eq:revisit}
\Pr(T_t>k\mid\mathcal F_t)\le(1-q_\tau/2)^{Bk},
\qquad
\E[T_t\mid\mathcal F_t]\le\frac{1}{1-(1-q_\tau/2)^B}\le1+\frac{2}{Bq_\tau}.
\end{equation}
The expectation follows by summing the tail; the last inequality uses $(1-v)^{-B}\ge1+Bv$ for $v=q_\tau/2$. This is a geometric tail bound, not an assertion that waiting times under a changing policy are geometrically distributed. The return of a direct sample also does not guarantee that its noisy gradient has the correct sign.

On $\{\tau=1\}$, the first actor update is PPO and $x_1\ge-2-\eta_0G_{\chA}$. Thus one may replace $L_\tau$ by the deterministic $L_*:=\min\{-2-\eta_0G_{\chA},-G_{\chA}/\kappa_*-\eta_0G_{\chA}\}$ in the probability bound. Equation~\eqref{eq:first-formation} gives the probability of this event.

For discovery and maintenance, the first-batch result uses $B$ fresh episodes and at most $2B$ replay calls, counting both factual and alternative returns for every inspected candidate. Thus, taking $B\ge\lceil16\log(e/\delta_f)\rceil$ gives $O(\log(1/\delta_f))$ on-policy and counterfactual formation budgets. It does not bound the total samples needed for near-optimal return.

For fixed small $B$, Eq.~\eqref{eq:formation-tail} applies across inspections. The sum satisfies $S_m\ge U^{-\varkappa}((m+1)^{1-\varkappa}-1)/(1-\varkappa)$. Any $m$ for which $(1-e^{-1})Bp^{\mathrm{sup}}_*S_m\ge1+\log(1/\delta_f)$ guarantees formation by update $(m-1)U+1$ with probability at least $1-\delta_f$. This uses at most $B((m-1)U+1)$ fresh episodes and $2Bm$ discovery replay calls.

After $T\ge1$ actor updates, $N_{\mathrm{on}}(T)=BT$. Let $n_{\mathrm{disc}}(T)$ count pre-formation and formation inspections, and $n_{\mathrm{maint}}(T)$ count later maintenance inspections. Then
\begin{equation}
\label{eq:query-cost}
N_{\mathrm{cf}}(T)\le2B\,n_{\mathrm{disc}}(T)+4\,n_{\mathrm{maint}}(T),
\qquad
n_{\mathrm{disc}}(T)+n_{\mathrm{maint}}(T)\le1+\left\lfloor\frac{T-1}{U}\right\rfloor.
\end{equation}
The maintenance cost is four calls because each of two records has two returns re-evaluated. On $\{\tau=1\}$, the bound simplifies to $N_{\mathrm{cf}}(T)\le2B+4\lfloor(T-1)/U\rfloor$. Reusing a tape refreshes its evidence but creates no new independent support. A larger $U$ reduces query frequency while weakening the lower bound in Eq.~\eqref{eq:kappa-floor}.

\paragraph{Numerical check.}
For the shared-parameter construction, the numerical check (Table~\ref{tab:numcheck}) evaluates the post-verification core dynamics with the population-gradient version of the construction (identical initialization $(-2,0)$, step size $0.1$, $10{,}000$ rounds, teaching cap retained; this does not simulate the new discovery protocol; script and full trajectories released in the code repository).

\begin{table}[!ht]
\centering
\footnotesize
\begin{tabular*}{\linewidth}{@{\extracolsep{\fill}}lccc@{}}
\toprule
Method & $\pi(1\mid s_1)$ & $\pi(1\mid s_2)$ & $J$ \\
\midrule
PPO & $1.86\cdot10^{-8}$ & $0.999$ & $0.499$ \\
PAIN-PPO & $0.999$ & $0.997$ & $0.998$ \\
\bottomrule
\end{tabular*}
\caption{Numerical check of the shared-parameter construction (population gradients, constant step size; sanity check of the dynamics, not an estimate of the stochastic theorem's failure probability).}
\label{tab:numcheck}
\end{table}

\subsection{\texorpdfstring{Proofs for the Cost-to-Budget Law}{Proofs for the Cost-to-Budget Law}}
\label{app:budget-proofs}
\begingroup
\leavevmode
Throughout, $\mathcal F_t$ is the history before batch $t$ and $\mathbb E_t=\mathbb E[\,\cdot\mid\mathcal F_t]$. The memory and positive step size are $\mathcal F_t$-measurable, and updates are Euclidean. Whenever $g_{\chP,t}\ne0$, write $\varpi_t=-\langle\hat g_{\chP,t},g_{\chA,t}\rangle$, so that $\rho_t^\star=\mathbb E_t\varpi_t/N_t$ when $N_t>0$.

\begin{proof}[Proof of Proposition~\ref{prop:one-step}]
The correction is a nonnegative multiple of $g_{\chP,t}$, hence
\[
\begin{aligned}
\langle g_{\chP,t},\theta_{t+1}-\theta_t\rangle
&=-\eta_t\langle g_{\chP,t},g_{\chA,t}+g^{\mathrm{corr}}_{\chP,t}\rangle\\
&=-\eta_t\|g_{\chP,t}\|
  \big(\|g^{\mathrm{corr}}_{\chP,t}\|-\varpi_t\big).
\end{aligned}
\]
This proves Eq.~\eqref{eq:one-step}. If the cap binds conditionally almost surely, then $\|g^{\mathrm{corr}}_{\chP,t}\|=\rho_{\chP}\|g_{\chA,t}\|$. Taking $\mathbb E_t$ gives Eq.~\eqref{eq:cost-budget}, since $\eta_t$ and $g_{\chP,t}$ are $\mathcal F_t$-measurable. Finally,
\[
|\mathbb E_t\varpi_t|\le\mathbb E_t|\varpi_t|
\le\mathbb E_t\|g_{\chA,t}\|=N_t.
\]
\end{proof}
\begin{remark}
For the frozen memory loss, Taylor's inequality and the norm cap give
\[
\left|L_{\chP,t}(\theta_{t+1})-L_{\chP,t}(\theta_t)
-\langle g_{\chP,t},\theta_{t+1}-\theta_t\rangle\right|
\le\tfrac12L_{\mathrm{mem}}\eta_t^2(1+\rho_{\chP})^2\|g_{\chA,t}\|^2,
\]
with $L_{\mathrm{mem}}$ as in Appendix~\ref{app:finite-time-proof}. The identity controls the aggregate loss, not every entry: individual constraint gradients may oppose one another. Refreshing memory contributes a separate loss increment.
\end{remark}

The following drift lemma also supplies the probability bounds in Appendix~\ref{app:tail-instance}.
\begin{lemma}[Drift on an interval]
\label{lem:interval-drift}
Let $\chi_t$ be adapted to $(\mathcal F_t)$, with $\Delta\chi_t=\chi_{t+1}-\chi_t$, and let $\tau_{\mathrm{out}}$ be a stopping time. Fix $\underline\chi<\chi_\circ<\bar\chi$, constants $d_1,V_1,K_1>0$, $b_1,\bar b_1\ge0$, and integers $n,T\ge1$. Suppose that, whenever $t<\tau_{\mathrm{out}}$ and $\underline\chi\le\chi_t<\bar\chi$,
\begin{equation}
\mathbb E_t\Delta\chi_t\ge d_1,\qquad
\Delta\chi_t\ge-b_1,\qquad
\mathbb E_t(\Delta\chi_t)^2\le V_1,\qquad
\mathbb E_t(\Delta\chi_t)^2\le K_1\,\mathbb E_t\Delta\chi_t,
\label{eq:drift-cond}
\end{equation}
and that $\Delta\chi_t\ge-\bar b_1$ whenever $t<\tau_{\mathrm{out}}$ and $\chi_t\ge\bar\chi$. Assume $\chi_0\in[\chi_\circ,\bar\chi)$. Let $\tau_-$ and $\tau_+$ be the first times at which $\chi_t<\underline\chi$ and $\chi_t\ge\bar\chi$, respectively, and set $\vartheta=2/(K_1+2b_1/3)$. Then
\begin{align}
\Pr(\tau_-<\tau_+\wedge\tau_{\mathrm{out}})
&\le e^{-\vartheta(\chi_\circ-\underline\chi)},\label{eq:drift-exit}\\
\Pr(\tau_-\wedge\tau_+>n,\ \tau_{\mathrm{out}}>n)
&\le\exp\!\left\{-\frac{[nd_1-(\bar\chi-\chi_\circ)]_+^2}
{2nV_1+\tfrac{2b_1}{3}[nd_1-(\bar\chi-\chi_\circ)]_+}\right\}.
\label{eq:drift-arrival}
\end{align}
On $\{\tau_+<\tau_{\mathrm{out}}\}$, conditionally on $\mathcal F_{\tau_+}$, for every $x\in[\bar b_1,\bar\chi-\underline\chi]$ the probability of $\chi_t<\bar\chi-x$ at some $t\in(\tau_+,\tau_++T]$ with $t<\tau_{\mathrm{out}}$ is at most
\begin{equation}
T\,e^{-\vartheta(x-\bar b_1)}.
\label{eq:drift-hold}
\end{equation}
If additionally $\Delta\chi_t\ge0$ on $\{t<\tau_{\mathrm{out}},\ \underline\chi\le\chi_t<\bar\chi\}$ and $\bar b_1\le\bar\chi-\underline\chi$, then $\tau_-\ge\tau_+\wedge\tau_{\mathrm{out}}$ and $\chi_t\ge\bar\chi-\bar b_1$ for all $\tau_+\le t<\tau_{\mathrm{out}}$.
\end{lemma}
\begin{proof}
For $z\ge-b_1$ and $0<u<3/b_1$, the pointwise inequality
\[
e^{-uz}\le1-uz+\frac{u^2z^2}{2(1-ub_1/3)}
\]
follows from $e^{-a}\le1-a+a^2/2$ for $a\ge0$, and from the exponential series with $k!\ge2\cdot3^{k-2}$ for $-b_1\le z<0$. Thus a random variable $Z\ge-b_1$ with finite conditional second moment satisfies
\begin{equation}
\mathbb E_te^{-uZ}\le1-u\,\mathbb E_tZ
+\frac{u^2\,\mathbb E_tZ^2}{2(1-ub_1/3)}.
\label{eq:bernstein-mgf}
\end{equation}
The upper limit on $u$ is infinity when $b_1=0$; no higher moments are needed.

Set $\sigma=\tau_-\wedge\tau_+\wedge\tau_{\mathrm{out}}$. At $u=\vartheta$, Eq.~\eqref{eq:drift-cond} makes the right side of Eq.~\eqref{eq:bernstein-mgf} at most one before $\sigma$. Consequently
\[
M_t=\exp\{-\vartheta(\chi_{t\wedge\sigma}-\chi_0)\}
\]
is a nonnegative supermartingale with $M_0=1$. For every integer $m$,
\[
e^{\vartheta(\chi_\circ-\underline\chi)}
\Pr(\tau_-\le m,\ \tau_-<\tau_+\wedge\tau_{\mathrm{out}})
\le\mathbb E M_m\le1.
\]
Letting $m\to\infty$ proves Eq.~\eqref{eq:drift-exit}.

For arrival, put $a(u)=-ud_1+u^2V_1/[2(1-ub_1/3)]$. Applying Eq.~\eqref{eq:bernstein-mgf} only while the process survives gives
\[
\begin{aligned}
\mathbb E_t\!\left[e^{-u(\chi_{t+1}-\chi_0)}
 \mathbf1\{\sigma>t+1\}\right]
&\le\mathbf1\{\sigma>t\}e^{-u(\chi_t-\chi_0)+a(u)},\\
\mathbb E\!\left[e^{-u(\chi_n-\chi_0)}
 \mathbf1\{\sigma>n\}\right]&\le e^{na(u)},\\
\Pr(\sigma>n)&\le e^{u(\bar\chi-\chi_\circ)+na(u)}.
\end{aligned}
\]
Take $u=x_n/(nV_1+b_1x_n/3)$ for $x_n=[nd_1-(\bar\chi-\chi_\circ)]_+>0$ to obtain Eq.~\eqref{eq:drift-arrival}; when $x_n=0$, the bound is one.

After $\tau_+$, any excursion below $\bar\chi$ starts at a value at least $\bar\chi-\bar b_1$. Apply the same stopped exponential argument, conditionally at the excursion's entry time, on $[\bar\chi-x,\bar\chi]$. The probability of reaching below $\bar\chi-x$ before returning or exiting is at most $e^{-\vartheta(x-\bar b_1)}$. At most $T$ excursions begin in $T$ steps, so a conditional union bound proves Eq.~\eqref{eq:drift-hold}, without independence between excursions.

Under the final assumptions, the process cannot decrease inside the interval. It therefore cannot cross its lower boundary before arrival or exit. After arrival, the maximum re-entry drop is $\bar b_1\le\bar\chi-\underline\chi$, and no further decrease occurs inside the interval. This proves the permanent bound.
\end{proof}

\begin{proposition}[Regional installation and retention]
\label{prop:regional}
Consider one fixed authorized constraint $\psi$, with
\[
L_{\chP,t}(\theta)=\widetilde w_t[\psi(\theta)]_+^2,
\qquad \widetilde w_t\in[w_*,1],\qquad w_*>0,
\]
where $\widetilde w_t$ is $\mathcal F_t$-measurable and held fixed in differentiation. Let $\eta_t\equiv\eta_0>0$, $0<\rho_{\chP}\le1$, $\|g_{\chA,t}\|\le G_{\chA}$, and assume that $\nabla\psi$ is globally $C_2$-Lipschitz. Fix a parameter set $\mathcal G$ and levels $\underline\chi<\chi_\circ<\bar\chi<0$. Define
\[
\tau_{\mathrm{out}}=\inf\{t:\theta_t\notin\mathcal G\},
\qquad
\mathcal R=\mathcal G\cap\{\underline\chi\le-\psi\le\bar\chi\},
\]
and assume $\theta_0\in\mathcal G$ and $-\psi(\theta_0)\in[\chi_\circ,\bar\chi)$. Require the following bounds uniformly over the indicated sets and admissible weights, with batchwise bounds holding almost surely:
\begin{enumerate}
\item $\|g_{\chA,t}\|\le G_{\mathcal R}$ and $\|\nabla\psi\|\ge\underline C_1>0$ on $\mathcal R$, while $\|\nabla\psi\|\le C_1$ on $\mathcal G\cap\{-\psi\ge\underline\chi\}$;
\item $\alpha_{\chP}\|g_{\chP,t}\|\ge\rho_{\chP}G_{\mathcal R}$ on $\mathcal R$, so every batch reaches the cap;
\item $\rho_{\chP}\mathbb E_t\|g_{\chA,t}\|-\mathbb E_t\varpi_t\ge d_0>0$ on $\mathcal R$;
\item $\varsigma_{\mathcal R}:=\tfrac12C_2\eta_0(1+\rho_{\chP})^2G_{\mathcal R}^2\le\underline C_1d_0/2$.
\end{enumerate}
Then Lemma~\ref{lem:interval-drift} applies to $\chi_t=-\psi(\theta_t)$ with
\[
\begin{aligned}
d_1&=\eta_0(\underline C_1d_0-\varsigma_{\mathcal R}),&
b_1&=\eta_0\big[(1-\rho_{\chP})C_1G_{\mathcal R}+\varsigma_{\mathcal R}\big],\\
V_1&=\eta_0^2\big[(1+\rho_{\chP})C_1G_{\mathcal R}+\varsigma_{\mathcal R}\big]^2,&
K_1&=V_1/d_1,
\end{aligned}
\]
and $\bar b_1=\eta_0[C_1G_{\chA}+\tfrac12C_2\eta_0(1+\rho_{\chP})^2G_{\chA}^2]$. At $\rho_{\chP}=1$, increments are nonnegative on $\mathcal R$. If also $\bar b_1\le\bar\chi-\underline\chi$, then after arrival,
$-\psi(\theta_t)\ge\bar\chi-\bar b_1$ until the iterates leave $\mathcal G$.
\end{proposition}
\begin{proof}
On $\mathcal R$, $\psi>0$ and $g_{\chP,t}=2\widetilde w_t\psi\nabla\psi$, so $\hat g_{\chP,t}=\nabla\psi/\|\nabla\psi\|$. Set $W_t=\rho_{\chP}\|g_{\chA,t}\|-\varpi_t$. Binding and Taylor's inequality give
\[
\begin{aligned}
\langle-\nabla\psi,\theta_{t+1}-\theta_t\rangle
&=\eta_0\|\nabla\psi\|W_t,\\
\big|\Delta\chi_t-\eta_0\|\nabla\psi\|W_t\big|
&\le\eta_0\varsigma_{\mathcal R},\\
W_t&\ge-(1-\rho_{\chP})[\varpi_t]_+,\qquad
|W_t|\le(1+\rho_{\chP})G_{\mathcal R}.
\end{aligned}
\]
Conditions 1--4 therefore yield
\[
\mathbb E_t\Delta\chi_t\ge d_1,\qquad
\Delta\chi_t\ge-b_1,\qquad
\mathbb E_t(\Delta\chi_t)^2\le V_1
=K_1d_1\le K_1\mathbb E_t\Delta\chi_t.
\]
When $\chi_t\ge\bar\chi$, the correction contributes nonnegatively to the linear change of $-\psi$, or vanishes. Thus, before $\tau_{\mathrm{out}}$,
\[
\Delta\chi_t\ge-\eta_0C_1G_{\chA}
-\tfrac12C_2\eta_0^2(1+\rho_{\chP})^2G_{\chA}^2=-\bar b_1.
\]
All hypotheses of Lemma~\ref{lem:interval-drift} follow.

At $\rho_{\chP}=1$, binding gives $W_t\ge0$ and
\[
\begin{aligned}
\|\theta_{t+1}-\theta_t\|^2
&=2\eta_0^2\|g_{\chA,t}\|W_t,\\
\Delta\chi_t
&\ge\eta_0W_t\big(\|\nabla\psi\|-C_2\eta_0\|g_{\chA,t}\|\big)\ge0
\qquad\text{on }\mathcal R.
\end{aligned}
\]
The last inequality uses $d_0\le2G_{\mathcal R}$ and condition 4, which imply $C_2\eta_0G_{\mathcal R}\le\underline C_1/2$. The additional width condition permits the permanent branch of the lemma.
\end{proof}
\begin{remark}
The probability bounds concern the process before it exits $\mathcal G$; removing this restriction requires a bound on the exit probability or an invariance argument. The constants are uniform bounds, not trajectory averages. Table~\ref{tab:cost-budget} therefore does not verify condition 3. Appendix~\ref{app:tail-instance} instead computes moments from a specified model and takes $\mathcal G$ to be the whole parameter space.
\end{remark}

\begin{proposition}[A verified gain bounds the change of the tail objective]
\label{prop:verified-gain}
Fix a policy with integrable return $G$, and let $\nu_0$ attain the supremum defining $\CVaR_\alpha(G)$ in Section~\ref{sec:problem}. Let $\mathcal E$ be an event determined before the action at one decision step. Let $\Delta$ be the integrable same-realization gain of Eq.~\eqref{eq:cfgain} from replacing that action by a fixed alternative on $\mathcal E$, with $\Delta=0$ off $\mathcal E$. Let $G_u$ be the return of the policy making this replacement with an independent probability $u\in[0,1]$. Then
\begin{equation}
\CVaR_\alpha(G_u)-\CVaR_\alpha(G)
\ge\frac{u}{\alpha}(\Delta_+-\Delta_-),
\qquad
\mathbb E[G_u]-\mathbb E[G]=u\,\mathbb E[\Delta],
\label{eq:verified-gain}
\end{equation}
where
\[
\Delta_+=\mathbb E\!\left[\mathbf1\{G\le\nu_0\}\min(\Delta,\nu_0-G)\right],
\qquad
\Delta_-=\mathbb E\!\left[\mathbf1\{G>\nu_0\}(\nu_0-G-\Delta)_+\right]
\]
are the clipped contribution from the original tail and the spillover below its threshold.
\end{proposition}
\begin{proof}
Couple the policies by $G_u=G+I_u\Delta$, where $I_u\sim\mathrm{Bern}(u)$ is independent of $(G,\Delta)$. Since
\[
\min(G+\Delta-\nu_0,0)-\min(G-\nu_0,0)
=
\begin{cases}
\min(\Delta,\nu_0-G),&G\le\nu_0,\\
-(\nu_0-G-\Delta)_+,&G>\nu_0,
\end{cases}
\]
evaluating the new CVaR objective at the old threshold gives
\[
\begin{aligned}
\CVaR_\alpha(G_u)
&\ge\nu_0+\alpha^{-1}\mathbb E\min(G_u-\nu_0,0)\\
&=\CVaR_\alpha(G)+\frac{u}{\alpha}(\Delta_+-\Delta_-).
\end{aligned}
\]
The mean identity follows from $\mathbb E[I_u\Delta]=u\mathbb E[\Delta]$.
\end{proof}
\begin{remark}
The bound concerns one replacement under the continuation used in replay. It does not cover changes at other states induced by shared parameters. In Appendix~\ref{app:tail-instance}, replacing the risky action by the safe action gives $\Delta_+=vq(1-p)(D-b)$ and $\Delta_-=0$, and Eq.~\eqref{eq:verified-gain} holds with equality.
\end{remark}

\subsection{End-to-End Tail-Value Improvement in a Tail-Risk Model}
\label{app:tail-instance}
We prove Theorem~\ref{thm:tail-instance} from empty memory in a model where improving tail value lowers mean return. The proof separates formation, arrival, and retention, then converts the resulting policy bounds into a tail gain and a mean-cost bound. Corollary~\ref{cor:tail-shared} extends the result to shared parameters. Throughout, $\eta$ is the retention fraction in Eq.~\eqref{eq:pain-constraint}, $\eta_0$ is the constant step size, and $\delta$ is a failure probability.

\paragraph{Model.}
Each one-step episode has context $s_1$, $s_2$, or $s_3$ with probabilities $v$, $r$, and $1-v-r$. At $s_1$, action $1$ returns $-c$ and action $0$ returns $-D\zeta$, where $\zeta\sim\mathrm{Bern}(q)$ is independent of the action. Both actions return $-b$ at $s_2$ and $0$ at $s_3$. Assume
\begin{equation}
0<qD<c<b<D,\qquad v>0,\qquad v+r\le1,\qquad vq<\alpha<r.
\label{ti:params}
\end{equation}
Let $p=\pi_\theta(1\mid s_1)=\ell(y)$ for an independent coordinate $y\in\R$, with $0<p_0=\ell(y_0)<\eta\le1/2$. Since $\Pr(G_\theta=-D)=vq(1-p)<\alpha$ and $\Pr(G_\theta=-b)=r>\alpha$, the lower $\alpha$-quantile is $-b$ for every $p$. Thus
\begin{equation}
\begin{aligned}
J(\theta)&=-rb-vqD-v(c-qD)p,\\
\CVaR_\alpha(G_\theta)&=-b-\frac{vq(D-b)}{\alpha}(1-p).
\end{aligned}
\label{ti:value}
\end{equation}
Increasing $p$ therefore raises the tail value of the whole policy and lowers its mean return.

\paragraph{Protocol.}
Both methods start from $y_0$ and take one Euclidean PPO-Clip step of size $\eta_0>0$ per fresh batch of $B$ episodes. Episodes are conditionally independent given the pre-batch history $\mathcal F_t$. The exact state-value baseline and unnormalized advantages are held fixed in differentiation. At the sampling policy the importance ratio is one, so clipping leaves this gradient unchanged. Write
\begin{equation}
d_c=c-qD>0,\qquad G_{\chA}=\max\{c,D-c\},\qquad M=d_c^2+q(1-q)D^2.
\label{ti:consts}
\end{equation}
The baseline at $s_1$ is $-qD-d_cp$ and the score is $a-p$. The loss gradient $X=-(a-p)(R+qD+d_cp)$ at $s_1$, and zero gradient at the other contexts, give
\begin{equation}
\begin{array}{@{}lcccc@{}}
\toprule
X & 0 & d_c(1-p)^2 & -p\,[D(1-q)-pd_c] & p\,[qD+pd_c]\\
\midrule
\text{probability} & 1-v & vp & v(1-p)q & v(1-p)(1-q)\\
\bottomrule
\end{array}
\label{ti:atoms}
\end{equation}
For $\E_t=\E[\,\cdot\mid\mathcal F_t]$ and expectation $\E_p$ at a fixed $p$, define
\begin{equation}
Z_t=\frac1B\sum_{i=1}^{B}X_{t,i},\qquad \mu(p)=\E_pZ_t=vd_cp(1-p),\qquad N(p)=\E_p|Z_t|.
\label{ti:ZmuN}
\end{equation}
Here $Z_t=g_{\chA,t}$, and $\mu,N$ are determined by the finite sampling law. In particular, the mean-return PPO update has negative conditional drift in $y$.

PAIN-PPO starts with empty committed and pending memories. Fix integers $B\ge k\ge2$, $U\ge1$, and support floor $n_{\min}=2$. After updates $0,U,2U,\ldots$, inspect the $k$ lowest returns of that update's old-policy batch, breaking ties by a fixed rule. Each context has one exact state key. Replay compares both actions under the recorded realization, including the factual control, with $\epsilon_{\mathrm{noise}}=0$. Pending supports persist and each episode counts once. Two records supporting the same direction have agreement score $1$, so they pass any fixed $A_{\min}\in(0,1]$.

An original disaster record has replay gains $\{0,D-c\}$; Eq.~\eqref{eq:verified-correction} gives safe-direction excess gain $(D-c)/2$. The factual control has zero displacement and zero direction. Context $s_2$ gives no support. After the first authorization, freeze the entry, its two supporting records, and target $\eta$, admit no further entry, and re-verify the records every $U$ updates. A correct entry uses $\psi=\eta-p$; a wrong risky entry uses $\psi=\eta-(1-p)$ and is retained in the algorithm. Let $\tau$ be the first actor index with an authorized entry, with $\tau=\infty$ if none forms. Authorization after update $mU$ gives $\tau=mU+1$. Thus $\tau$ is a stopping time for $(\mathcal F_t)$.

The evidence rules of Appendix~\ref{app:theory-instance} give, for correct disaster records,
\[
\begin{gathered}
P_e=\Big(1-\exp\Big[-\frac{D-c}{2s_P}\Big]\Big)\frac{(D-c)/2}{(D-c)/2+\epsilon_{\mathrm{num}}},\qquad
P=P_e(1-e^{-2/n_{\mathrm{scale}}}),\\
\gamma=\min\{\gamma_{\max},\gamma_{\min}+(1-\gamma_{\min})P\},
\end{gathered}
\]
where the scales are positive and $0<\gamma_{\min}\le\gamma_{\max}<1$. Re-verification preserves $P$ and resets the age without increasing support. Hence $w_t=P\gamma^{\mathrm{age}_t}$, $0\le\mathrm{age}_t\le U$, and
\begin{equation}
\widetilde w_t=\frac{w_t}{w_t+\epsilon_{\mathrm{num}}}\ge w_*:=\frac{P\gamma_{\min}^{U}}{P\gamma_{\min}^{U}+\epsilon_{\mathrm{num}}}>0.
\label{ti:wstar}
\end{equation}
After correct formation, $L_{\chP,t}=\widetilde w_t[\eta-p_t]_+^2$ and the update is
\begin{equation}
y_{t+1}=y_t+\eta_0\Big[\min\big\{2\alpha_{\chP}\widetilde w_t[\eta-p_t]_+p_t(1-p_t),\ \rho_{\chP}|Z_t|\big\}-Z_t\Big].
\label{ti:update}
\end{equation}
Before formation the minimum is zero. A wrong entry uses its actual constraint gradient.

Fix a teaching interval $I=[l,a]$, with $0<l<p_0<\bar p<a<\eta$. Under a binding cap, uniform upward drift on $I$ requires
\begin{equation}
\rho_{\mathrm{crit}}:=\max_{p\in I}\frac{\mu(p)}{N(p)}=\max_{p\in I}\frac{\E_p[g_{\chA,t}]}{\E_p|g_{\chA,t}|}<\rho_{\chP}\le1.
\label{ti:budget}
\end{equation}
Thus $\rho_t^\star=\mu(p_t)/N(p_t)$ in this model. The conditions below also ensure that the nominal strength reaches the cap and control formation, arrival, and retention errors.

\begin{theoremfull}
Consider the model and protocol above, an integer horizon $T\ge1$, and $\delta\in(0,1)$.
\begin{enumerate}
\item Under Eq.~\eqref{ti:budget} and conditions (i)--(v) below, there is a deterministic positive integer $T_0\le T$ such that
\begin{equation}
\Pr\left\{
\begin{array}{@{}l@{}}
\forall\,t\in\{T_0,\ldots,T\}:\\[1pt]
\CVaR_\alpha\big(G_{\theta_t^{\mathrm{PAIN}}}\big)-\CVaR_\alpha\big(G_{\theta_t^{\mathrm{PPO}}}\big)\ge\Delta_{\mathrm{tail}}
\end{array}
\right\}\ge1-\delta,
\label{ti:tail-gain}
\end{equation}
where $\Delta_{\mathrm{tail}}=\frac{vq(D-b)}{4\alpha}(a-\bar p)>0$. The proof gives $2\Delta_{\mathrm{tail}}$. If $\rho_{\chP}=1$ and the conditions use the permanent-holding branch of Eq.~\eqref{ti:hold-full}, the same probability bound holds simultaneously for all $t\ge T_0$.
\item For every $t\ge0$ and every training realization,
\begin{equation}
J(\theta_t^{\mathrm{PPO}})-J(\theta_t^{\mathrm{PAIN}})=v(c-qD)\big(p_t^{\mathrm{PAIN}}-p_t^{\mathrm{PPO}}\big)\le v(c-qD).
\label{ti:mean-cost}
\end{equation}
\item Let $\rho_1=\dfrac{c-qD}{(c-qD)+2q(1-q)D}$. If $0\le\rho_{\chP}<\rho_1$, then for every memory content, every nominal strength $\alpha_{\chP}>0$, and every $\bar p\in(p_0,1)$,
\begin{equation}
\Pr\Big(\sup_{t\ge0}p_t^{\mathrm{PAIN}}\ge\bar p\Big)\le\exp\big[-\vartheta_1(\operatorname{logit}\bar p-y_0)\big],
\label{ti:low}
\end{equation}
with $\vartheta_1$ from Lemma~\ref{lem:tail-low}. This includes an already correct memory; PPO is the case $\rho_{\chP}=0$.
\end{enumerate}
\end{theoremfull}

The comparator optimizes mean return; the theorem makes no comparison with PPO trained on the same tail objective. The lower threshold $\rho_1$ bounds $\mu(p)/N(p)$ from below for every $p$. The low-budget result shows why a budget condition is needed, while values between $\rho_1$ and $\rho_{\mathrm{crit}}$ remain outside the two budget conclusions.

\paragraph{Explicit conditions.}
These are deterministic parameter inequalities, not assumptions of successful formation or retention.

\textit{(i) Formation.} Choose an integer $R_f\ge1$ and $p_0<\bar p<a<\eta$, and set
\begin{equation}
\begin{gathered}
T_f=(R_f-1)U+1,\qquad
\vartheta_0=\frac{2Bd_c}{\eta_0(M+2G_{\chA}d_c/3)}\ge1,\\
e_0=\exp\big[-\vartheta_0(\operatorname{logit}\bar p-y_0)\big],\qquad
q_f=vq(1-\bar p),\qquad e_B=\Pr\{\mathrm{Bin}(B,r)<k\},\\
e_F=e_0+R_fe_B+\Pr\{\mathrm{Bin}(R_fB,q_f)<2\},\qquad l_0=\ell(y_0-\eta_0cT_f).
\end{gathered}
\label{ti:formation}
\end{equation}
Here $\vartheta_0\ge1$ is required. The binomial expressions bound failure probabilities; the adaptive support count itself need not be binomial.

\textit{(ii) Teaching region and force.} Choose $0<l<l_0$, let $I=[l,a]$, and define
\[
u_I=\max\{d_c(1-l)^2,\ a(qD+ad_c)\},\qquad
G_I=\max\{u_I,\ a[D(1-q)-ad_c]\}.
\]
Require
\begin{equation}
\rho_{\mathrm{crit}}<\rho_{\chP}\le1,\qquad
2\alpha_{\chP}w_*\min_{p\in\{l,a\}}(\eta-p)p(1-p)\ge\rho_{\chP}G_I.
\label{ti:force}
\end{equation}
The second inequality makes the cap bind for every batch on $I$.

\textit{(iii) Drift constants.} For $W=\rho_{\chP}|Z|-Z$, set
\begin{equation}
\begin{gathered}
d_*=\min_{p\in I}\big[\rho_{\chP}N(p)-\mu(p)\big]>0,\\
V_*=\max_{p\in I}\E_pW^2,\qquad
K_*=\max_{p\in I}\frac{\E_pW^2}{N(p)},\qquad
b_-=(1-\rho_{\chP})u_I,\\
\vartheta=\frac{2(\rho_{\chP}-\rho_{\mathrm{crit}})}{\eta_0\big[K_*+2b_-(\rho_{\chP}-\rho_{\mathrm{crit}})/3\big]}.
\end{gathered}
\label{ti:drift-consts}
\end{equation}
The event that all $B$ episodes are disasters has probability $[v(1-p)q]^B>0$ and gives $Z<0$. Hence $N(p)-\mu(p)=2\E_p[(-Z)_+]>0$. Continuity on the compact interval $I$ gives $\rho_{\mathrm{crit}}<1$; Eq.~\eqref{ti:force} gives $d_*>0$, and all displayed constants are finite.

\textit{(iv) Horizon and holding error.} For an integer $n\ge1$, put $x_n=[n\eta_0d_*-(\operatorname{logit}a-\operatorname{logit}l_0)]_+$ and
\begin{equation}
e_{\mathrm{arr}}=\exp\left[-\frac{x_n^2}{2n\eta_0^2V_*+\tfrac23\eta_0b_-x_n}\right].
\label{ti:Hn}
\end{equation}
If $\rho_{\chP}<1$, choose $e_H\in(0,1)$ and require
\begin{equation}
e_E=\exp\big[-\vartheta(\operatorname{logit}l_0-\operatorname{logit}l)\big],\qquad
h=\ell\big(\operatorname{logit}a-\eta_0c-\vartheta^{-1}\log(T/e_H)\big)\ge l.
\label{ti:hold}
\end{equation}
If $\rho_{\chP}=1$, instead set
\begin{equation}
e_E=e_H=0,\qquad h=\ell(\operatorname{logit}a-\eta_0c)\ge l.
\label{ti:hold-full}
\end{equation}
This permanent-holding branch is separate from Eq.~\eqref{ti:hold}.

\textit{(v) Total error and final gain.} Define $T_0=T_f+n$, $e_{\mathrm{tot}}=e_F+e_E+e_{\mathrm{arr}}+e_H$, and require
\begin{equation}
T_0\le T,\qquad h\ge\frac{a+\bar p}{2},\qquad e_{\mathrm{tot}}\le\frac{a-\bar p}{8},\qquad e_{\mathrm{tot}}+e_0\le\delta.
\label{ti:total}
\end{equation}
The $e_0$ in $e_F$ controls an auxiliary PPO process used for formation; the additional $e_0$ controls the final PPO comparator. All conditions are checked for the chosen $(T,\delta)$.

\begin{lemma}[All-time bound at low budget]
\label{lem:tail-low}
Let
\begin{equation}
\begin{gathered}
\rho_1=\frac{d_c}{d_c+2q(1-q)D},\qquad \kappa_1=1-\frac{\rho_{\chP}}{\rho_1},\\
\vartheta_1=\frac{2Bd_c\kappa_1}{\eta_0\big[(1+\rho_{\chP})^2M+\tfrac23(1+\rho_{\chP})G_{\chA}d_c\kappa_1\big]}.
\end{gathered}
\label{ti:low-consts}
\end{equation}
Suppose $0\le\rho_{\chP}<\rho_1$. Let $F_t$ be $\mathcal F_{t+1}$-measurable with $|F_t|\le\rho_{\chP}|Z_t|$; it may depend on the current batch and have either sign. For $y_{t+1}=y_t+\eta_0(F_t-Z_t)$, the process $e^{\vartheta_1y_t}$ is a nonnegative supermartingale. Consequently, for every $\bar p\in(p_0,1)$,
\begin{equation}
\Pr\Big(\sup_{t\ge0}p_t\ge\bar p\Big)\le\exp\big[-\vartheta_1(\operatorname{logit}\bar p-y_0)\big].
\label{ti:low-bound}
\end{equation}
If $\vartheta_1\ge1$, then $\E p_t\le p_0$ for every $t$. For $\rho_{\chP}=0$, one has $\vartheta_1=\vartheta_0$, so condition (i) gives
\begin{equation}
\Pr\Big(\sup_{t\ge0}p_t^{\mathrm{PPO}}\ge\bar p\Big)\le e_0,\qquad \E p_t^{\mathrm{PPO}}\le p_0.
\label{ti:ppo-bound}
\end{equation}
Also $y_t^{\mathrm{PPO}}\ge y_0-\eta_0ct$ on every sample path.
\end{lemma}
\begin{proof}
The law in Eq.~\eqref{ti:atoms} gives
\begin{equation}
\E_pX=\mu(p),\qquad
\E_pX^2=vp(1-p)\big\{d_c^2[(1-p)^3+p^3]+pq(1-q)D^2\big\}\le vp(1-p)M,
\label{ti:X-moments}
\end{equation}
and $|X|\le G_{\chA}$, $X\le c$, together with
\[
\E_p|X|=vp(1-p)\{d_c+2q(1-q)D-2qd_cp\}\le\mu(p)/\rho_1.
\]
For $W_i=\rho_{\chP}|X_i|-X_i$, these imply
\[
\E_pW_i\le-\kappa_1\mu(p),\qquad
\E_pW_i^2\le(1+\rho_{\chP})^2vp(1-p)M,\qquad
|W_i|\le(1+\rho_{\chP})G_{\chA}.
\]
The exponential bound of Eq.~\eqref{eq:bernstein-mgf}, applied to $-W_i$, yields, for $0<u(1+\rho_{\chP})G_{\chA}<3$,
\[
\E_pe^{uW_i}\le1-vp(1-p)\left\{u\kappa_1d_c-\frac{u^2(1+\rho_{\chP})^2M}{2[1-u(1+\rho_{\chP})G_{\chA}/3]}\right\}.
\]
The braces vanish at $u=\eta_0\vartheta_1/B$, which lies in the stated range. The correction cap and conditional independence within a batch then give
\[
\Delta y_t\le\eta_0(\rho_{\chP}|Z_t|-Z_t)
\le\frac{\eta_0}{B}\sum_iW_{t,i},\qquad
\E_te^{\vartheta_1\Delta y_t}\le\prod_i\E_te^{uW_{t,i}}\le1.
\]
Thus $e^{\vartheta_1y_t}$ is a nonnegative supermartingale. Stop at the first crossing of a level $\operatorname{logit}p'$, $p_0<p'<\bar p$, bounded by an integer $n$. Letting $n\to\infty$ and then $p'\uparrow\bar p$ proves Eq.~\eqref{ti:low-bound}, including a supremum approached without a crossing. If $\vartheta_1\ge1$, the increasing function $\varphi(z)=z^{1/\vartheta_1}/(1+z^{1/\vartheta_1})$ is concave. Conditional Jensen therefore makes $p_t=\varphi(e^{\vartheta_1y_t})$ a supermartingale. Finally, $\rho_{\chP}=0$ gives $\Delta y_t=-\eta_0Z_t\ge-\eta_0c$, proving the pathwise bound.
\end{proof}
\begin{remark}
The sufficient low-budget threshold $\rho_1$ is independent of $B$. For a specified $\bar p$, a tighter condition is $\rho_{\chP}<\rho_B:=\inf_{0<p\le\bar p}\mu(p)/N(p)$. Put $\kappa_B=1-\rho_{\chP}/\rho_B$ and
\[
\vartheta_B=\frac{2d_c\kappa_B}{\eta_0\big[(1+\rho_{\chP})^2M_B+\tfrac23(1+\rho_{\chP})G_{\chA}d_c\kappa_B\big]},\qquad
M_B=\frac MB+\Big(1-\frac1B\Big)\frac{vd_c^2}{4}.
\]
For $p\le\bar p$, the batch variable $W_B=\rho_{\chP}|Z|-Z$ satisfies
\[
\E_pW_B\le-\kappa_B\mu(p),\qquad
\E_pW_B^2\le(1+\rho_{\chP})^2\E_pZ^2
\le(1+\rho_{\chP})^2vp(1-p)M_B,
\]
with $|W_B|\le(1+\rho_{\chP})G_{\chA}$. The preceding exponential argument applies up to $\sigma_{\bar p}=\inf\{t:p_t\ge\bar p\}$: $e^{\vartheta_B y_{t\wedge\sigma_{\bar p}}}$ is a nonnegative supermartingale. Stopping first at levels below $\bar p$ and taking their limit gives Eq.~\eqref{ti:low-bound} with $\vartheta_B$ for this level. Unlike $\vartheta_1$, $\vartheta_B$ has no factor $B$ in its numerator.
\end{remark}

\begin{lemma}[Correct formation from empty memory]
\label{lem:tail-formation}
Assume condition (i). Let $\mathcal E_F$ require $\tau\le T_f$, a first entry supported by two disaster records whose old-policy safe probabilities are below $\bar p$, and $p_\tau\ge l_0$. Then $\mathcal E_F\in\mathcal F_\tau$ and $\Pr(\mathcal E_F)\ge1-e_F$. On $\mathcal E_F$, the entry supports the safe action, all subsequent re-verifications succeed, and $\widetilde w_t\ge w_*$ for every $t\ge\tau$.
\end{lemma}
\begin{proof}
Couple the algorithm to an auxiliary PPO process that never teaches, using the same sampling randomness until the first authorization. Let $\mathcal A$ be the event that this auxiliary process never reaches $\bar p$. Lemma~\ref{lem:tail-low} gives $\Pr(\mathcal A^c)\le e_0$.

For its first $R_f$ inspected batches, let $N_m^{\mathrm{bad}}$ count context-$s_2$ episodes. Each count is conditionally $\mathrm{Bin}(B,r)$, so
\[
\mathcal B=\bigcap_{m<R_f}\{N_m^{\mathrm{bad}}\ge k\},\qquad
\Pr(\mathcal B^c)\le R_fe_B.
\]
On $\mathcal B$, the ordering $-D<-b<-c<0$ ensures that screening retains only disaster and action-independent bad episodes. Thus every admitted support points to the safe action.

Generate the disaster indicators in these batches using mutually independent fresh uniforms $U_{m,i}$:
\[
D_{m,i}=\mathbf1\{U_{m,i}\le vq(1-p^{\mathrm{aux}}_{mU})\},\qquad
S=\sum_{m<R_f,i\le B}\mathbf1\{U_{m,i}\le q_f\}
\sim\mathrm{Bin}(R_fB,q_f).
\]
Generate each episode's remaining variables from their conditional law given $D_{m,i}$; this preserves the sampling law. On $\mathcal A$, each summand of $S$ is bounded by $D_{m,i}$ pathwise. If $S\ge2$, screening retains two distinct disasters: $k\ge2$ retains both if they share a batch, and at least one from each of two different batches otherwise. Hence, on $\mathcal A\cap\mathcal B\cap\{S\ge2\}$, the actual algorithm either authorizes correctly earlier or coincides with the auxiliary process until correct authorization by the last inspection. Therefore
\[
\tau\le T_f,\qquad
y_\tau\ge y_0-\eta_0c\tau\ge y_0-\eta_0cT_f,\qquad
p_\tau\ge l_0,
\]
and both evidence snapshots lie below $\bar p$. Consequently,
\[
\mathcal A\cap\mathcal B\cap\{S\ge2\}\subseteq\mathcal E_F,
\qquad
\Pr(\mathcal E_F^c)\le e_0+R_fe_B+\Pr\{\mathrm{Bin}(R_fB,q_f)<2\}=e_F.
\]
The event $\mathcal E_F$ uses only history through $\tau$. Future re-verification succeeds deterministically because the stored one-step disaster records always give gain $D-c$; Eq.~\eqref{ti:wstar} then applies. The coupling uses fresh uniforms on the whole probability space, without asserting independence after conditioning on $\mathcal A$ or between the actor gradient and evidence in a batch.
\end{proof}

\begin{lemma}[Arrival and holding after correct formation]
\label{lem:tail-hold}
Assume conditions (i)--(iv) and condition on a first-teaching history in $\mathcal E_F$. Let $\sigma=\inf\{t\ge\tau:p_t\ge a\}$. If $p_\tau\ge a$, then $\sigma=\tau$. Otherwise, writing $\lambda=\inf\{t\ge\tau:p_t<l\}$,
\[
\Pr(\lambda<\sigma\mid\mathcal F_\tau)\le e_E,\qquad
\Pr(\lambda\wedge\sigma>\tau+n\mid\mathcal F_\tau)\le e_{\mathrm{arr}}.
\]
On $\{\sigma<\infty\}$, conditional on $\mathcal F_\sigma$, the probability that $p_t<h$ for some $t\in\{\sigma,\ldots,\sigma+T\}$ is at most $e_H$ under Eq.~\eqref{ti:hold}. Under Eq.~\eqref{ti:hold-full}, $p_t\ge h$ for every $t\ge\sigma$ on every path.
\end{lemma}
\begin{proof}
On $I$, the positive atoms in Eq.~\eqref{ti:atoms} are at most $u_I$. The disaster magnitude is increasing for $p\le a<1/2$, since $D(1-q)-2pd_c\ge D-c>0$, and is at most $a[D(1-q)-ad_c]$. Hence $|Z|\le G_I$. Also $f(p)=(\eta-p)p(1-p)$ satisfies $f''(p)=6p-2(\eta+1)\le0$ on $[0,\eta]$, so $\min_I f=\min\{f(l),f(a)\}$. Equation~\eqref{ti:force} and $\widetilde w_t\ge w_*$ make the cap bind, giving $\Delta y=\eta_0W$ and
\begin{equation}
\begin{gathered}
\E_t\Delta y\ge\eta_0d_*,\qquad \E_t\Delta y\ge\eta_0(\rho_{\chP}-\rho_{\mathrm{crit}})N(p_t),\qquad \Delta y\ge-\eta_0b_-,\\
\E_t(\Delta y)^2\le\eta_0^2V_*,\qquad \E_t(\Delta y)^2\le\frac{\eta_0K_*}{\rho_{\chP}-\rho_{\mathrm{crit}}}\,\E_t\Delta y.
\end{gathered}
\label{ti:increment}
\end{equation}
Correct teaching is nonnegative in the $y$ direction and $Z\le c$ globally, so $\Delta y\ge-\eta_0c$ outside $I$ as well. If $p_\tau<a$, apply Lemma~\ref{lem:interval-drift} conditionally on $\mathcal F_\tau$ to $y_{\tau+t}$, with $\tau_{\mathrm{out}}=\infty$, levels $(\operatorname{logit}l,\operatorname{logit}l_0,\operatorname{logit}a)$, and
\[
(d_1,b_1,V_1,K_1,\bar b_1)
=\big(\eta_0d_*,\eta_0b_-,\eta_0^2V_*,\eta_0K_*/(\rho_{\chP}-\rho_{\mathrm{crit}}),\eta_0c\big).
\]
Its exponent is $\vartheta$, and Eqs.~\eqref{eq:drift-exit}--\eqref{eq:drift-arrival} give $e_E$ and $e_{\mathrm{arr}}$.

For retention, start at the stopping time $\sigma$, including $\sigma=\tau$ when $p_\tau\ge a$. Every downward excursion below $\operatorname{logit}a$ starts at least at $\operatorname{logit}a-\eta_0c$. The stopped exponential bound in Lemma~\ref{lem:interval-drift}, followed by a union bound over at most $T$ excursions, gives
\[
\Pr\big(\min_{\sigma\le t\le\sigma+T}p_t<h\mid\mathcal F_\sigma\big)
\le T\exp\big[-\vartheta(\operatorname{logit}a-\operatorname{logit}h-\eta_0c)\big]=e_H.
\]
The condition $h\ge l$ keeps the portion of each excursion used by this bound inside $I$.

For $\rho_{\chP}=1$, $\Delta y=\eta_0(|Z|-Z)=2\eta_0[-Z]_+\ge0$ on $I$. Since $p_\tau\ge l_0>l$, lower exit before arrival is impossible. After arrival, the bound $\Delta y\ge-\eta_0c$ and nonnegative increments on $I$ give
\[
y_t\ge\operatorname{logit}a-\eta_0c\ge\operatorname{logit}l\quad(t\ge\sigma),
\]
which proves permanent holding with $e_E=e_H=0$. Formation and timely arrival still have their stated failure probabilities.
\end{proof}

\begin{proof}[Proof of Theorem~\ref{thm:tail-instance}]
Let $\mathcal E_{\chP}=\mathcal E_F\cap\{\sigma\le T_0,\ p_t^{\mathrm{PAIN}}\ge h\text{ for all }T_0\le t\le T\}$. Lemmas~\ref{lem:tail-formation} and~\ref{lem:tail-hold}, applied conditionally at $\tau$ and $\sigma$, give
\[
\Pr(\mathcal E_{\chP}^c)\le e_F+e_E+e_{\mathrm{arr}}+e_H=e_{\mathrm{tot}}.
\]
The $T$-step retention window starting at $\sigma\le T_0$ covers $[T_0,T]$. At full budget, replace this window by all $t\ge T_0$.

For the PPO comparator, Lemma~\ref{lem:tail-low} gives $\mathcal E_{\mathrm{PPO}}=\{p_t^{\mathrm{PPO}}<\bar p\text{ for all }t\}$ with failure probability at most $e_0$. A union bound yields $\Pr(\mathcal E_{\chP}\cap\mathcal E_{\mathrm{PPO}})\ge1-e_{\mathrm{tot}}-e_0\ge1-\delta$, without requiring independence. On this intersection, Eq.~\eqref{ti:value} gives
\begin{equation}
\CVaR_\alpha\big(G_{\theta_t^{\mathrm{PAIN}}}\big)-\CVaR_\alpha\big(G_{\theta_t^{\mathrm{PPO}}}\big)
\ge\frac{vq(D-b)}{\alpha}(h-\bar p)\ge\frac{vq(D-b)}{2\alpha}(a-\bar p)=2\Delta_{\mathrm{tail}}.
\label{ti:two-delta}
\end{equation}
This proves Eq.~\eqref{ti:tail-gain} and its permanent version. For every pair of training outputs, Eq.~\eqref{ti:value} also gives $J(\theta_t^{\mathrm{PPO}})-J(\theta_t^{\mathrm{PAIN}})=vd_c(p_t^{\mathrm{PAIN}}-p_t^{\mathrm{PPO}})\le vd_c$, proving Eq.~\eqref{ti:mean-cost}.

Finally, empty, correct, and wrong memories all produce $\Delta y_t=\eta_0(F_t-Z_t)$ with $|F_t|\le\rho_{\chP}|Z_t|$. Lemma~\ref{lem:tail-low} therefore proves Eq.~\eqref{ti:low} for every memory content.
\end{proof}

\begin{remark}[Expected tail gain]
For each deterministic $t\in\{T_0,\ldots,T\}$,
\begin{equation}
\E\Big[\CVaR_\alpha\big(G_{\theta_t^{\mathrm{PAIN}}}\big)-\CVaR_\alpha\big(G_{\theta_t^{\mathrm{PPO}}}\big)\Big]
\ge\frac{vq(D-b)}{\alpha}\big[(1-e_{\mathrm{tot}})h-p_0\big]\ge\Delta_{\mathrm{tail}}.
\label{ti:exp-gain}
\end{equation}
Indeed, $\E p_t^{\mathrm{PAIN}}\ge(1-e_{\mathrm{tot}})h$ and Lemma~\ref{lem:tail-low} gives $\E p_t^{\mathrm{PPO}}\le p_0$, while Eq.~\eqref{ti:total} implies
\[
(1-e_{\mathrm{tot}})h-p_0
\ge(h-\bar p)+(\bar p-p_0)-e_{\mathrm{tot}}
\ge\frac{a-\bar p}{2}-\frac{a-\bar p}{8}
\ge\frac{a-\bar p}{4}.
\]
This is a fixed-time expectation bound, not an expectation of the minimum over the window. At full budget it holds for every deterministic $t\ge T_0$.
\end{remark}

\begin{remark}[In-place forgetting]
\label{rem:tail-forget}
As an additional comparison, remove the retained displacement of the actual first entry from the current policy:
\[
p_t^{\mathrm{forget}}=
\begin{cases}
\min\{p_t^{\mathrm{PAIN}},p_{\mathrm{bad}}\},&\text{safe entry},\\
\max\{p_t^{\mathrm{PAIN}},p_{\mathrm{bad}}\},&\text{risky entry},\\
p_t^{\mathrm{PAIN}},&\text{no entry yet}.
\end{cases}
\]
Here $p_{\mathrm{bad}}$ is the old-policy safe probability of the second record that triggered authorization; $p_{\mathrm{bad}}<\bar p$ on $\mathcal E_F$. This operation does not retrain a comparator. The probability difference is at least $h-\bar p$ on $\mathcal E_{\chP}$, nonnegative on $\mathcal E_F\setminus\mathcal E_{\chP}$, and at least $-1$ on $\mathcal E_F^c$, including entries first formed after $T_f$. Hence, for each deterministic $t$ in the window,
\begin{equation}
\begin{aligned}
\E\Big[\CVaR_\alpha\big(G_{\theta_t^{\mathrm{PAIN}}}\big)-\CVaR_\alpha\big(G_{\theta_t^{\mathrm{forget}}}\big)\Big]
&\ge\frac{vq(D-b)}{\alpha}\big[(1-e_{\mathrm{tot}})(h-\bar p)-e_F\big]\\
&\ge\Delta_{\mathrm{tail}}.
\end{aligned}
\label{ti:forget}
\end{equation}
The last step follows from $h-\bar p\ge(a-\bar p)/2$, $h-\bar p\le1$, and $e_F\le e_{\mathrm{tot}}\le(a-\bar p)/8$. In this independent model,
\[
J(\theta_t^{\mathrm{forget}})-J(\theta_t^{\mathrm{PAIN}})
=vd_c(p_t^{\mathrm{PAIN}}-p_t^{\mathrm{forget}}).
\]
\end{remark}

\begin{corollary}[Shared parameters]
\label{cor:tail-shared}
Add to the tail-risk model above an ordinary decision context $s_4$ of probability $v_o>0$, with $v+r+v_o\le1$, in which actions $1$ and $0$ return $-b_o$ and $0$, where $0<b_o<b$. For $\theta=(\theta_1,\theta_2)$ let
\begin{equation}
\pi_\theta(1\mid s_1)=\ell(\theta_1+\xi\theta_2),\qquad
\pi_\theta(1\mid s_4)=\ell(\theta_2),\qquad \xi>0.
\label{ti:shared-param}
\end{equation}
Both methods start from the same parameters and use the three gates and single-entry protocol in both decision contexts. Replace Eq.~\eqref{ti:budget} by $R_{\mathrm{sh}}<\rho_{\chP}\le1$, with $R_{\mathrm{sh}}$ defined in Eq.~\eqref{ti:Rsh}. Under Eqs.~\eqref{ti:shared-force}--\eqref{ti:shared-subst} and Eq.~\eqref{ti:total}, the tail guarantee~\eqref{ti:tail-gain} holds. At $\rho_{\chP}=1$, the permanent-holding conditions extend it to all $t\ge T_0$. For every $t\ge0$, pathwise,
\begin{equation}
J(\theta_t^{\mathrm{PPO}})-J(\theta_t^{\mathrm{PAIN}})\le v(c-qD)+v_ob_o.
\label{ti:shared-cost}
\end{equation}
\end{corollary}
The ordinary returns exceed the tail quantile $-b$. They affect tail value only through the shared update of $p$, and contribute at most $v_ob_o$ to the mean-cost bound.

\textit{Shared structure and joint law.} Set
\[
y=\theta_1+\xi\theta_2,\quad z=\theta_2,\quad
p=\ell(y),\quad p_o=\ell(z),\quad k_\xi=\sqrt{1+\xi^2}.
\]
Then $\langle\nabla y,\nabla z\rangle=\xi>0$. Both methods start from the same $(y_0,z_0)$. The first authorized key may prescribe the safe action, the risky action, or the free ordinary action; simultaneous authorizations use a fixed order. That first key and its two supports are frozen, and no later key enters memory, including outside the correct-formation event. A single episode has loss gradient
\[
X\nabla y+O\nabla z=(X,\xi X+O),
\]
with joint law
\begin{equation}
\begin{array}{@{}lll@{}}
\toprule
X & O & \text{probability}\\
\midrule
d_c(1-p)^2 & 0 & vp\\
-p\,[D(1-q)-pd_c] & 0 & v(1-p)q\\
p\,[qD+pd_c] & 0 & v(1-p)(1-q)\\
0 & b_o(1-p_o)^2 & v_op_o\\
0 & b_op_o^2 & v_o(1-p_o)\\
0 & 0 & 1-v-v_o\\
\bottomrule
\end{array}
\label{ti:joint-law}
\end{equation}
The ordinary baseline is $-b_op_o$, which gives the two atoms of $O$. In particular, $O\ge0$ and $XO=0$. For $Z=B^{-1}\sum_iX_i$ and $Y=B^{-1}\sum_iO_i$,
\begin{equation}
g_{\chA,t}=(Z,\ \xi Z+Y),\qquad Y\ge0,\qquad
\mu_o(p_o):=\E Y=v_ob_op_o(1-p_o)\le Y_*:=\frac{v_ob_o}{4}.
\label{ti:shared-grad}
\end{equation}
The marginal law of $X$ is Eq.~\eqref{ti:atoms}, and
$\|g_{\chA,t}\|\le\max\{k_\xi G_{\chA},b_o\}$.
After correct formation, $-\hat g_{\chP,t}=(1,\xi)/k_\xi$, so
\[
\varpi_t=k_\xi Z+\frac{\xi}{k_\xi}Y,\qquad
\big\|g^{\mathrm{corr}}_{\chP,t}\big\|=\min\big\{2\alpha_{\chP}\widetilde w_t[\eta-p]_+p(1-p)k_\xi,\ \rho_{\chP}\|g_{\chA,t}\|\big\}.
\]
The behavior coordinate then moves by
\begin{equation}
y_{t+1}-y_t=\eta_0k_\xi\big(\|g^{\mathrm{corr}}_{\chP,t}\|-\varpi_t\big),
\label{ti:shared-update}
\end{equation}
Here the factor $k_\xi$ converts the unit teaching direction into displacement of $y$.

\textit{Shared conditions.} Take $I=[l,a]\subset(0,\eta)$ and $p_0<\bar p<a$, and keep $\mu(p)$ and $N(p)$ for the marginal functions of Eq.~\eqref{ti:ZmuN}. Define
\begin{equation}
N_{\min}=\min_{p\in I}N(p)>0,\qquad
R_{\mathrm{sh}}=k_\xi\rho_{\mathrm{crit}}+\frac{\xi Y_*}{k_\xi N_{\min}},
\label{ti:Rsh}
\end{equation}
where $\rho_{\mathrm{crit}}=\max_I\mu/N$. This is a sufficient, possibly conservative threshold. Require
\begin{equation}
R_{\mathrm{sh}}<\rho_{\chP}\le1,\qquad
2\alpha_{\chP}w_*k_\xi\min_{p\in\{l,a\}}(\eta-p)p(1-p)\ge\rho_{\chP}\max\{k_\xi G_I,b_o\}.
\label{ti:shared-force}
\end{equation}
For the second moment, define from the joint law
\begin{equation}
\begin{aligned}
M_{\mathrm{sh}}=\max_{\substack{p\in I\\ p_o\in[0,1]}}\bigg\{&\frac{k_\xi^2\,\E_pX^2+\E_{p_o}O^2}{B}\\
&+\Big(1-\frac1B\Big)\Big[k_\xi^2\mu(p)^2+2\xi\mu(p)\mu_o(p_o)+\mu_o(p_o)^2\Big]\bigg\},
\end{aligned}
\label{ti:Msh}
\end{equation}
where $\E_pX^2$ is given in Eq.~\eqref{ti:X-moments} and
\[
\E_{p_o}O^2=v_ob_o^2p_o(1-p_o)[(1-p_o)^3+p_o^3],\qquad
\E(ZY)=(1-1/B)\mu(p)\mu_o(p_o).
\]
The second identity uses $XO=0$ within an episode and independence across episodes. Thus $M_{\mathrm{sh}}=\max\E\|g_{\chA,t}\|^2$; the maximization includes the closure $p_o\in[0,1]$. Define
\begin{equation}
\begin{gathered}
d_{\mathrm{sh}}=k_\xi(\rho_{\chP}-R_{\mathrm{sh}})N_{\min},\qquad
V_{\mathrm{sh}}=k_\xi^2(1+\rho_{\chP})^2M_{\mathrm{sh}},\\
b_{-,\mathrm{sh}}=(1-\rho_{\chP})\max\{k_\xi^2u_I,\xi b_o\},\qquad
G_y=\max\{k_\xi^2c,\xi b_o\},\\
\vartheta_{\mathrm{sh}}=\frac{2d_{\mathrm{sh}}}{\eta_0\big[V_{\mathrm{sh}}+2b_{-,\mathrm{sh}}d_{\mathrm{sh}}/3\big]}.
\end{gathered}
\label{ti:shared-consts}
\end{equation}
The formation parameters of the shared model are
\begin{equation}
\begin{gathered}
\vartheta_{0,\mathrm{sh}}=\frac{2Bd_c}{\eta_0k_\xi^2(M+2G_{\chA}d_c/3)}\ge1,\qquad
e_0=\exp\big[-\vartheta_{0,\mathrm{sh}}(\operatorname{logit}\bar p-y_0)\big],\\
l_0=\ell(y_0-\eta_0G_yT_f)>l.
\end{gathered}
\label{ti:shared-formation}
\end{equation}
The quantities $T_f,q_f,e_B,e_F$ keep their expressions in Eq.~\eqref{ti:formation}, with $e_0$ from Eq.~\eqref{ti:shared-formation}. In Eqs.~\eqref{ti:Hn}--\eqref{ti:hold-full},
\begin{equation}
\text{replace}\quad(d_*,V_*,b_-,\vartheta,c)\quad\text{by}\quad
(d_{\mathrm{sh}},V_{\mathrm{sh}},b_{-,\mathrm{sh}},\vartheta_{\mathrm{sh}},G_y),
\label{ti:shared-subst}
\end{equation}
and use the new $l_0$ to obtain $e_{\mathrm{arr}},e_E,e_H,h$. Require Eq.~\eqref{ti:total}, with the same $\Delta_{\mathrm{tail}}$. All bounds are uniform in $z\in\R$.

\begin{proof}[Proof of Corollary~\ref{cor:tail-shared}]
\textit{1. Budget and drift.} Since $\|g_{\chA,t}\|\ge|Z|$ and $\mu_o\le Y_*$,
\begin{equation}
\frac{\E\varpi_t}{\E\|g_{\chA,t}\|}
\le k_\xi\frac{\mu(p)}{N(p)}+\frac{\xi Y_*}{k_\xi N(p)}
\le R_{\mathrm{sh}}.
\label{ti:shared-ratio}
\end{equation}
On $I$, each episode has gradient norm at most $\max\{k_\xi G_I,b_o\}$; Eq.~\eqref{ti:shared-force} therefore saturates the cap for every batch. Put $W_{\mathrm{sh}}=\rho_{\chP}\|g_{\chA,t}\|-\varpi_t$. Then
\[
\begin{aligned}
\Delta y&=\eta_0k_\xi W_{\mathrm{sh}},&
\E_t\Delta y&\ge\eta_0d_{\mathrm{sh}},\\
|W_{\mathrm{sh}}|&\le(1+\rho_{\chP})\|g_{\chA,t}\|,&
\E_t(\Delta y)^2&\le\eta_0^2V_{\mathrm{sh}}.
\end{aligned}
\]
Also $\|g_{\chA,t}\|\ge|\varpi_t|$ and the episode types are mutually exclusive, giving
\[
\begin{aligned}
W_{\mathrm{sh}}&\ge-(1-\rho_{\chP})[\varpi_t]_+,\\
k_\xi\varpi_t&=B^{-1}\sum_i(k_\xi^2X_i+\xi O_i)
\le\max\{k_\xi^2u_I,\xi b_o\},\\
\Delta y&\ge-\eta_0b_{-,\mathrm{sh}},\qquad
\frac{\E_t(\Delta y)^2}{\E_t\Delta y}
\le\frac{\eta_0V_{\mathrm{sh}}}{d_{\mathrm{sh}}}.
\end{aligned}
\]
Globally, $X\le c$, $O\le b_o$, and correct teaching contributes nonnegatively to $y$, so $\Delta y\ge-\eta_0G_y$. Lemma~\ref{lem:interval-drift} now gives exactly the exponent $\vartheta_{\mathrm{sh}}$ and substitution~\eqref{ti:shared-subst}.

\textit{2. Formation and PPO.} Before teaching,
\[
\Delta y=-\eta_0(k_\xi^2Z+\xi Y)\le-\eta_0k_\xi^2Z.
\]
Apply the exponential calculation of Lemma~\ref{lem:tail-low} with step size $\eta_0k_\xi^2$. Since $Y\ge0$, it gives a supermartingale $e^{\vartheta_{0,\mathrm{sh}}y_t}$ without requiring independence of $Y$ and $Z$. Its maximal inequality and the concave transformation used in that lemma yield
\begin{equation}
\Pr\Big(\sup_t p_t^{\mathrm{PPO}}\ge\bar p\Big)\le e_0,
\qquad \E p_t^{\mathrm{PPO}}\le p_0.
\label{ti:shared-ppo}
\end{equation}
The global lower increment bound gives $p_\tau\ge l_0$ whenever $\tau\le T_f$.
If an inspected batch contains at least $k$ exogenous bad episodes, its $k$ lowest returns exclude $-c,-b_o,0$, all of which exceed $-b$. Lemma~\ref{lem:tail-formation} therefore applies with the same auxiliary coupling, support bound $q_f$, and two-support count. Thus
\[
\Pr(\mathcal E_F)\ge1-e_F.
\]
On $\mathcal E_F$ the first key is safe. A risky or free ordinary first key, including one authorized after $T_f$, is charged to $\mathcal E_F^c$ rather than excluded from the protocol.

\textit{3. Holding and values.} The same event construction gives
$\Pr(\mathcal E_{\chP})\ge1-e_{\mathrm{tot}}$ and $p_t^{\mathrm{PAIN}}\ge h$ throughout the target window. At full budget, on $I$,
\[
\Delta y=\eta_0k_\xi(\|g_{\chA,t}\|-\varpi_t)\ge0.
\]
Together with the global downward-jump bound $\eta_0G_y$ and $h\ge l$, this gives permanent holding. Ordinary returns remain above the quantile $-b$, so
\begin{equation}
\begin{aligned}
\CVaR_\alpha(G_\theta)&=-b-\frac{vq(D-b)}{\alpha}(1-p),\\
J(\theta)&=-rb-vqD-vd_cp-v_ob_op_o.
\end{aligned}
\label{ti:shared-value}
\end{equation}
Intersect $\mathcal E_{\chP}$ with the PPO no-crossing event of Eq.~\eqref{ti:shared-ppo}. The union bound gives failure probability at most $e_{\mathrm{tot}}+e_0\le\delta$, without an independence assumption. Equation~\eqref{ti:two-delta} then proves the window and permanent tail guarantees. Finally,
\begin{equation}
J(\theta_t^{\mathrm{PPO}})-J(\theta_t^{\mathrm{PAIN}})
=vd_c(p_t^{\mathrm{PAIN}}-p_t^{\mathrm{PPO}})
+v_ob_o(p_{o,t}^{\mathrm{PAIN}}-p_{o,t}^{\mathrm{PPO}})
\le vd_c+v_ob_o.
\label{ti:shared-mean}
\end{equation}
\end{proof}

\begin{remark}[Additional comparisons in the shared model]
For each deterministic time in the window, Eq.~\eqref{ti:exp-gain} follows from $\Pr(\mathcal E_{\chP})\ge1-e_{\mathrm{tot}}$ and Eq.~\eqref{ti:shared-ppo}. Define in-place forgetting by the actual first key:
\[
\begin{array}{@{}lll@{}}
\toprule
\text{First key} & p\text{ after forgetting} & p_o\text{ after forgetting}\\
\midrule
\text{safe entry} & \min\{p,p_{\mathrm{bad}}\} & p_o\\
\text{risky entry} & \max\{p,p_{\mathrm{bad}}\} & p_o\\
\text{free ordinary entry} & p & \max\{p_o,p_{o,\mathrm{bad}}\}\\
\text{no entry} & p & p_o\\
\bottomrule
\end{array}
\]
Here $p_{o,\mathrm{bad}}$ is the costly-action probability of the old policy in the second support record. The inverse map $(y,z)\mapsto(y-\xi z,z)$ realizes every listed output pair while preserving the other output. Thus this is an in-place policy comparison, not independent retraining. Remark~\ref{rem:tail-forget} applies on $\mathcal E_F$, and the expected loss of safe probability on its complement is at most $e_F$; hence Eq.~\eqref{ti:forget} holds. For the mean,
\[
\E\big[J(\theta_t^{\mathrm{forget}})-J(\theta_t^{\mathrm{PAIN}})\big]
=vd_c\,\E\big(p_t^{\mathrm{PAIN}}-p_t^{\mathrm{forget}}\big)+v_ob_o\,\E\big(p_{o,t}^{\mathrm{PAIN}}-p_{o,t}^{\mathrm{forget}}\big).
\]
The ordinary term is nonpositive and nonzero only for a free ordinary first key, an event contained in $\mathcal E_F^c$. Consequently,
\[
\begin{aligned}
-v_ob_oe_F&\le v_ob_o\,\E(p_{o,t}^{\mathrm{PAIN}}-p_{o,t}^{\mathrm{forget}})\le0,\\
vd_c[(1-e_{\mathrm{tot}})(h-\bar p)-e_F]-v_ob_oe_F
&\le\E[J(\theta_t^{\mathrm{forget}})-J(\theta_t^{\mathrm{PAIN}})]\le vd_c.
\end{aligned}
\]
No sign is asserted for the full mean difference.
\end{remark}

\paragraph{Non-emptiness.}
Fix Eq.~\eqref{ti:params} and $0<l<p_0<\bar p<a<\eta\le1/2$. For every $\delta\in(0,1)$, conditions (i)--(v) hold for some finite design with $\rho_{\chP}<1$:
\begin{enumerate}
\item Set $R_f=1$ and $k=\lceil\alpha B\rceil$. Since $\alpha<r$ and $vq(1-\bar p)>0$, a sufficiently large finite $B$ gives $k\ge2$ and makes
\[
\Pr\{\mathrm{Bin}(B,r)<k\},\qquad
\Pr\{\mathrm{Bin}(B,vq(1-\bar p))<2\}
\]
arbitrarily small.
\item Fix this $B$. Negative-gradient batches have positive probability throughout $[l,a]$, so continuity and compactness give $\rho_{\mathrm{crit}}<1$. Choose $\rho_{\mathrm{crit}}<\rho_{\chP}<1$ and then a finite $\alpha_{\chP}$ satisfying Eq.~\eqref{ti:force}. The resulting $d_*,V_*,K_*$ are fixed and finite, with $d_*>0$.
\item Fix a sufficiently small $e_H>0$. As $\eta_0\downarrow0$, choose
\[
n=\left\lceil\frac{2(\operatorname{logit}a-\operatorname{logit}l)}{\eta_0d_*}\right\rceil,
\qquad T=T_f+2n.
\]
Then
\[
l_0\to p_0>l,\quad \vartheta_0\to\infty,\quad
e_0,e_E,e_{\mathrm{arr}}\to0,\quad
\eta_0c+\vartheta^{-1}\log(T/e_H)\to0,\quad h\to a.
\]
Allocating the counting errors and $e_H$ first, then decreasing $\eta_0$, satisfies Eq.~\eqref{ti:total} for a finite window.
\end{enumerate}
For the shared model, assume $v+r<1$ and fix $0<v_o\le1-v-r$, $0<b_o<b$. As $\xi\downarrow0$,
\[
R_{\mathrm{sh}}\to\rho_{\mathrm{crit}}<\rho_{\chP},
\]
while the shared moments and jump bounds remain finite. Choose a sufficiently small $\xi>0$, reselect the teaching strength, and repeat step 3 with the shared constants. This preserves positive ordinary-context probability and cost, and genuine sharing. Neither construction asserts an infinite-time guarantee for fixed parameters when $\rho_{\chP}<1$.

\paragraph{A numerical instance.}
The existence argument lets $\eta_0\downarrow0$. The following numbers show that the bounds are non-vacuous at ordinary parameter magnitudes. The model has $v=0.1$, $r=0.2$, $q=0.04$, $D=10$, $c=0.5$, $b=1$, and $\alpha=0.05$. The algorithm uses $p_0=0.2$, $B=128$, $\eta_0=0.01$, $k=7$, $U=4$, $\eta=0.5$, and $\alpha_{\chP}=1000$. The design takes $\bar p=0.224$, $l=0.14$, $R_f=14$, and $T=10^6$, and the weight bound is $w_*>0.99$. Then $T_f=53$, $d_c=0.1$, $vq(D-b)/\alpha=0.72$, $e_F<0.0251$, and $e_0<10^{-35}$. Take $\delta=0.05$ and $e_H=0.002$ when $\rho_{\chP}<1$. For the independent-model rows, use the bounds below and choose the smallest integer $n$ for which $e_{\mathrm{arr}}\le0.005$. The tables report the independent high-budget, shared high-budget, and independent low-budget cases.

\textit{Entry bound.} Write $u_+(p)=\max\{d_c(1-p)^2,p(qD+d_cp)\}$. The two branches of $y-\eta_0u_+(\ell(y))$, with $p=\ell(y)$, satisfy
\[
\begin{aligned}
\frac{d}{dy}\big[y-\eta_0d_c(1-p)^2\big]
&=1+2\eta_0d_cp(1-p)^2\ge1,\\
\frac{d}{dy}\big[y-\eta_0p(qD+d_cp)\big]
&\ge1-\frac{\eta_0(qD+2d_c)}4\ge0.
\end{aligned}
\]
Here $\eta_0(qD+2d_c)\le4$, so their minimum is nondecreasing. Correct teaching contributes nonnegatively to $y$ and $Z\le u_+(p)$; hence a step from $y\ge\operatorname{logit}a$ ends at or above $\operatorname{logit}a-\eta_0u_+(a)\ge\operatorname{logit}a-\eta_0u_I$. The excursion proof of Lemma~\ref{lem:tail-hold} therefore permits $c\mapsto u_I$ in Eqs.~\eqref{ti:hold}--\eqref{ti:hold-full} for these numerical rows. The formation bound still uses $c$.

\textit{Moment bounds.} Let $A$ be the event that the batch contains at least one disaster and set
\[
\begin{aligned}
s(p)&=1-vq(1-p),\\
K_N(p)&=2\left[1+\frac{q[(1-q)D-pd_c]}{d_c}\right]s(p)^{B-1}-1,\\
H_N(p)&=\frac{\E_pZ^2}{\mu(p)}
=\frac{d_c^2[(1-p)^3+p^3]+pq(1-q)D^2}{Bd_c}
+\left(1-\frac1B\right)\mu(p),\\
\E_p[-Z;A]&=-\mu(p)+\big[\mu(p)+vq(1-p)p[D(1-q)-pd_c]\big]s(p)^{B-1},\\
N(p)&=\mu(p)+2\E_p[(-Z)_+]\ge\mu(p)+2\E_p[-Z;A]=\mu(p)K_N(p).
\end{aligned}
\]
For the specified parameters and $p\in[l,1/2]$, differentiation gives
$K_N'>0$, $H_N'\ge0.30$, $H_N\le0.153$, and $K_N'/K_N\le0.608$.
Thus $K_N$, $H_N$, and $H_N/K_N$ are increasing, the last because $0.30/0.153>0.608$. Since $\mu$ is also increasing, the constants used in the independent rows satisfy
\[
\begin{aligned}
\rho_{\mathrm{crit}}&\le K_N(l)^{-1}=0.1907736066\ldots,\\
d_*&\ge\mu(l)[\rho_{\chP}K_N(l)-1],\\
V_*&\le(1+\rho_{\chP})^2\mu(a)H_N(a),\\
K_*&\le(1+\rho_{\chP})^2\frac{H_N(a)}{K_N(a)}.
\end{aligned}
\]
Substitution into Eqs.~\eqref{ti:drift-consts}--\eqref{ti:total}, with the refined entry bound above, gives the reported $T_0$ and $h$.

For the shared rows, $\E O^2\le v_ob_o^2/12$, since $x(1-3x)\le1/12$ for $x=p_o(1-p_o)$. Differentiating Eq.~\eqref{ti:X-moments} also gives $\frac{d}{dp}\E_pX^2>0$ on the present interval. Hence, uniformly in $p_o$,
\[
\begin{aligned}
N_{\min}&\ge\underline N:=\mu(l)K_N(l)=0.006311145559\ldots,\\
R_{\mathrm{sh}}&\le\overline R_{\mathrm{sh}}:=\frac{k_\xi}{K_N(l)}
+\frac{\xi Y_*}{k_\xi\underline N}
=0.1976374824\ldots,\\
M_{\mathrm{sh}}&\le\overline M_{\mathrm{sh}}:=
\frac{k_\xi^2\E_aX^2}{B}+\frac{v_ob_o^2}{12B}\\
&\quad+\left(1-\frac1B\right)
\left[k_\xi^2\mu(a)^2+2\xi\mu(a)Y_*+Y_*^2\right]
=0.0003781086323\ldots.
\end{aligned}
\]
Here $\xi=0.1$, $v_o=0.3$, $b_o=0.005$, and $a=0.49$ as in the shared table. Substituting $(\underline N,\overline R_{\mathrm{sh}},\overline M_{\mathrm{sh}})$ into Eqs.~\eqref{ti:shared-consts}--\eqref{ti:shared-subst}, with the tabulated $n=T_0-T_f$ and the unchanged entry bound $G_y$, certifies every displayed shared floor, failure bound, and tail gap. Those displayed bounds are conservative; the simulation columns are separate empirical results.

For these parameters, Lemma~\ref{lem:tail-low} bounds the probability of ever reaching $\bar p$ when $\rho_{\chP}<\rho_1\simeq0.1152$. The sufficient drift threshold is bounded by $0.190774$; installation and holding additionally require conditions (i)--(v), checked at the budgets in the tables below. Pointwise computation from the finite law puts the batch-level lower threshold $\inf_{0<p\le\bar p}\mu(p)/N(p)$ at about $0.18$, and in the simulation the caps $0.12$ and $0.17$ did not install the correction within $3\times10^5$ steps either. The simulation draws from the synthetic finite law, starts from empty memory, and runs the full tail screening, paired replay, two-support rule, periodic re-verification, and the update of Eq.~\eqref{ti:update}, or of Eq.~\eqref{ti:shared-update} in the shared model. Each value of $\rho_{\chP}$ uses 48 paths of $10^6$ steps, except $3\times10^5$ steps at $\rho_{\chP}=0.05$. Formation is measured on a separate set of $20{,}000$ paths, of which $97.8\%$ form the correct entry within $53$ steps, against a bound of $97.49\%$. The bound $T_0$ on the arrival step is $2.8$ to $4.8$ times the simulated mean. The simulation is not evidence from the arenas and does not replace the probability bounds above.

\medskip\noindent \textbf{Independent model above the threshold.} The closed-form bound is $\rho_{\mathrm{crit}}\le0.190774$. The window gap is $\tfrac{vq(D-b)}{\alpha}(h-\bar p)$ from Eq.~\eqref{ti:two-delta}, which is at least $2\Delta_{\mathrm{tail}}$, and the expected gap is the first lower bound in Eq.~\eqref{ti:exp-gain}. All four rows satisfy Eq.~\eqref{ti:total}. At $\rho_{\chP}=1$ the refined floor $h$ is permanent. The last two columns are a synthetic simulation, not bounds: the mean step of arrival at $a$ and the lowest $p$ after arrival.
\begin{center}\footnotesize
\begin{tabular*}{\linewidth}{@{\extracolsep{\fill}}lcccccccc@{}}
\toprule
 & & & & & \multicolumn{2}{c}{CVaR gap $\ge$} & \multicolumn{2}{c}{Synthetic simulation}\\
\cmidrule(lr){6-7}\cmidrule(l){8-9}
$\rho_{\chP}$ & $a$ & $T_0$ & $h$ & $e_{\mathrm{tot}}+e_0\le$ & window & expected & arrival step & lowest $p$\\
\midrule
$0.25$ & $0.4975$ & $604{,}951$ & $0.4786$ & $0.0321$ & $0.1833$ & $0.1895$ & $142{,}593$ & $0.4955$\\
$0.3$ & $0.497$ & $304{,}209$ & $0.4847$ & $0.0321$ & $0.1877$ & $0.1938$ & $86{,}537$ & $0.4962$\\
$0.9$ & $0.491$ & $41{,}603$ & $0.4871$ & $0.0321$ & $0.1894$ & $0.1954$ & $15{,}072$ & $0.4910$\\
$1$ & $0.49$ & $36{,}297$ & $0.4894$ & $0.0301$ & $0.1911$ & $0.1978$ & $13{,}183$ & $0.4900$\\
\bottomrule
\end{tabular*}
\end{center}

\medskip\noindent \textbf{Shared model.} Here $\xi=0.1$, $v_o=0.3$, $b_o=0.005$, and $a=0.49$, for which $R_{\mathrm{sh}}<0.198$. The simulation starts from $p_0=0.2$ and $p_{o,0}=0.5$, that is, $(y_0,z_0)=(\operatorname{logit}0.2,0)$, for both methods. Columns are as in the previous table, with the constants of Eq.~\eqref{ti:shared-subst}, and at $\rho_{\chP}=1$ the floor $h$ is permanent. The mean cost against PPO is at most $vd_c+v_ob_o=0.0115$ by Eq.~\eqref{ti:shared-cost} and about $0.0049$ in the synthetic simulation.
\begin{center}\footnotesize
\begin{tabular*}{\linewidth}{@{\extracolsep{\fill}}lccccccc@{}}
\toprule
 & & & & \multicolumn{2}{c}{CVaR gap $\ge$} & \multicolumn{2}{c}{Synthetic simulation}\\
\cmidrule(lr){5-6}\cmidrule(l){7-8}
$\rho_{\chP}$ & $T_0$ & $h$ & $e_{\mathrm{tot}}+e_0\le$ & window & expected & arrival step & lowest $p$\\
\midrule
$0.25$ & $700{,}053$ & $0.4403$ & $0.0322$ & $0.1557$ & $0.1628$ & $146{,}435$ & $0.4866$\\
$0.4$ & $160{,}053$ & $0.4717$ & $0.0322$ & $0.1783$ & $0.1846$ & $48{,}098$ & $0.4897$\\
$0.9$ & $45{,}053$ & $0.4805$ & $0.0322$ & $0.1846$ & $0.1908$ & $14{,}913$ & $0.4900$\\
$1$ & $40{,}053$ & $0.4887$ & $0.0301$ & $0.1905$ & $0.1972$ & $13{,}129$ & $0.4900$\\
\bottomrule
\end{tabular*}
\end{center}

\Needspace{9\baselineskip}
\medskip\noindent \textbf{Low budget.} Bounds of Lemma~\ref{lem:tail-low} in the independent model, where $\rho_1\simeq0.1152$. The last column is the highest $p$ over the run in a synthetic simulation.
\begin{center}\footnotesize
\begin{tabular*}{\linewidth}{@{\extracolsep{\fill}}lcccc@{}}
\toprule
$\rho_{\chP}$ & $\vartheta_1$ & $\Pr(\sup_tp_t\ge0.224)\le$ & $\Pr(\sup_tp_t\ge0.3)\le$ & Synthetic simulation: highest $p$\\
\midrule
$0$ (PPO) & $571.0$ & $10^{-35}$ & $10^{-133}$ & $0.2004$\\
$0.05$ & $313.6$ & $10^{-19}$ & $10^{-73}$ & $0.2002$\\
$0.10$ & $71.1$ & $4\times10^{-5}$ & $10^{-16}$ & not simulated\\
\bottomrule
\end{tabular*}
\end{center}

\paragraph{Scope.}
The result is a finite-time tail advantage in the specified model, with permanent holding only in the full-budget branch. $T$ and $T_0$ count actor updates; verification queries cost extra. No convergence $p_t\to\eta$ or global optimization claim is made. The comparator is mean-return PPO, and the optimizer is the stated Euclidean update; neither a same-objective risk-sensitive comparator nor Adam is covered.

\endgroup

\section{Environment, Invariants, and the Three-Layer Principle}
\label{app:env}

The execution engine replays recorded order and trade events and reconstructs per-price queues under price-time priority. The agent's shadow orders queue behind recorded volume and fill only from recorded executable flow after the queue ahead is depleted. The engine was frozen and golden-tested before all audits, and its accounting invariants (inventory conservation, cash consistency, fill-source attribution) hold to machine precision on every episode. A reconstruction defect recorded marketable orders as resting and created ghost book levels. The rebuild fixed it with a double-sided marketable invariant (Appendix~\ref{app:audit}), and results it affects are marked as pre-fix.

The system keeps three layers apart. The environment exposes the mechanics and guarantees feasibility, the Router (the POV schedule in Section~\ref{sec:exp-exec}) maps state to a baseline action deterministically, and the agent adds a bounded residual. Three earlier departures from this separation were removed: a redirect of rejected limit orders to market orders, environment-side cancellation of resting orders after a fixed lifetime, and a $50\%$ passive target on uncontrolled action axes in place of the Router's reference, which coupled the stale-rescue lever $x$ to passive reconciliation. All three behaviors are now explicit, controllable, and logged.

\section{Statistical Protocol}
\label{app:protocol}

Uncertainty is reported at the level of independent observations. In the simulator arenas this is the training seed (40 confirmatory seeds in the corridor, three blocks of 40 in the maze, 96 seed clusters in the sepsis simulator), with bootstrap intervals over seeds. In the execution data it is the trading day, because stock-days on the same day share the market's move. Every execution interval is a trading-day-clustered bootstrap with 1{,}500 resamples over paired same-tape differences, with the five seeds averaged inside each resample. Each month has 8 to 10 clusters.

Feasibility is judged per seed-month on the point estimate of the monthly mean against the pre-registered budget of $-0.2$\,bp. These data cannot resolve the budget at the interval level. With 8 to 10 trading days per month, the day-clustered interval of a monthly mean is 13 to 21\,bp wide, against a budget of $0.2$\,bp.

Every comparison is paired on the same seeds, tapes, or trading days, and every arm uses the same admission and feasibility machinery, so the market's own move cancels in the difference. Tails are paired differences against the reference policy on the same stock-days.

Thresholds and configurations are fit on training data. No training parameter was fit on the confirmatory seeds of the corridor or the maze, and no network weight or threshold of the execution system was fit on its test months (Appendix~\ref{app:exec}). The $b$ cap and the number of policy updates are set by rules evaluated on the training months only (Appendix~\ref{app:exec-scope}). Ex-post regime-optimal comparators appear only as diagnostics and are never presented as deployable frozen policies. Validity screening excludes and counts data or simulator degeneracies, and it keeps and reports economically hard episodes.

\section{Experimental Details}
\label{app:arenas}
\label{sec:synth-results}

Numbers for the corridor, the Guarded Maze, and the sepsis simulator come from result files in the code repository (\url{https://github.com/HaochenYe-1/PAIN-PPO-ICLR2027}), with scripts that regenerate the main tables. Execution numbers come from per-stock-day gain files derived from exchange data. The market data and the execution system are confidential, so the code and data of the execution experiment are not released.

Table~\ref{tab:verification-cost} lists what verification costs in each arena.

\begin{table}[!ht]
\caption{\textbf{Verification cost per arena.} Replays count toward each arena's interaction budget. Training time is relative to plain PPO. Per update, verification takes about 905 closed-form evaluations in the corridor and about 512 replays in the maze. The sepsis store is built once, in about 65\,s on one machine against about 21\,s for training.}
\label{tab:verification-cost}
\centering\footnotesize
\setlength{\tabcolsep}{3pt}
\begin{tabular*}{\linewidth}{@{\extracolsep{\fill}}>{\raggedright\arraybackslash}p{1.6cm}>{\raggedright\arraybackslash}p{3.0cm}>{\raggedright\arraybackslash}p{3.1cm}>{\raggedright\arraybackslash}p{2.7cm}>{\raggedright\arraybackslash}p{2.4cm}@{}}
\toprule
Arena & Episodes inspected & Verification & Extra interaction & Training time\\
\midrule
Corridor & worst 10\% of each batch & closed form on the recorded tape & none & $1.4\times$\\
Guarded Maze & worst 5\% of each batch & 4 steps per episode, 4 paired replays per step & about 0.96M steps per run (48\% of training) & $1.12\times$\\
Sepsis & deaths among 12{,}000 tapes, once & each candidate on up to 1{,}500 tapes, once & about 380{,}000 replays, once & $1.2\times$ (teaching phase)\\
Execution & training stock-days below $-60$\,bp, every 10 updates & 3 steps per tail episode, 2 to 4 probes per step & about 6{,}200 episodes per refresh & $1.14$--$1.20\times$\\
\bottomrule
\end{tabular*}
\end{table}

PAIN has two parts that can be tested separately. Admission decides what is stored, and retention decides how stored corrections act on later updates. Table~\ref{tab:ablation-map} changes one part at a time. Replacing counterfactual admission by severity or by observed association removes most of the gain. The tail condition matters once the verifier is noisy and in the Guarded Maze. Keeping the pipeline but changing what is stored, with shuffled keys or rehearsed earlier actions, also removes the gain, so the content of the corrections matters. Among selections of the same size, cross-tape consolidation keeps the entries that reproduce, and it raises the tail where most candidates do not reproduce ($+33$ against $+16$ and $+18$, Appendix~\ref{app:screening}).

\begin{table}[!ht]
\caption{\textbf{Component controls.} Each row changes one part of PAIN. Corridor: median $\Delta\CVaR_{5\%}$ and seeds within budget. Maze: converged seeds of 20. Sepsis: gain over the backbone, or PAIN's lead. Execution: $\Delta\CVaR_{5\%}$ in bp, July / August / June.}
\label{tab:ablation-map}
\centering\footnotesize
\begin{tabular*}{\linewidth}{@{\extracolsep{\fill}}>{\raggedright\arraybackslash}p{4.1cm}>{\raggedright\arraybackslash}p{2.3cm}>{\raggedright\arraybackslash}p{3.7cm}>{\raggedright\arraybackslash}p{2.6cm}@{}}
\toprule
Control & Arena & Control result & PAIN-PPO\\
\midrule
\multicolumn{4}{@{}l}{\emph{What is admitted}}\\
Severity only & Corridor & $+5.3$, 29/40 & $+47.4$, 39/40\\
Failure memory & Corridor & $+5.9$, 29/40 & $+47.4$, 39/40\\
Observed association & Sepsis, 2 segments & $-0.0180$, $+0.0032$ & $+0.0205$, $+0.0490$\\
No avoidable failure ($\lambda=1$) & Sepsis & nothing admitted, gain $0$ & ---\\
No tail condition & Corridor, $\sigma=5$ & $+3.4$ & $+51.3$\\
No tail condition & Maze & 0/20 & 18/20\\
\midrule
\multicolumn{4}{@{}l}{\emph{What is stored}}\\
Shuffled keys & Corridor & $+1.2$, 28/40 & $+47.4$, 39/40\\
Rehearse earlier actions & Sepsis shift & PAIN ahead by $+0.0254$ $[+0.0005,+0.0474]$, 10/12 & ---\\
Rehearse earlier actions, all entries & Sepsis shift & PAIN ahead by $+0.0351$ $[+0.0095,+0.0583]$, 11/12 & ---\\
\midrule
\multicolumn{4}{@{}l}{\emph{How it is applied}}\\
Supervised regression & Corridor & $+42.4$, 13/40 & $+47.4$, 39/40\\
Supervised plan selector & Execution & $23.6$ / $8.9$ / $14.1$ & $65.0$ / $26.3$ / $36.0$\\
One-tape support ($n_{\min}=1$) & Maze & 19/20 & 18/20\\
\midrule
\multicolumn{4}{@{}l}{\emph{Whole channel}}\\
No teaching & Corridor & $+0.4$, 36/40 & $+47.4$, 39/40\\
Pain channel off, retrained & Execution & $54.2$ / $18.3$ / $29.1$ & $65.0$ / $26.3$ / $36.0$\\
\bottomrule
\end{tabular*}
\end{table}

\subsection{Clean Corridor: scoring the admission rule against ground truth}
\label{app:corridor}

\begin{figure}[h]
    \centering
    \includegraphics[width=\linewidth]{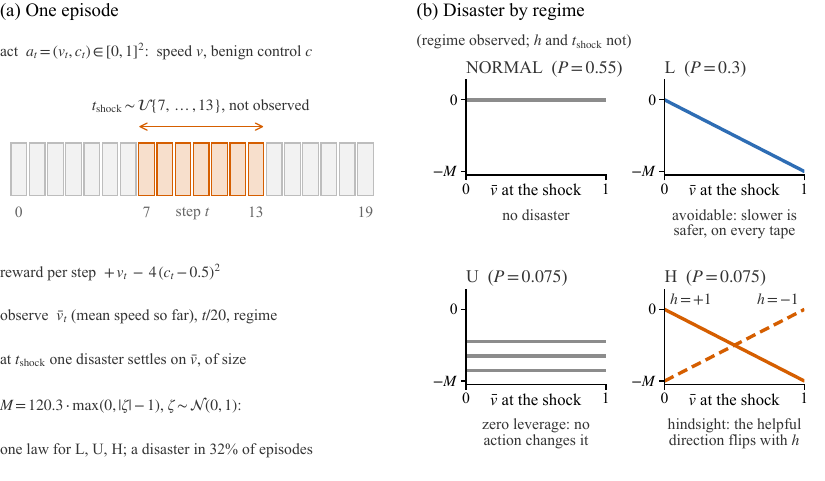}
    \caption{\textbf{The Clean Corridor.} (a) One episode of 20 steps. The disaster settles once, at a hidden step in $\{7,\dots,13\}$, on the mean speed $\bar v$ so far. Its size $M$ has the same law in every regime. (b) The disaster against $\bar v$ in each regime, in units of $M$, with the regime probabilities of the confirmatory runs. Three independent draws $\tilde v$ are shown for U.}
    \label{fig:corridor-env}
\end{figure}

The corridor has twenty steps, and the action is $a=(v,c)$. The speed $v$ is pure gain in ordinary steps and therefore tempting. The control $c$ is benign, has its optimum at $0.5$, and only costs when moved. Each tape draws one of four observable regimes and a hidden shock time $t_{\mathrm{shock}}$, uniform on $\{7,\dots,13\}$. At that step a disaster settles once on the mean speed $\bar v$ so far. Its magnitude $M=K\cdot\mathrm{relu}(|\zeta|-m_0)$, $\zeta\sim\mathcal N(0,1)$, is drawn independently of the regime:
\begin{center}
\footnotesize
\begin{tabular*}{\linewidth}{@{\extracolsep{\fill}}lll@{}}
\toprule
Regime & Disaster & Class\\
\midrule
NORMAL & none & ---\\
L & $-M\,\bar v$, $\bar v$ the average speed so far & avoidable\\
U & $-M\,\tilde v$, $\tilde v$ an independent draw with the law of $\bar v$ & zero leverage\\
H & $-M\,\bar v$ or $-M\,(1-\bar v)$, chosen by an unobserved $h=\pm1$ & hindsight\\
\bottomrule
\end{tabular*}
\end{center}
Three properties hold by construction and are checked on 200{,}000 tapes. The expected severity is equal across L, U, and H, so the posterior probability of L in every severity quintile equals the prior ($0.6613$ to $0.6735$ against $0.6669$). The U disaster does not depend on the action (the shock at $\bar v=0$ and at $\bar v=1$ differs by exactly zero). The corrective direction is the same on every L tape (0 of 3{,}000 flips) and flips with $h$ on H (2{,}358 positive against 2{,}388 negative). Figure~\ref{fig:corridor-env} draws one episode and the disaster law of each regime.

Each admission rule is scored by the fraction of admitted events that come from L tapes, under a fixed reference policy ($v=c=0.5$) on 20{,}000 tapes.
\begin{center}
\footnotesize
\setlength{\tabcolsep}{3pt}
\begin{tabular*}{\linewidth}{@{\extracolsep{\fill}}lrrrl@{}}
\toprule
Admission rule & Events & Precision & Base rate & Admitted from\\
\midrule
(i) severity only & 39{,}995 & 0.664 & 0.663 & L 26{,}539, U 6{,}600, H 6{,}856\\
(ii) (i) + same-tape verification & 15{,}993 & 0.788 & 0.663 & L 12{,}600, H 3{,}393\\
(iii) (ii) + cross-tape agreement (Pain) & 12{,}602 & \textbf{1.000} & 0.663 & L 12{,}599, H 3\\
\quad (iii) without the tail condition & 13{,}064 & 1.000 & 0.663 & L 13{,}060, H 4\\
\quad (iii) with shuffled retrieval keys & 15{,}504 & 0.790 & 0.663 & L 12{,}242, H 3{,}262\\
\bottomrule
\end{tabular*}
\end{center}
Rule (ii) removes every U tape. Rule (iii) removes all but 3 of the 3{,}393 H events and loses one L tape. Which gate removes which class follows from the three properties above, not from tuning. At the training batch size (256 tapes per update, about 25 in the tail, 60 updates), rule (iii) admits 9{,}363 L and 662 H events (precision $0.934$) and rule (ii) 9{,}491 L and 2{,}467 H ($0.794$).

\subsubsection{End-to-end results}

Forty fresh seeds are trained for 60 updates and evaluated on 6{,}000 tapes. Every arm has the mean budget of $-0.2$, the same budget controller, and the same best-feasible snapshot selection. For each seed the backbone PPO is trained with the Pain channel off under the same protocol, and its $\CVaR_{5\%}$ on the same tapes is the reference for every $\Delta$ in Table~\ref{tab:corridor}. This reference varies across seeds (median $-83.23$, range $-101.4$ to $-19.9$), so every comparison is paired within the seed. The mean return on L is flat in the speed by calibration, so PPO has no gradient there and the backbone's L speed is bimodal across seeds (21 seeds near 0.94, 16 between 0.3 and 0.8, 3 near 0.06). The L medians of the two backbone rows therefore differ, although 34 of 40 seeds agree within 0.05. PAIN-PPO uses $\rho_{\chP}=0.25$, chosen by the rule of Appendix~\ref{app:canonical-crossarena} on calibration seeds 240--259. The failure-memory arm stores and retrieves failures as FEMA \citep{miao2026fema} does but admits them by severity, since the corridor has no early termination. The shuffled-key, severity-only, and failure-memory arms change only what enters memory and teach through PAIN-PPO's update.

\begin{table}[!ht]
\caption{\textbf{Clean Corridor, end to end} (40 seeds). $\Delta$ against the same-seed backbone, mean $\pm$ sample SD with the median in parentheses. Speeds are per-regime medians. Feasible counts seeds within budget on the validation tapes.}
\label{tab:corridor}
\centering\footnotesize\setlength{\tabcolsep}{2pt}
\begin{tabular*}{\linewidth}{@{\extracolsep{\fill}}lccccccc@{}}
\toprule
Arm & $\Delta\CVaR_{5\%}$ & $\Delta$Mean & FLAT & L & U & H & Feasible\\
\midrule
Backbone (reference) & 0 & 0 & 0.936 & 0.935 & 0.936 & 0.934 & ---\\
Backbone + snapshot selection & $+3.8\pm11.2$ ($+0.4$) & $+0.04\pm0.29$ & 0.934 & 0.727 & 0.931 & 0.927 & 36/40\\
Shuffled keys & $+5.2\pm11.4$ ($+1.2$) & $-0.08\pm0.23$ & 0.924 & 0.682 & 0.918 & 0.917 & 28/40\\
Severity only & $+7.9\pm11.6$ ($+5.3$) & $-0.06\pm0.25$ & 0.930 & 0.697 & 0.876 & 0.886 & 29/40\\
Failure memory & $+7.7\pm11.7$ ($+5.9$) & $-0.05\pm0.27$ & 0.930 & 0.678 & 0.872 & 0.888 & 29/40\\
CVaR-PPO & $+18.3\pm22.6$ ($+8.9$) & $-1.02\pm1.78$ & 0.882 & 0.435 & 0.935 & 0.935 & 19/40\\
Supervised regression & $+35.2\pm25.9$ ($+42.4$) & $-1.28\pm2.07$ & 0.932 & 0.062 & 0.163 & 0.093 & 13/40\\
\textbf{PAIN-PPO} & $\mathbf{+41.1\pm24.3}$ ($\mathbf{+47.4}$) & $\mathbf{+1.20\pm1.02}$ & 0.936 & 0.371 & 0.933 & 0.893 & \textbf{39/40}\\
\bottomrule
\end{tabular*}
\end{table}

Paired sign tests of PAIN-PPO against every arm on $\Delta\CVaR_{5\%}$ all give $p\le1.4\times10^{-6}$ (wins 40, 40, 38, 40, 40, 38, and 35 of 40, in table order). The two strongest of these fail in different ways. Supervised regression on the same evidence reaches $+42.4$, but it extends ``slow down'' to U and H (speeds $0.163$ and $0.093$) and is feasible on 13 seeds. CVaR-PPO leaves U and H alone but loses speed in FLAT ($0.882$) and is feasible on 19. Within the seed, PAIN-PPO leads them by a median of $+8.0$ $[+4.4,+10.5]$ and $+7.5$ $[+4.9,+14.4]$.

\begin{figure}[h]
    \centering
    \includegraphics[width=\linewidth]{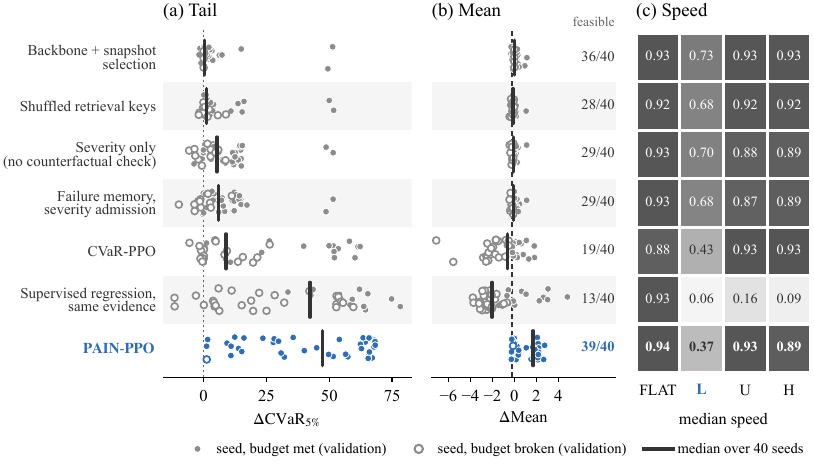}
    \caption{\textbf{Clean Corridor, every arm of Table~\ref{tab:corridor}, per seed} (seeds 200--239). (a) $\Delta\CVaR_{5\%}$ and (b) $\Delta$Mean on the evaluation tapes against the same-seed backbone. Bars are medians. Filled dots met the budget on the validation tapes (the Feasible column). The dashed budget line uses the evaluation tapes, so a filled dot can fall left of it. (c) Median speed per regime (FLAT is NORMAL in Figure~\ref{fig:corridor-env}).}
    \label{fig:corridor-compare}
\end{figure}

PAIN-PPO keeps backbone speed in FLAT and U. Figure~\ref{fig:corridor-compare} shows the comparison seed by seed, and the spread of PAIN-PPO follows the backbone. Its 19 seeds with a gain above 50 all lie among the 21 seeds on which the backbone runs fast in L ($\geq0.93$; median gain $+65.5$ on these 21). On the other 19 seeds the backbone has already slowed down, which leaves less to gain (median $+15.2$). PAIN-PPO and the three admission controls (shuffled keys, severity only, failure memory) hold states without a lesson near the same-update policy of a shadow backbone (weight 2). This anchor does not act in the supervised regression or in CVaR-PPO. Three further runs on the same 40 seeds isolate the anchor. Without it, PAIN-PPO keeps its tail gain (median $+47.3$), but its mean gain falls to $-0.44$ and 22 seeds are feasible. Failure memory trained with its own loss and the same anchor reaches $+12.2$ (mean $-0.10$, 31 feasible). Supervised regression that teaches only the 16\% of states with the largest fitted corrections, so that the same anchor acts on the other states, reaches $+2.6$ (mean $-0.07$, 33 feasible).

\subsubsection{Exogenous share and verifier noise}

\begin{figure}[h]
    \centering
    \includegraphics[width=0.8\linewidth]{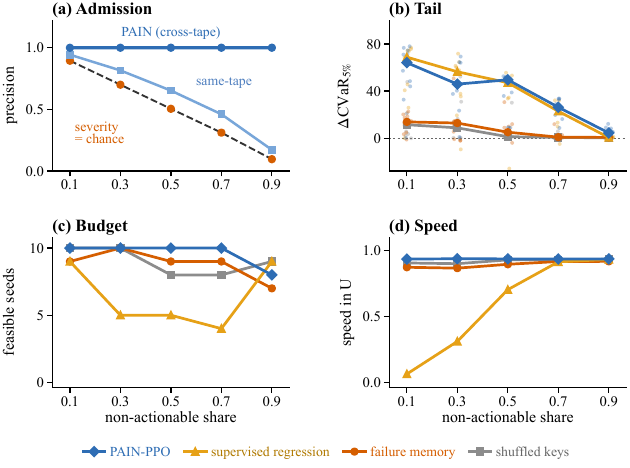}
    \caption{\textbf{Clean Corridor, varying the exogenous share} (total disaster rate $0.45$, 10 seeds per point). (a) Admission precision against the class labels at the support floor $n_{\min}=2$, with a fixed reference policy on 20{,}000 tapes per point. Severity admission lies on the dashed chance line. (b) Median $\Delta\CVaR_{5\%}$ against the same-seed backbone, one dot per seed. (c) Seeds within the mean budget. (d) Median speed in the zero-leverage regime U.}
    \label{fig:exo-sweep}
\end{figure}

Figure~\ref{fig:exo-sweep} varies the mix of the three classes while the total disaster rate stays at $0.45$, following a pre-registered sweep (60 updates). As the exogenous and hindsight share rises from $0.1$ to $0.9$, severity admission stays at chance. Cross-tape admission keeps a precision of at least $0.999$, with a recall just under one half at every point. End to end, PAIN-PPO keeps backbone speed in U at every point. It keeps all 10 seeds within budget up to a share of $0.7$. Supervised regression on the same evidence slows down in U at shares up to $0.5$ and breaks the budget on up to six seeds of ten. PAIN-PPO is ahead of failure memory on 10 of 10 seeds at every point. The gaps narrow at high exogenous share because the avoidable part itself shrinks from $0.405$ to $0.045$ of episodes.

The corridor verifier is exact. To test an inexact one (Figure~\ref{fig:stress}a), we add Gaussian noise of standard deviation $\sigma$ to every counterfactual estimate before admission. The unit of $\sigma$ is one step of free progress, $\epsilon_v\,\delta_{\mathrm{probe}}=0.2$, where $\epsilon_v$ is the per-step progress reward per unit of speed and $\delta_{\mathrm{probe}}$ the probe size. The nominal net gain of one probe in L is
\[
K_L\,\delta_{\mathrm{probe}}/20-\epsilon_v\,\delta_{\mathrm{probe}}=1.0,
\]
so the noise is about the size of the signal at $\sigma=5$ (under the reference policy $v=0.5$, the median gain of one slow-down probe on tail L tapes is $1.19$). We run 20 seeds under the loose budget and report medians of $\Delta\CVaR_{5\%}$ against the same-seed backbone. At each level the rule of Appendix~\ref{app:canonical-crossarena} sets $\rho_{\chP}$ on calibration seeds at that level (first row). At $\sigma=35$ and $60$ no candidate reaches 18 feasible calibration seeds, and the rule falls back to the most feasible candidate with the largest median. The ablation row uses the same $\rho_{\chP}$ as the full method at each level. The last row keeps the noise-free value at every level.
\begin{center}
\footnotesize
\setlength{\tabcolsep}{2pt}
\begin{tabular*}{\linewidth}{@{\extracolsep{\fill}}lcccccccccc@{}}
\toprule
$\sigma$ & 0 & 0.5 & 1.5 & 3 & 5 & 8 & 12 & 20 & 35 & 60\\
\midrule
$\rho_{\chP}$ by the rule & 0.25 & 1 & 1 & 1 & 1 & 0.5 & 0.5 & 0.1 & 0.5 & 1\\
PAIN-PPO & $+59.4$ & $+63.2$ & $+61.3$ & $+58.1$ & $+51.3$ & $+28.1$ & $+19.8$ & $+2.6$ & $+5.9$ & $+6.1$\\
\quad feasible seeds & 19 & 20 & 20 & 20 & 20 & 19 & 18 & 16 & 16 & 14\\
\quad no tail condition & $+60.0$ & $+31.3$ & $+15.4$ & $+6.9$ & $+3.4$ & $+2.5$ & $+1.3$ & $+1.2$ & $+1.3$ & $+1.8$\\
\quad $\rho_{\chP}=0.25$ at every level & $+59.4$ & $+56.2$ & $+50.4$ & $+34.6$ & $+24.0$ & $+15.3$ & $+10.6$ & $+6.3$ & $+2.8$ & $+2.3$\\
\bottomrule
\end{tabular*}
\end{center}
With noise, the arm without the tail condition keeps $+31.3$ and $+15.4$ at $\sigma=0.5$ and $1.5$ and at most $+6.9$ from $\sigma=3$ on. The full method keeps at least $86\%$ of its noise-free gain up to $\sigma=5$. It is ahead of the arm without the tail condition on 15 to 20 of the 20 seeds at every noisy level, with sign-test $p\le0.003$ up to $\sigma=20$ and $p=0.012$ and $0.041$ at $\sigma=35$ and $60$. The tail condition thus buys robustness to verifier error that varies from one realization to the next, not precision. The error of a learned model repeats across realizations of the same state. That is a different regime, treated in Appendix~\ref{app:sepsis-learned-verifier}.

Calibrating $\rho_{\chP}$ at the noise level matters. With the noise-free value $0.25$ kept throughout, the gain at $\sigma=5$ is $+24.0$ against $+51.3$, behind on 20 of 20 seeds, and the calibrated value is ahead on 19 or 20 of 20 seeds at every level from $0.5$ to $12$.

\subsubsection{\texorpdfstring{Sensitivity of admission to the gate parameters and the verifier tolerance}{Sensitivity of admission to the gate parameters and the verifier tolerance}}
\label{app:corridor-gate-sweep}

\begingroup
\leavevmode
The gates of rule (iii) have three parameters. They are the support floor $n_{\min}$, the direction-agreement threshold ($0.7$), and the verifier tolerance, which is the gain a probe must show to count as verified ($1.5$ units of free progress, $0.3$). The final implementation uses $n_{\min}=2$, and the threshold and tolerance sweeps hold it at $3$. We vary these parameters, the probe amplitude, the choice of probed steps, and the verifier noise $\sigma$. Admission is scored against the class labels as in the first table of this appendix, with the fixed reference policy $v=c=0.5$, 20{,}000 tapes in one harvest, and the training batch scale of 60 harvests of 256 tapes. No policy is trained, so these numbers describe the gates alone. Precision is the share of admitted events from L tapes. Recall is the number of admitted L events over the L events of the exact single-tape verified pool (rule (ii): 12{,}600 at 20{,}000 tapes, 9{,}491 at batch scale), so it can exceed one under noise.

With an exact verifier the gates are insensitive to their settings. Over $n_{\min}\in\{1,\dots,6\}$ and thresholds from $0.5$ to $1.0$, precision on 20{,}000 tapes stays between $0.999$ and $1.000$ with recall $1.000$. A probe amplitude of $0.1$ or $0.3$ instead of $0.2$, and probing only the one or three steps of each tail episode with the largest verified gain, leave it at $1.000$. At batch scale each key holds only a few tapes, and a hindsight key passes the agreement gate when its few tapes happen to share a sign. Precision therefore rises with $n_{\min}$ ($0.907$, $0.934$, $0.965$, $0.987$, $0.994$, and $0.998$ for $n_{\min}=1$ to $6$), while recall falls ($1.000$, $0.987$, $0.974$, $0.956$, $0.915$, and $0.860$). The $0.934$ of the first table is the $n_{\min}=2$ point. The agreement threshold costs no recall at either scale, since every L key is unanimous. At batch scale it moves precision from $0.932$ at $0.5$ to $0.969$ at $0.8$ and above.

Under verifier noise $n_{\min}$ stops being the relevant knob. At $\sigma=0.5$, $1$, $1.5$, and $2$, precision on 20{,}000 tapes falls to $0.896$, $0.808$, $0.788$, and $0.879$, the same at every $n_{\min}$ from $1$ to $6$ (within $0.004$ at any tolerance). The false admissions are almost all ``speed up'' corrections on U tapes and on the post-shock steps of H tapes (3{,}136 of the 3{,}436 admitted U and H events at $\sigma=1.5$). Their true gain, $+0.199$, is positive but below the tolerance of $0.3$. The noise lifts it over the tolerance on the same side on every tape. Agreement across realizations tests whether the direction reproduces, not whether the magnitude clears the floor, so it cannot reject them. By the sign of the true expected gain, $0.958$ of the admitted events are correct. From $\sigma=3$ on, the noise randomizes the sign on those tapes, and precision returns to $1.000$ with recall between $0.50$ and $0.73$. At $\sigma=1.5$, an agreement threshold of $0.9$ gives precision $0.972$ at recall $0.766$. Without the tail condition, precision at $\sigma=1.5$ is $0.157$, because NORMAL tapes then enter in thousands.

The knob that works at large sample sizes is the tolerance. At $\sigma=1.5$, raising it from one noise SD (the default) to $2.7$ and $4$ gives precision $0.980$ and $1.000$ at recall $0.718$ and $0.530$. At $\sigma=0.5$ to $2$, tolerances of $2.7$ to $4$ noise SDs give $0.980$ to $0.995$. At $\sigma=5$ the direction gate already removes the U tapes, and a larger tolerance only costs recall. The tolerance can be set without labels. Probing the same action twice on the same tape, with fresh noise each time, estimates the noise SD from the spread of the two readings (256 pairs per harvest). The rule ``progress floor plus two estimated SDs'' then gives precision $0.994$ to $1.000$ at $\sigma=0.5$ to $2$ on 20{,}000 tapes, at recall $0.54$ to $0.87$. It passes the pre-registered criterion of precision at least $0.95$ with recall at least $0.5$ on each of twenty other calibration seeds. The rule sees only the error that differs between two readings of the same probe. A verifier whose error repeats on the same state looks noise-free to it, which is the regime of Appendix~\ref{app:sepsis-learned-verifier}. The table collects the settings at $\sigma=1.5$. The threshold and tolerance rows keep $n_{\min}=3$, which matters only at batch scale.
\begin{center}
\footnotesize
\setlength{\tabcolsep}{4pt}
\begin{tabular*}{\linewidth}{@{\extracolsep{\fill}}lcccc@{}}
\toprule
 & \multicolumn{2}{c}{20{,}000 tapes} & \multicolumn{2}{c}{batch scale}\\
\cmidrule(lr){2-3}\cmidrule(lr){4-5}
Setting & Precision & Recall & Precision & Recall\\
\midrule
Exact verifier, gates of the paper ($n_{\min}=2$, threshold $0.7$) & 1.000 & 1.000 & 0.934 & 0.987\\
\quad $n_{\min}=1$ & 0.999 & 1.000 & 0.907 & 1.000\\
\quad $n_{\min}=3$ & 1.000 & 1.000 & 0.965 & 0.974\\
\quad $n_{\min}=6$ & 1.000 & 1.000 & 0.998 & 0.860\\
$\sigma=1.5$, gates of the paper & 0.788 & 1.013 & 0.801 & 1.041\\
\quad $n_{\min}=6$ & 0.788 & 1.013 & 0.998 & 0.924\\
\quad threshold $0.9$ & 0.972 & 0.766 & 0.872 & 0.853\\
\quad tolerance $2.7\times$ noise SD & 0.980 & 0.718 & 0.962 & 0.686\\
\quad tolerance $4\times$ noise SD & 1.000 & 0.530 & 0.971 & 0.475\\
\quad tolerance self-calibrated from repeated probes & 0.997 & 0.634 & 0.968 & 0.603\\
\bottomrule
\end{tabular*}
\end{center}
At batch scale the ranking reverses. There $n_{\min}$ is the effective knob, since a U or H key rarely collects six tapes in one batch, and the tolerance adds little to it. With exact replay the admission is insensitive to the gate parameters. Under realization-independent noise the parameter to calibrate is the tolerance, which the repeated-probe rule sets from the data.

\endgroup

\subsubsection{Selection with the number of entries fixed}
\label{app:screening}

A stricter admission rule can help in two ways, by choosing more reliable corrections or by intervening on fewer states. To separate them we hold the number of stored entries fixed in each batch. Every rule forms its candidates the same way, from the tail events of each batch with their same-tape probes, and the rules differ only in which keys they keep. PAIN keeps a key once two distinct tapes agree in direction. A random rule keeps the same number of keys drawn from the single-tape verified pool, and a strongest-evidence rule keeps the keys with the largest single verified gain. Each matched rule keeps, in each batch, as many keys as PAIN would keep on that rule's own candidate pool. Since each pool follows its own policy, the matched rules accumulate 1.01 to 1.16 times PAIN's entries over training. A keep-all rule, which is not count-matched, keeps every single-tape verified key as a reference. The matched rules draw teaching amplitudes and entry weights from PAIN's own entries in the same batch, and every rule uses PAIN's teaching and capped update. Four settings are run with 20 seeds each. They are the default corridor (E1), a binding mean budget (E2), a regime mix $(0.55, 0.15, 0.075, 0.225)$ in which most candidates do not reproduce (E3), and both changes together (E4).

Offline, under a fixed reference policy and with equal counts, PAIN's entries reproduce on held-out tapes more often than those of any matched rule in all four settings. The rates are $0.762$ against at most $0.749$ in E1, $0.867$ against $0.780$ in E2, $0.816$ against $0.674$ in E3, and $0.869$ against $0.726$ in E4. End to end at $\eta=0.5$ under the loose budget (Table~\ref{tab:screening}), PAIN is ahead of both matched rules. In E3 PAIN gains $+32.8$ against $+16.0$ for the random rule and $+17.5$ for the strongest-evidence rule. It is ahead on 16 and 18 of 20 seeds (2 and 0 behind), and its mean is significantly higher than the strongest-evidence rule's. In E1 the gaps are larger, $+27.4$ and $+6.2$ (19 and 18 of 20 seeds), and the mean is significantly higher only against the random rule. A $2\times2$ decomposition thins PAIN's keys to the random rule's coverage and densifies the random rule to PAIN's coverage. It attributes $+10.5$ $[+5.2,+15.1]$ of the E3 gap to which keys are chosen and $+0.4$ to how many, about nine tenths by the ratio of means. In E1 the two parts are $+8.5$ $[+2.4,+16.5]$ and $+13.0$ $[+3.4,+24.8]$.

\begin{table}[!ht]
\caption{\textbf{Count-matched selection in the corridor} (20 seeds, $\eta=0.5$). Medians against the same-seed backbone, and seeds within budget. Random and strongest-evidence selection keep as many entries as PAIN, and keep-all is a reference. Paired rows give the median difference, an infeasible run counting as zero, with seeds for and against PAIN.}
\label{tab:screening}
\centering\footnotesize
\setlength{\tabcolsep}{3pt}
\begin{tabular*}{\linewidth}{@{\extracolsep{\fill}}lcccccc@{}}
\toprule
 & \multicolumn{3}{c}{E1} & \multicolumn{3}{c}{E3}\\
\cmidrule(lr){2-4}\cmidrule(l){5-7}
Rule & $\Delta\CVaR_{5\%}$ & $\Delta$Mean & Feasible & $\Delta\CVaR_{5\%}$ & $\Delta$Mean & Feasible\\
\midrule
PAIN & $+48.8$ & $+1.45$ & 20 & $+32.8$ & $+0.70$ & 18\\
Random, count-matched & $+16.2$ & $+0.26$ & 18 & $+16.0$ & $+0.27$ & 18\\
Strongest evidence, count-matched & $+31.2$ & $+0.98$ & 19 & $+17.5$ & $+0.30$ & 16\\
Keep all (reference) & $+49.9$ & $+1.81$ & 17 & $+34.7$ & $+0.84$ & 18\\
\midrule
PAIN $-$ random, paired & $+27.36$ (19:1) & & & $+11.76$ (16:2) & & \\
PAIN $-$ strongest, paired & $+6.17$ (18:2) & & & $+4.96$ (18:0) & & \\
\bottomrule
\end{tabular*}
\end{table}

\subsubsection{Paired against independent verification}
\label{app:pairing}

The verifier of Section~\ref{sec:cfaccess} replays both actions on the same recorded realization. To ask whether pairing is part of the method, we replace it in the corridor by independent draws. The alternative action is evaluated on $n$ fresh realizations drawn from the same conditional law (same regime, same observed past, same tail membership), and the factual action on $n$ others. Admission, teaching, and budget are unchanged (20 seeds, 60 updates, $\eta=0.5$, loose budget). At $n=1$, which costs the same two simulator calls per candidate as pairing, the tail gain is $+1.9$ against $+32.6$, and pairing is ahead on 20 of 20 seeds. The independent estimate has about 850 times the variance of the paired one, so the direction gate demotes most candidate keys (57\% against 12\% with pairing). At $n=1024$ the independent verifier reaches $+28.0$, and pairing is still ahead by $+0.87$ $[+0.06,+2.28]$ (15 of 20, $p=0.041$). At $n=4096$ it reaches $+35.1$ and is ahead of pairing by $1.22$ $[0.96,2.31]$ (18 of 20). Pairing is therefore an efficiency device in this environment, worth three to four orders of magnitude in simulator calls, and not a requirement.
In the sepsis simulator, with the same number of verification realizations, the independent verifier gains $+0.049$ $[+0.031,+0.067]$ over the backbone (15 of 16 seeds). Under exact dynamic programming, $96\%$ of the corrections admitted with pairing raise the expected return, against $86\%$ with independent draws.

\subsection{Guarded Maze: details}
\label{app:maze}

\begin{figure}[h]
    \centering
    \includegraphics[width=\linewidth]{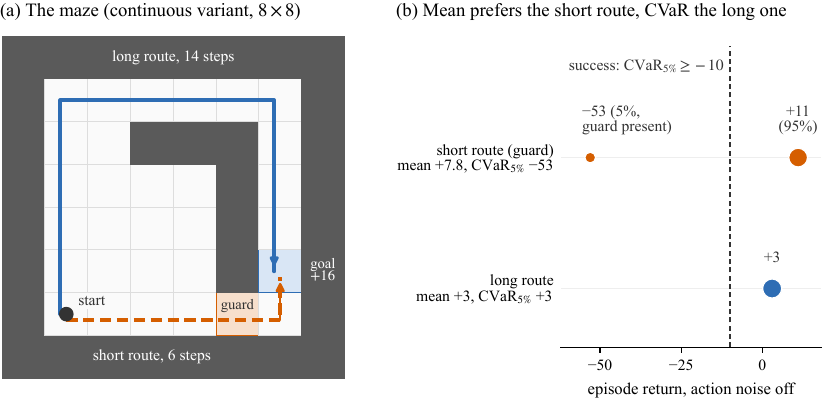}
    \caption{\textbf{The Guarded Maze as run here}, the continuous variant \texttt{guarded\_maze\_cesor} (mode 1) of the Return Capping repository. (a) The map built by the environment's code. Moves carry Gaussian noise of standard deviation $0.2$. The unobserved guard is present with probability $0.05$ and costs $64$ once. (b) Return of each route in (a) with the noise off, at $-1$ per step for the first 32 steps and $+16$ instead on the step that reaches the goal. Dashed: the pre-registered criterion.}
    \label{fig:maze-env}
\end{figure}

We run \texttt{guarded\_maze\_cesor} from the official Return Capping repository (mode 1: $8\times8$, continuous coordinates, action noise $0.2$, guard probability $0.05$, guard cost $4\times16=64$, goal $+16$, step cost $1$ for the first 32 steps). The papers of \citet{greenberg2022cesor} and \citet{mead2025returncapping} describe a guard present with probability 20\% and an exponential cost of mean 32; we use the configuration in the code. Return Capping uses \texttt{cap\_alpha}$=0.05$ and \texttt{cap\_tau}$=0.2$. PAIN-PPO runs the same capped-return PPO, takes the worst 5\% of episodes in each training batch as failure events, and teaches each verified action up to probability $\eta=0.5$ with the one-sided constraint of Appendix~\ref{app:impl}. The update is Eq.~\eqref{eq:pain-update} with $\alpha_{\chP}=1000$ and $\rho_{\chP}=1$, the value selected by the rule of Appendix~\ref{app:canonical-crossarena}. The two replays of a comparison share the recorded environment noise and the random numbers of the continuation policy, so both actions face the same future. Both arms log $\CVaR_{5\%}$ over each 10{,}000-step training batch, and there is no separate evaluation run. Figure~\ref{fig:maze-env} shows the maze and the return of each route.

Table~\ref{tab:maze-blocks} gives the counts per seed block. After two million steps PAIN-PPO meets the criterion on 36, 34, and 35 of the 40 seeds of each block against 24, 28, and 30 for Return Capping, and on 105 against 82 of all 120 seeds ($p=5.4\times10^{-4}$). The lead is larger earlier: 102 against 53 after one million steps, and 102 against 76 after 1.5 million interactions with replays counted ($p=2.0\times10^{-4}$).

\begin{figure}[h]
    \centering
    \includegraphics[width=0.62\linewidth]{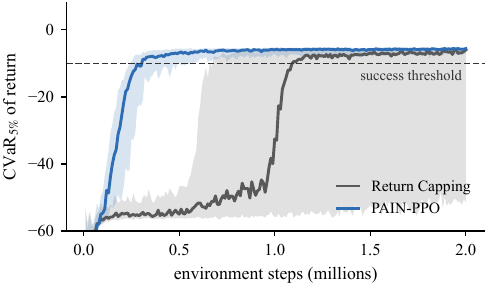}
    \caption{\textbf{Guarded Maze, training curves.} $\CVaR_{5\%}$ of each 10{,}000-step training batch, median and interquartile band over the 120 seeds per arm. Return Capping runs the official code, and PAIN-PPO runs the same code with the Pain channel. Dashed: the pre-registered success threshold. Seeds that converge reach the same plateau under both arms.}
    \label{fig:maze}
\end{figure}

PAIN-PPO's replays add a median of 962{,}503 steps per run to the two million environment steps. On the 67 seeds that converge under both arms, we count the interactions up to the first batch from which $\CVaR_{5\%}$ stays at or above $-10$. In environment steps alone PAIN-PPO gets there about as early as Return Capping (median 1.74 million against 1.70 million; earlier on 32 seeds and later on 35, sign test $p=0.81$). Figure~\ref{fig:maze} shows the training curves.

\begin{table}[!ht]
\caption{\textbf{Guarded Maze, seeds meeting the criterion}, out of 40 per block, with Fisher two-sided $p$. At 1.5 million interactions the replays of PAIN-PPO are counted. Strict requires each of the last five batches to reach $-10$.}
\label{tab:maze-blocks}
\centering\footnotesize\setlength{\tabcolsep}{2pt}
\begin{tabular*}{\linewidth}{@{\extracolsep{\fill}}lccccccccccc@{}}
\toprule
 & \multicolumn{3}{c}{1M steps} & \multicolumn{3}{c}{1.5M interactions} & \multicolumn{3}{c}{2M steps} & \multicolumn{2}{c}{Strict, 2M steps}\\
\cmidrule(lr){2-4}\cmidrule(lr){5-7}\cmidrule(lr){8-10}\cmidrule(l){11-12}
Seeds & RC & PAIN & $p$ & RC & PAIN & $p$ & RC & PAIN & $p$ & RC & PAIN\\
\midrule
100--139 & 18 & 35 & $1.1\times10^{-4}$ & 23 & 35 & $0.0052$ & 24 & 36 & $0.0038$ & 22 & 30\\
220--259 & 14 & 34 & $8.9\times10^{-6}$ & 26 & 34 & $0.069$ & 28 & 34 & $0.18$ & 26 & 30\\
260--299 & 21 & 33 & $0.0080$ & 27 & 33 & $0.20$ & 30 & 35 & $0.25$ & 24 & 31\\
All 120 & 53 & 102 & $3.6\times10^{-11}$ & 76 & 102 & $2.0\times10^{-4}$ & 82 & 105 & $5.4\times10^{-4}$ & 72 & 91\\
\bottomrule
\end{tabular*}
\end{table}

\subsubsection{Retention after a fork}
\label{app:maze-retention}

We test whether learned corrections are kept with a fork on the two blocks on which Return Capping was also forked. Each seed converged by update 100 (one million steps) continues for 100 more updates under plain PPO with the capping off, whose mean objective favors the shortcut. A seed relapses when its last five batches no longer meet the criterion. After the fork each stored correction is held at the probability it had reached at the fork, and a correction formed after the fork is taught to $0.9$, close to the long-route probability that the criterion needs at the forks of the maze. The cap stays at the training value $\rho_{\chP}=1$, selected by the rule of Appendix~\ref{app:canonical-crossarena} on a 20-seed calibration block disjoint from every reported seed (feasible candidates $0.1$, $0.25$, $0.5$, and $1$).

Table~\ref{tab:maze-retention} gives the counts. Every converged Return Capping seed relapses, and so do 62 of the 68 converged PAIN-PPO seeds once the Pain channel is switched off. Keeping the channel lowers relapse to 27 of 68 (McNemar 17:0 and 19:1 against channel off on the two blocks, $p=1.5\times10^{-5}$ and $4.0\times10^{-5}$), and the share of seeds that keep the route rises by $+0.51$ $[+0.38,+0.63]$. The median probability of the verified actions taught before the fork stays at or above $0.997$ with the channel kept and falls to $0.02$ by update 200 with it off. The post-fork level of $0.9$ was set on these two blocks, so we repeated the fork on a third block that took no part in choosing it. Of its 34 converged seeds, 30 relapse with the channel off against 14 with it kept (McNemar 17:1, $p=1.5\times10^{-4}$).

Revision of the memory matters as well. With the entries frozen at the fork, the same arbitration relapses on 50 of 68 (McNemar 27:4 against the live memory, $p=3.4\times10^{-5}$), although the frozen corrections keep a median probability above $0.99$ throughout the continuation. Over the continuation the live memory grows from a median of 26 to 74.5 stored states, as corrections formed after the fork join those held from before.

\begin{table}[!ht]
\caption{\textbf{Guarded Maze, relapse after the fork.} Seeds converged at update 100 that no longer meet the criterion at update 200, per block. The PAIN-PPO rows share the parent runs, the fork, and the continuation.}
\label{tab:maze-retention}
\centering\footnotesize
\begin{tabular*}{\linewidth}{@{\extracolsep{\fill}}lcc@{}}
\toprule
Continuation after the fork & Seeds 100--139 & Seeds 260--299\\
\midrule
Return Capping parent, plain PPO & 18/18 & 21/21\\
PAIN-PPO parent, Pain channel off & 31/35 & 31/33\\
Pain channel kept, $\rho_{\chP}=1$ & 14/35 & 13/33\\
\quad entries frozen at the fork & 26/35 & 24/33\\
\bottomrule
\end{tabular*}
\end{table}

\subsection{Sepsis simulator: details}
\label{app:sepsis}

The simulator of \citet{oberst2019counterfactual} has 720 observed states in the authors' code (1{,}440 with the diabetes indicator, which we hide from the policy), eight actions, episodes of at most 20 steps, and an outcome of $+1$ at discharge, $-1$ at death, and $0$ at truncation. The dial mixes each action's transition law toward the average over the eight actions,
\[
p_\lambda(\cdot\mid s,a)=(1-\lambda)\,p(\cdot\mid s,a)+\frac{\lambda}{8}\sum_{a'}p(\cdot\mid s,a').
\]
At $\lambda=0$ the simulator is the original, and at $\lambda=1$ no death is avoidable. The grid was set by the share of avoidable deaths, calibrated once on two dedicated seeds and frozen before any confirmatory run: $\lambda=0.25$, $0.57$, $0.81$, $0.94$, and $0.975$ give avoidable shares of $0.80$, $0.61$, $0.38$, $0.18$, and $0.11$. Mortality under the calibration policy rises from $0.41$ to $0.80$ along the grid, so we read the gain against the avoidable share and report mortality alongside. The main result pools $\lambda\in\{0.25,0.57,0.81\}$ on one segment and uses $\lambda=0.25$, the level with the most avoidable deaths, on the others. The per-level gains ($+0.0380$, $+0.0263$, $+0.0128$) fall with the avoidable share.

The backbone is 11 features $\to$ 64 $\to$ 64 (tanh) $\to$ 8, trained with Adam at learning rate $3\times10^{-3}$ on 256 episodes per update, for 400 warm-up and 1{,}600 further updates. Each run has an evidence budget of 12{,}000 proposal tapes and 100{,}000 verification tapes. Bootstrap intervals resample seed clusters; the three $\lambda$ levels of the first segment share seeds and are averaged within seed before pooling.

\subsubsection{Results and controls}

Pooled over the 96 seed clusters, PAIN minus backbone is $+0.0350$ $[+0.0264,+0.0442]$ (73 of 96 clusters positive; Wilcoxon $p=3.7\times10^{-11}$). On segment S4 (12 seeds), PAIN reaches $88\%$ of the gain of oracle targets. At $\lambda=1$ the pipeline admits no lesson in 12 of 12 seeds, the final policy is bit-identical to the backbone's, and the gain is exactly zero.

\begin{figure}[h]
    \centering
    \includegraphics[width=0.62\linewidth]{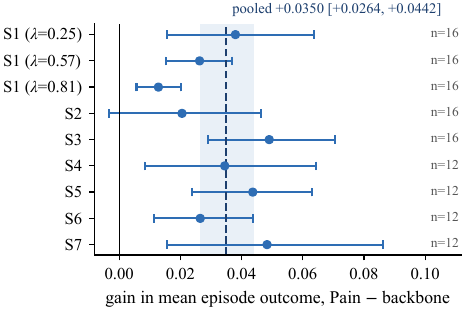}
    \caption{\textbf{Sepsis simulator, seven independent seed segments.} Gain of Pain over the same backbone per segment (95\% bootstrap CI). Segment S1 is run at three levels of $\lambda$ on the same seeds. Dashed line and band: the pooled estimate over 96 seed clusters.}
    \label{fig:sepsis}
\end{figure}

Figure~\ref{fig:sepsis} gives the gain per segment. Eight of the nine intervals exclude zero. On segments S1 to S3 at $\lambda=0.25$ (48 seeds), mortality falls from $43.0\%$ to $41.4\%$ ($-1.65$ percentage points $[-2.64,-0.73]$, Wilcoxon $p=0.0004$), and it falls on 30 of the 48 seeds.

At the same failure moments, replacing the counterfactual target by the observationally associated one gives $-0.0180$ $[-0.0500,+0.0033]$ and $+0.0032$ $[-0.0085,+0.0173]$ over the backbone in two segments (intervals include zero), against $+0.0205$ and $+0.0490$ for the counterfactual target, which leads by $+0.0385$ $[+0.0055,+0.0798]$ and $+0.0458$ $[+0.0288,+0.0652]$. In the first segment one of the 16 associated arms collapses in the second half of training, and without it the estimate is $-0.0044$. A severity-only memory that admits every terminal failure, run with the same update, lowers the outcome by $0.017$ $[0.007,0.027]$ over 32 seed clusters and raises mortality by $0.9$ percentage points, because it writes disease-driven deaths into memory. PAIN leads it by $+0.0402$ $[+0.0292,+0.0517]$ (29 of 32 clusters).

Retention is tested by a fork on 24 seeds. Every arm first forms its corrections on low-oxygen admissions (family A) and learns them jointly for 400 updates, until the verified action has median probability $0.98$ at the stored states. The saved policy is then trained on normal-oxygen admissions (family B) for 1{,}600 updates, with the stored states' samples kept in the PPO batch at a share $f\in\{1,0.1,0.02,0\}$ of their natural frequency.

Without memory the probability drifts to $0.78$, $0.80$, $0.75$, and $0.80$ at the four shares, and the stored action stops being the most likely one at 19\% to 23\% of the stored states.

The channel's one-sided retention ($\rho_{\chP}=0.05$) keeps the probability at $0.999$ at every share, $+0.24$ to $+0.29$ above the no-memory arm, with intervals that exclude zero. Its family-B return stays within $0.014$ of the no-memory arm's at every share. Replaying the same corrections with a log-likelihood loss pushes the probability to $1.000$ but lowers the family-B return by $0.017$ $[0.003,0.034]$ and the family-A return by $0.019$ $[0.003,0.037]$ against no memory at $f=1$. A two-sided anchor at the same target holds the probability at $0.982$, $0.03$ below the one-sided constraint, with an indistinguishable family-B return ($+0.0006$ $[-0.0037,+0.0046]$ for the constraint minus the anchor at $f=1$). PAIN differs from replay in holding each stored choice at the level already learned instead of pushing it to saturation. Figure~\ref{fig:stress}b shows the $f=1$ end points.

Two standard continual-learning constraints were run on the same fork, with the same seeds, saved policies, 1{,}600 updates, optimizer, and evaluation; only the gradient modification changes (Table~\ref{tab:sepsis-ewc-agem}). EWC \citep{kirkpatrick2017ewc} adds $\lambda_{\mathrm{EWC}}\,F\odot(\theta-\theta_{\mathrm{fork}})$ to the gradient, with $F$ the diagonal Fisher of the fork policy on family-A transitions. Its strength was chosen on six development seeds by two rules: $\lambda_{\mathrm{EWC}}=400$ is the smallest that holds the stored states within $0.01$ of their fork level at every share, and $\lambda_{\mathrm{EWC}}=0.4$ gives the best return. A-GEM \citep{chaudhry2019efficient} keeps 2{,}048 family-A state--action samples of the fork policy, takes the gradient of their negative log-likelihood as its reference, and projects the PPO gradient whenever the two conflict. With $\lambda_{\mathrm{EWC}}=0$ or the projection off, each run reproduces the no-memory arm value for value.

EWC at $\lambda_{\mathrm{EWC}}=400$ holds the verified action at $0.963$ to $0.972$, and no stored state loses its most likely action, but it does so by holding the whole policy. Its family-B return ends $-0.020$ $[-0.053,+0.003]$ and $-0.022$ $[-0.056,+0.002]$ against no memory at $f=1$ and $f=0.1$, and at $f=1$ it is $0.024$ $[0.001,0.057]$ below the one-sided constraint's. At $\lambda_{\mathrm{EWC}}=0.4$ the policy moves as it does without memory ($0.823$ to $0.838$). A-GEM keeps part of the corrections ($0.927$ to $0.958$). On 11 to 14 of the 24 seeds it ends more than $0.01$ below the fork level, and up to 5\% of the stored states lose their most likely action. Its family-B return is $-0.019$ to $-0.005$ against no memory, with every interval including zero. PAIN's one-sided retention is above EWC in probability by $+0.050$ to $+0.065$ and above A-GEM by $+0.081$ to $+0.105$, with every interval excluding zero. The difference is what is protected. EWC and A-GEM constrain the whole family-A policy, and the stored states are 7\% of A-GEM's memory. PAIN constrains only the stored states, and only while one of them is below its fork level, so family-B training is left alone. On the development grid no $\lambda_{\mathrm{EWC}}$ held the corrections without the return cost.

\begin{table}[!ht]
\caption{\textbf{EWC and A-GEM on the sepsis retention fork} (24 seeds). Median verified-action probability at the stored states after training on family B, and family-B return minus the no-memory arm's. Each cell is the range over the four shares $f$.}
\label{tab:sepsis-ewc-agem}
\centering\footnotesize\setlength{\tabcolsep}{4pt}
\begin{tabular*}{\linewidth}{@{\extracolsep{\fill}}lcc@{}}
\toprule
Arm & Verified-action probability & Family-B return minus no memory\\
\midrule
No memory & $0.754$ to $0.802$ & ---\\
EWC, $\lambda_{\mathrm{EWC}}=400$ & $0.963$ to $0.972$ & $-0.022$ to $+0.005$\\
EWC, $\lambda_{\mathrm{EWC}}=0.4$ & $0.823$ to $0.838$ & $-0.005$ to $+0.011$\\
A-GEM & $0.927$ to $0.958$ & $-0.019$ to $-0.005$\\
Replay to saturation & $1.000$ & $-0.017$ to $+0.010$\\
PAIN, one-sided retention ($\rho_{\chP}=0.05$) & $0.999$ & $-0.013$ to $+0.009$\\
\bottomrule
\end{tabular*}
\end{table}

An earlier experiment trains on family A, then on family B, and evaluates on A. At the shift the stored corrections were not yet learned (median verified-action probability $0.13$), so it compares what each memory teaches across the shift, not what it retains. Across the shift the channel leads the backbone by $+0.0445$ $[+0.0237,+0.0655]$ (20 of 24 seeds). On a block of 12 seeds, counterfactual replay leads experience rehearsal of the same storage size by $+0.0254$ $[+0.0005,+0.0474]$ (10 of 12) and rehearsal of all entries by $+0.0351$ $[+0.0095,+0.0583]$ (11 of 12). Rehearsal preserves the old behavior (agreement with the stored actions $0.920$ at the shift and $0.960$ at the end on one probe seed), but the old behavior is not worth preserving. With keys, axes, counts, and pipeline fixed and only the target content swapped, replay leads by $+0.0247$ (11 of 12 seeds). The swapped anchor keeps its own targets (median agreement $0.896$ against $0.682$ for the backbone) yet leads the backbone by only $+0.015$ $[-0.012,+0.047]$.

Two other backbones were run on 12 seeds each. A 136{,}969-parameter ReLU backbone gives $+0.0398$ $[+0.0190,+0.0612]$, and a 144-dimensional one-hot policy, which shares no state features and trains three times as long, gives $+0.0458$ $[+0.0233,+0.0676]$. The cap $\rho_{\chP}=0.05$ is set by the rule of Appendix~\ref{app:canonical-crossarena}, whose calibration ladder is the sensitivity analysis for this setting; $\eta=0.5$ is fixed in every arena.

\subsubsection{\texorpdfstring{A fitted model as the verifier}{A fitted model as the verifier}}
\label{app:sepsis-learned-verifier}
\begingroup
\leavevmode
The verifier of Section~\ref{sec:cfaccess} replays the recorded realization exactly. Here we replace it by a transition model fitted to logged episodes, with the exogenous noise inferred from the factual observation; training and final evaluation still run in the true simulator. With logs that cover the counterfactual actions, a model fitted to 100{,}000 episodes under uniformly random treatments admits corrections with precision $0.882$, and one fitted to episodes with paired random deviations from the policy's action reaches $0.852$, against $0.946$ for exact replay.

Under the final update ($\rho_{\chP}=0.05$, 16 seeds), training with the two covered models gains $+0.0415$ $[+0.0207,+0.0632]$ and $+0.0451$ $[+0.0229,+0.0689]$ over the same-seed backbone, against $+0.0449$ $[+0.0250,+0.0671]$ with exact replay. The same-seed differences from exact replay, $-0.0035$ $[-0.0137,+0.0103]$ and $+0.0002$ $[-0.0121,+0.0147]$, are within what 16 seeds can resolve. A model's error repeats on every replay of the same state, so the cross-realization gates rely on the model's training data covering the counterfactual actions.

\subsubsection{Admitted corrections against the exact conditional gain}
\label{app:sepsis-independent-q}

The admission test compares two actions on the same recorded realization. We check whether an admitted correction also raises the conditional expected return, which depends on no realization. The simulator is tabular, so this gain $D$ is computed exactly by dynamic programming. $D$ is the expected return when the policy's sampled action at the first visit of the stored state is overridden on the authorized axes, minus the expected return without the override, with the same policy continuing and the expectation over the hidden indicator, the visit, and all later noise. The memory is formed before any teaching step, so this checks admission and not the update rule. The corrections checked are the 287 stored at the fork of the retention experiment above.

Of the 287, 260 have $D>0$ ($0.906$ $[0.861,0.942]$). Per tested direction, the rule admits a direction with $D\le0$ with probability $0.005$ (30 of 5{,}783). The stored paired gain ranks the corrections correctly (Spearman $0.68$ with $D$, positive within seed in 20 of the 21 seeds holding at least five corrections).

Same-realization evidence alone is no guide. Of the 248{,}004 single-tape corrections that saved the patient on one recorded death, $0.114$ $[0.097,0.132]$ have $D>0$. Of the 5{,}206 candidates tested across tapes and not admitted, $0.070$ $[0.058,0.082]$ have $D>0$ in the direction the deaths pointed to.

Precision depends on the amount of verification evidence (Table~\ref{tab:sepsis-nmax}). Lowering the per-candidate cap from 1{,}500 verification episodes to 40 moves the share of admitted corrections with $D>0$ from $0.906$ to $0.507$. The probability that a wrong direction passes stays between $0.005$ and $0.012$. What falls is the power to pass a true direction, from $0.53$ to $0.15$, so wrong admissions become a larger part of a smaller set. In the main runs 173 of the 287 stored corrections reached the 1{,}500 cap.

\endgroup

\begin{table}[!ht]
\caption{\textbf{Admission against the exact conditional gain as the evidence cap falls} (24 seeds). $D>0$: share of admitted corrections with a positive exact gain. Wrong and true passes: share of directions with $D\le0$ and with $D>0.01$ that pass. Last column: stored gain minus $D$.}
\label{tab:sepsis-nmax}
\centering\footnotesize\setlength{\tabcolsep}{3pt}
\begin{tabular*}{\linewidth}{@{\extracolsep{\fill}}lcccccc@{}}
\toprule
Cap & Admitted & $D>0$ & $D<-0.005$ & Wrong passes & True passes & Gain $-$ $D$\\
\midrule
1{,}500 (as run) & 287 & $0.906$ $[0.861,0.942]$ & 12 & $0.005$ & $0.53$ & $+0.013$\\
300 & 202 & $0.842$ $[0.758,0.907]$ & 23 & $0.006$ & $0.38$ & $+0.033$\\
100 & 152 & $0.697$ $[0.603,0.778]$ & 43 & $0.008$ & $0.23$ & $+0.081$\\
40 & 134 & $0.507$ $[0.427,0.600]$ & 58 & $0.012$ & $0.15$ & $+0.165$\\
\bottomrule
\end{tabular*}
\end{table}

\subsubsection{What bounds the gain}

Three follow-ups, on the evidence budget, the policy class, and the observation, locate the gain's ceiling (Table~\ref{tab:sepsis-followup}).

Quadrupling the verification replays per candidate (1{,}500 to 6{,}000), the proposal tapes (12{,}000 to 48{,}000), and the verification pool (100{,}000 to 400{,}000) raises the median number of admitted lessons from 16 to 24.5 per run and leaves the gain unchanged on the same seeds, so the evidence budget is not what bounds the gain. The gain is also not bought with interaction. With the PPO backbone trained further until it has used as many episodes as PAIN-PPO, replays included, PAIN-PPO still leads by $+0.034$ $[+0.015,+0.055]$ on the same 16 seeds (12 positive), and the extra training raises the backbone's own return by only $+0.011$.

The policy observes the simulator's 144-state projection, which drops glucose, one of the four vitals that decide death and discharge. A greedy key-wise search over deterministic 144-key policies, started from each seed's backbone and scored on held-out tapes, reaches $-0.120$ to $-0.147$ on eight seeds. PAIN-PPO's policies on the same seeds land within $0.05$ of that search ($-0.016$ on average). The gain correlates $-0.85$ with the backbone's level, which ranges from $-0.118$ to $-0.257$, so PAIN-PPO brings every seed close to the level the search reaches.

With the full 720-state observation (glucose visible, diabetes still latent), the backbone itself rises to $-0.032$, and PAIN's additional gain is smaller, $+0.0166$ $[+0.0059,+0.0283]$ against $+0.0246$ under the projection on the same seeds (with 200{,}000 verification tapes instead of 100{,}000). The main result keeps the upstream projection as its protocol.

\begin{table}[!ht]
\caption{\textbf{Sepsis follow-ups} (16 seeds per row; seeds 40000+ for the evidence budget and 41000+ for the observation). Mean and 95\% bootstrap interval over seeds.}
\label{tab:sepsis-followup}
\centering\footnotesize\setlength{\tabcolsep}{4pt}
\begin{tabular*}{\linewidth}{@{\extracolsep{\fill}}llcc@{}}
\toprule
Experiment & Pain arm & Gain over backbone & Positive seeds\\
\midrule
Evidence budget & standard budget & $+0.0449$ $[+0.0250,+0.0671]$ & 13/16\\
 & $4\times$ verification and proposals & $+0.0417$ $[+0.0178,+0.0663]$ & 13/16\\
Observation & 144-state projection & $+0.0246$ $[-0.0004,+0.0457]$ & 14/16\\
 & full 720-state observation & $+0.0166$ $[+0.0059,+0.0283]$ & 13/16\\
\bottomrule
\end{tabular*}
\end{table}

\subsection{A-share execution: details}
\label{app:exec}

The reported system has three layers. (i) Admission. Gradient-boosted trees over 33 pre-open features score each stock-day. A stock-day with score $>0$ is handed to the policy, and the others are executed by POV from step 0. Labels come from replaying a fixed menu of four plans on the same tape in the training months. The trees predict each plan's gain over POV and the probability that the stock-day falls in POV's worst 5\%. The score is the largest, over the four plans, of that probability times the plan's predicted gain on such days plus a quarter of its predicted average gain. Admission releases 54 to 71\% of stock-days. (ii) Amplitude. PAIN-PPO as in Section~\ref{sec:method}, with a Lagrangian mean budget and $b\le0.2$ for all seeds, test months, and both arms. The $b$ cap and the training length are set by rules evaluated on the January--May training months only (Appendix~\ref{app:exec-scope}). Among the four fixed sizes in Table~\ref{tab:bcap-static}, $b=0.2$ has the largest tail gain. Larger sizes lower the mean, and $b=0.5$ also lowers the tail. (iii) Regime layer. Five cross-sectional market-context features and the first-minute market return $m_1$ enter the observation. A stock's first-minute return is the relative change of its mid-price from 09:30 to 09:31, in bp, and $m_1$ is the mean of these returns over the day's stock-days. It is known when execution starts at 09:31. A trading day whose $m_1$ falls below a threshold fixed on the training months is a predicted sharp-drop day, and every other day is ordinary. The budget constraint is applied separately to predicted sharp-drop days ($m_1<-2.8$\,bp) and ordinary days, and its multiplier is nonzero only on ordinary days.

The trading days are a subset arranged in advance by the delivery batches of the tick data (about 6\,GB and 5{,}200 stocks per day). The rule is the first eight trading days of each month. January has five, 7 July has no source data, six month-end days of March, April, and July arrived in later batches, and from August on the days are those delivered day by day. Every delivered day is used, and none was added or removed on the basis of any method's results. January to May (training) hold 5, 8, 10, 10, and 8 days, June to August (test) 8, 10, and 8, and September and October ten each.

\begin{table}[!ht]
\caption{\textbf{Fixed-$b$ diagnostic on the training months} (71{,}474 stock-days). Admitted stock-days hold $b$ from 09:31. $\Delta$Mean and $\Delta\CVaR_{5\%}$ against POV, bp.}
\label{tab:bcap-static}
\centering\footnotesize
\begin{tabular*}{\linewidth}{@{\extracolsep{\fill}}lcccc@{}}
\toprule
$b$ & $0.1$ & $0.2$ & $0.3$ & $0.5$\\
\midrule
$\Delta$Mean & $-0.61$ & $-4.95$ & $-12.87$ & $-35.22$\\
$\Delta\CVaR_{5\%}$ & $+15.8$ & $\mathbf{+24.3}$ & $+19.5$ & $-23.2$\\
\bottomrule
\end{tabular*}
\end{table}

Table~\ref{tab:exec} gives the 120-update comparison on the test months, with the ablations of the regime layer in its lower block. Table~\ref{tab:exec-seeds} lists every seed, and all 15 seed-months are feasible. No checkpoint or seed was selected on the test months (Appendix~\ref{app:exec-scope}).

\begin{table}[!ht]
\caption{\textbf{A-share execution, June to August} (120 updates). $\Delta\CVaR_{5\%}$ and, below it, $\Delta$Mean against POV in bp, mean $\pm$ sample SD over 5 seeds. Feasible means $\Delta\mathrm{Mean}\ge-0.2$. POV's own worst 5\% is $-375$, $-269$, and $-334$\,bp.}
\label{tab:exec}
\centering\footnotesize\setlength{\tabcolsep}{3pt}
\begin{tabular*}{\linewidth}{@{\extracolsep{\fill}}lcccc@{}}
\toprule
Arm & July & August & June & Feasible\\
\midrule
POV (reference) & $0$ ($0$) & $0$ ($0$) & $0$ ($0$) & \\
Supervised selector & $23.6$ & $8.9$ & $14.1$ & 3/3\\
 & ($0.83$) & ($1.10$) & ($2.21$) & \\[2pt]
Pain channel off (retrained) & $54.2\pm6.3$ & $18.3\pm3.3$ & $29.1\pm2.4$ & 15/15\\
 & ($4.34\pm1.98$) & ($1.13\pm1.13$) & ($3.25\pm1.31$) & \\[2pt]
\textbf{PAIN-PPO} & $\mathbf{65.0\pm4.9}$ & $\mathbf{26.3\pm4.3}$ & $\mathbf{36.0\pm2.3}$ & \textbf{15/15}\\
 & ($5.42\pm0.99$) & ($3.59\pm1.21$) & ($4.93\pm0.52$) & \\[2pt]
\midrule
\quad no $m_1$ observation & $40.8\pm7.1$ & $15.1\pm4.4$ & $27.8\pm2.5$ & 15/15\\
 & ($2.44\pm1.16$) & ($0.93\pm0.91$) & ($3.18\pm0.77$) & \\[2pt]
\quad no regime layer & $51.3\pm17.9$ & $22.0\pm7.7$ & $30.8\pm9.4$ & 15/15\\
 & ($2.25\pm1.29$) & ($2.47\pm1.71$) & ($2.91\pm1.64$) & \\[2pt]
\quad no regime layer, Pain channel off & $17.6\pm5.9$ & $6.6\pm3.8$ & $7.0\pm5.1$ & 2/15\\
 & ($-1.55\pm1.15$) & ($-1.18\pm0.64$) & ($-2.79\pm1.62$) & \\[2pt]
\bottomrule
\end{tabular*}
\end{table}

\begin{table}[!ht]
\caption{\textbf{Per-seed results at 120 updates.} $\Delta$Mean / $\Delta\CVaR_{5\%}$ against POV, bp.}
\label{tab:exec-seeds}
\centering
\footnotesize
\begin{tabular*}{\linewidth}{@{\extracolsep{\fill}}lccc@{}}
\toprule
Seed & July & August & June\\
\midrule
0 & $+5.65$ / $+59.7$ & $+3.17$ / $+23.7$ & $+4.58$ / $+32.5$\\
1 & $+4.04$ / $+64.6$ & $+3.51$ / $+26.4$ & $+4.94$ / $+37.4$\\
2 & $+6.41$ / $+71.5$ & $+5.01$ / $+31.5$ & $+5.66$ / $+38.5$\\
3 & $+6.18$ / $+68.1$ & $+4.41$ / $+29.3$ & $+5.13$ / $+36.5$\\
4 & $+4.80$ / $+61.1$ & $+1.86$ / $+20.8$ & $+4.33$ / $+35.2$\\
\bottomrule
\end{tabular*}
\end{table}

\begin{figure}[h]
    \centering
    \includegraphics[width=0.8\linewidth]{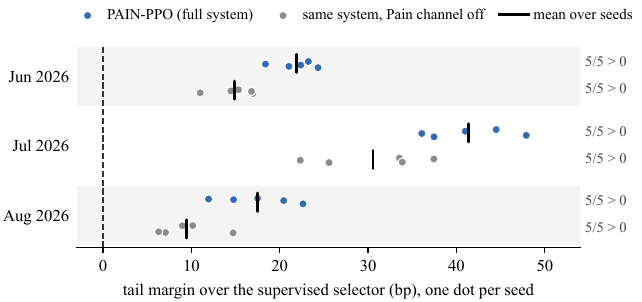}
    \caption{\textbf{Tail margin over the supervised selector, per seed-month} (120 updates). Each dot is one seed's $\Delta\CVaR_{5\%}$ minus the selector's in the same month, for PAIN-PPO (blue) and the Pain-off retrain (gray). Bars are means over seeds. Trading-day intervals are in Table~\ref{tab:exec-paired}.}
    \label{fig:exec-profile}
\end{figure}

\subsubsection{Sharp-drop days and trading-day intervals}

The table below splits the result of seed 0 at 120 updates into predicted sharp-drop days and ordinary days. The $m_1$ threshold is fixed on the training months. The load ratio divides the mean $p$ and $b$ on released stock-days of sharp-drop days by that of ordinary days, and the acting share is the share of released stock-days on which the policy departs from POV (sharp-drop / ordinary).
\begin{center}
\footnotesize
\setlength{\tabcolsep}{3pt}
\begin{tabular*}{\linewidth}{@{\extracolsep{\fill}}lccccc@{}}
\toprule
Month & Tail, drop days & Mean, drop days & Mean, ordinary & Load ratio ($p$, $b$) & Acting share\\
\midrule
July & $+83.6$ & $+12.17$ & $-0.95$ & $7.4\times$, $6.7\times$ & 89\% / 29\%\\
August & $+37.1$ & $+10.13$ & $-0.98$ & $2.0\times$, $2.0\times$ & 99\% / 68\%\\
June & $+56.6$ & $+10.78$ & $-1.64$ & $1.2\times$, $1.2\times$ & 88\% / 82\%\\
\bottomrule
\end{tabular*}
\end{center}
Across the five seeds, ordinary-day $\Delta$Mean lies between $-0.5$ and $-1.7$\,bp.

Table~\ref{tab:exec-paired} repeats the main-text comparisons at the level of trading days, the unit at which observations are independent (Appendix~\ref{app:protocol}). PAIN-PPO's tail margin over the supervised selector excludes zero in every month (Figure~\ref{fig:exec-profile} shows it per seed). The tail difference between PAIN-PPO and the Pain-off retrain also excludes zero in every month.

\begin{table}[!ht]
\caption{\textbf{Paired comparisons at the trading-day level} (five-seed mean, bp). Below each value is its 95\% trading-day cluster bootstrap interval.}
\label{tab:exec-paired}
\centering\footnotesize\setlength{\tabcolsep}{2pt}
\begin{tabular*}{\linewidth}{@{\extracolsep{\fill}}llccc@{}}
\toprule
& Comparison & July (10 days) & August (8 days) & June (8 days)\\
\midrule
$\Delta\CVaR_{5\%}$ & PAIN-PPO $-$ selector & $+41.4$ & $+17.5$ & $+21.9$\\
 & & $[+5.3,+64.8]$ & $[+4.0,+31.2]$ & $[+10.2,+34.5]$\\[2pt]
& Pain-off $-$ selector & $+30.6$ $[-7.5,+55.5]$ & $+9.4$ $[-2.8,+21.6]$ & $+14.9$ $[+1.2,+30.3]$\\
& PAIN-PPO $-$ Pain-off & $+10.8$ $[+3.3,+19.9]$ & $+8.0$ $[+5.1,+10.8]$ & $+7.0$ $[+2.9,+11.3]$\\
\midrule
$\Delta$Mean & PAIN-PPO $-$ selector & $+4.59$ & $+2.49$ & $+2.72$\\
 & & $[-1.49,+11.64]$ & $[-1.16,+8.09]$ & $[-3.02,+10.16]$\\[2pt]
& Pain-off $-$ selector & $+3.51$ $[-2.60,+10.49]$ & $+0.03$ $[-2.71,+4.08]$ & $+1.05$ $[-3.96,+7.71]$\\
& PAIN-PPO $-$ Pain-off & $+1.08$ $[-0.38,+2.87]$ & $+2.46$ $[+0.82,+4.32]$ & $+1.67$ $[-0.41,+3.57]$\\
\bottomrule
\end{tabular*}
\end{table}

All fifteen seed-month point estimates of the mean meet the budget, between $+1.9$ and $+6.4$\,bp. Mean feasibility is judged on these point estimates, as pre-registered (Appendix~\ref{app:protocol}), because stock-days on the same trading day share the market's move and a month holds only 8 to 10 independent observations. The gain is concentrated on the 5, 3, and 4 predicted sharp-drop days of July, August, and June. On ordinary days the daily $\Delta$Mean stays close to its monthly average of $-1.37$, $-0.73$, and $-1.37$\,bp, the premium of the insurance structure in Section~\ref{sec:exp-exec}.

\subsubsection{\texorpdfstring{Months delivered after the freeze}{Months delivered after the freeze}}
\label{app:exec-new-months}

\begingroup
\leavevmode
The tick data for September and October 2026, ten trading days each, arrived after the submission and after the configuration had been fixed. No checkpoint, seed, threshold, or rule was selected or adjusted on them. The five 120-update checkpoints of the reported system, the five Pain-off retrains, the supervised selector, and POV were replayed on both months as in Table~\ref{tab:exec}, with the admission table, the $m_1$ threshold, the $b$ cap, and the training length unchanged. The reading rule was written before any result was read. A month holds when at least 4 of 5 seeds are feasible and the trading-day interval of the tail difference between PAIN-PPO and the Pain-off retrain excludes zero. Both months hold (Table~\ref{tab:exec-new-months}).

The two months differ from the test months and from each other. September has 4 predicted sharp-drop days of 10, and POV's own mean against the arrival price is $-12.3$\,bp. October has 9 of 10, POV's mean is $-40.4$\,bp, and admission releases 85\% of stock-days against 52 to 71\% in the other four months. October is thus the stress case the regime layer is built for. The trading-day interval of the five-seed mean clears the budget in both months, at $+4.71$ $[+1.24,+9.94]$ and $+12.33$ $[+2.91,+21.73]$\,bp.

\begin{table}[!ht]
\caption{\textbf{September and October, delivered after the freeze} (120 updates, bp). Arms as in Table~\ref{tab:exec}. Paired comparisons as in Table~\ref{tab:exec-paired}, with the seeds whose difference is positive in parentheses.}
\label{tab:exec-new-months}
\centering\footnotesize\setlength{\tabcolsep}{3pt}
\begin{tabular*}{\linewidth}{@{\extracolsep{\fill}}llcc@{}}
\toprule
& & September & October\\
\midrule
\multicolumn{2}{@{}l}{Trading days / predicted sharp-drop days} & 10 / 4 & 10 / 9\\
\multicolumn{2}{@{}l}{Stock-days released by admission} & 52\% & 85\%\\
\multicolumn{2}{@{}l}{POV against arrival: mean / worst 5\%} & $-12.3$ / $-276.9$ & $-40.4$ / $-306.1$\\
\midrule
\multicolumn{2}{@{}l}{Supervised plan selector} & $10.5$ ($2.74$), 1/1 & $19.1$ ($9.15$), 1/1\\
\multicolumn{2}{@{}l}{Pain channel off (retrained)} & $31.1\pm2.3$ ($3.05\pm0.89$), 5/5 & $51.3\pm7.2$ ($7.33\pm3.48$), 5/5\\
\multicolumn{2}{@{}l}{\textbf{PAIN-PPO}} & $\mathbf{35.8\pm3.2}$ ($4.71\pm1.11$), \textbf{5/5} & $\mathbf{58.7\pm3.4}$ ($12.33\pm2.06$), \textbf{5/5}\\
\midrule
$\Delta\CVaR_{5\%}$ & PAIN-PPO $-$ supervised & $+25.3$ $[+3.2,+45.1]$ (5) & $+39.7$ $[+27.6,+49.2]$ (5)\\
& Pain-off $-$ supervised & $+20.6$ $[-3.9,+43.9]$ (5) & $+32.2$ $[+17.2,+45.2]$ (5)\\
& PAIN-PPO $-$ Pain-off & $+4.7$ $[+0.8,+9.4]$ (5) & $+7.4$ $[+3.7,+11.3]$ (5)\\
\midrule
$\Delta$Mean & PAIN-PPO $-$ supervised & $+1.97$ $[-0.92,+6.48]$ (5) & $+3.18$ $[-4.65,+10.12]$ (5)\\
& Pain-off $-$ supervised & $+0.31$ $[-2.78,+4.78]$ (4) & $-1.82$ $[-9.30,+5.13]$ (1)\\
& PAIN-PPO $-$ Pain-off & $+1.66$ $[+0.80,+2.59]$ (5) & $+5.00$ $[+3.60,+6.30]$ (5)\\
\bottomrule
\end{tabular*}
\end{table}

Over the five months, the tail difference between PAIN-PPO and the Pain-off retrain excludes zero in every month and is positive in 25 of 25 seed-months. All 25 seed-months of the reported system are feasible. PAIN-PPO's tail margin over the supervised selector excludes zero in every month, and its mean difference over the Pain-off retrain is resolved in August, September, and October.

Table~\ref{tab:exec-dropworst} removes the worst 1 to 3 trading days of each month, ranked by POV's daily mean against the arrival price, and recomputes the worst 5\% on the remaining stock-days. The Pain increment over the Pain-off retrain stays positive in every row and for all five seeds, at $+6.7$ to $+15.2$\,bp across the five months. In September one day (28 September) holds 45\% of POV's worst 5\% of stock-days. Removing it lowers the reported system's tail gain from $35.8$ to $18.6$\,bp and raises the Pain increment from $+4.7$ to $+7.3$.

\begin{table}[!ht]
\caption{\textbf{Pain increment after removing the worst days} (PAIN-PPO minus the Pain-off retrain in $\Delta\CVaR_{5\%}$, bp, seeds with a positive difference in parentheses). Days are removed in increasing order of POV's daily mean.}
\label{tab:exec-dropworst}
\centering\footnotesize\setlength{\tabcolsep}{4pt}
\begin{tabular*}{\linewidth}{@{\extracolsep{\fill}}lccccc@{}}
\toprule
Worst days removed & July & August & June & September & October\\
\midrule
0 & $+10.8$ (5) & $+8.0$ (5) & $+7.0$ (5) & $+4.7$ (5) & $+7.4$ (5)\\
1 & $+14.6$ (5) & $+8.1$ (5) & $+9.0$ (5) & $+7.3$ (5) & $+9.0$ (5)\\
2 & $+15.2$ (5) & $+6.7$ (5) & $+9.6$ (5) & $+7.1$ (5) & $+10.4$ (5)\\
3 & $+14.1$ (5) & $+7.2$ (5) & $+8.1$ (5) & $+7.3$ (5) & $+10.9$ (5)\\
\bottomrule
\end{tabular*}
\end{table}

Over all 46 trading days, the five-seed mean of the reported system is $+6.19$ $[+2.94,+9.75]$\,bp. Its one-sided 95\% lower bounds are $+3.37$ (stratified bootstrap), $+3.03$ (cluster-robust $t$), and $+2.95$ ($t$ with equal month weights), all above the $-0.2$\,bp budget and above zero. The Pain channel's paired mean increment over the Pain-off retrain is $+2.38$ $[+1.69,+3.11]$\,bp. The 25 predicted sharp-drop days give $+11.87$ $[+6.16,+18.00]$ and carry 103\% of the pooled mean. The 21 ordinary days give $-0.34$ $[-1.20,+0.46]$. The Pain increment is $+0.63$ $[+0.05,+1.27]$ on ordinary days and $+3.89$ $[+2.95,+4.81]$ on sharp-drop days. With a daily standard deviation $\sigma$ of $12.8$ to $13.0$\,bp, a 95\% interval of $\pm0.2$\,bp needs $(1.96\,\sigma/0.2)^2\approx16{,}000$ independent trading days, about 65 years of trading. Mean feasibility is therefore judged on the point estimates (Appendix~\ref{app:protocol}).

\endgroup

\subsubsection{Ablations and the mean--tail trade-off}

Retraining the full system with the Pain channel disabled (same recipe and five seeds) keeps 15 of 15 seed-months feasible and lowers the tail to $54.2\pm6.3$, $18.3\pm3.3$, and $29.1\pm2.4$\,bp in July, August, and June (Table~\ref{tab:exec}). The mean is lower by $1.08$ to $2.46$\,bp, most in August. Switching admission off at execution, so that the policy acts on every covered stock-day, keeps all 15 seed-months of the reported system feasible on the point estimate. Its mean falls from $+5.42$, $+3.59$, and $+4.93$\,bp to $+2.54$, $+0.10$, and $+2.66$\,bp,. The same switch puts all five August seeds of the Pain-off retrain below the budget.

The comparison at an equal interaction budget and at other training lengths is in Appendix~\ref{app:exec-length}.

Table~\ref{tab:exec-2x2} separates the two layers on the same replays by re-scoring the reported system and the Pain-off retrain with admission switched off at execution. Admission is not used in training, so the switch changes only which stock-days the policy executes. In the tail, the Pain increment is $+10.8$, $+8.0$, and $+7.0$\,bp with admission and $+11.3$, $+9.4$, and $+7.7$\,bp without it (July, August, June), positive in 15 of 15 seed-months either way. The interaction is $-0.5$, $-1.4$, and $-0.7$\,bp, smaller in magnitude than half the Pain increment in every month. Admission raises the mean by $1.0$ to $3.5$\,bp, positive in 15 of 15 seed-months in both arms. The Pain channel therefore carries the tail, and admission carries the mean budget. September and October show the same pattern. There the Pain increment is $+6.3$ $[+1.8,+12.4]$ and $+9.1$ $[+5.1,+13.2]$\,bp without admission against $+4.7$ and $+7.4$ with it, and the interaction is $-1.6$ and $-1.7$\,bp.

All four cells are feasible for every seed in June, July, and September. The cell with admission off and the Pain channel off is feasible for none of the five seeds in August and for four of five in October (the fifth at $-0.58$\,bp). The other three cells are feasible in 25 of 25 seed-months each. A size-matched random admission releases the real number of stock-days in each month, either uniformly over the month or within each day at the real daily counts (2{,}000 draws each, one mask shared by both arms and all seeds). The real admission beats every draw in all five months, in both arms, and in both tail and mean, and the Pain increment stays positive in every draw. In the three test months the uniform draws fall $24.5$, $7.2$, and $5.2$\,bp of tail below the day-matched draws, which fall a further $4.6$, $4.8$, and $5.1$\,bp below the real admission. The classifier's value thus lies both in how many stock-days it releases on each day and in which ones it releases within a day.

\begin{table}[!ht]
\caption{\textbf{Admission $\times$ Pain channel on the same replays} (five seeds, bp, 95\% intervals below each value). Pain rows: PAIN-PPO minus the Pain-off retrain, with admission on or off at execution. Admission rows: admission on minus off. Interaction: the first Pain row minus the second.}
\label{tab:exec-2x2}
\centering\footnotesize\setlength{\tabcolsep}{3pt}
\begin{tabular*}{\linewidth}{@{\extracolsep{\fill}}lccccc@{}}
\toprule
Difference & July & August & June & September & October\\
\midrule
\multicolumn{6}{@{}l}{$\Delta\CVaR_{5\%}$}\\
Pain, admission on & $+10.8$ & $+8.0$ & $+7.0$ & $+4.7$ & $+7.4$\\
 & $[+3.3,+19.9]$ & $[+5.1,+10.8]$ & $[+2.9,+11.3]$ & $[+0.8,+9.4]$ & $[+3.7,+11.3]$\\[2pt]
Pain, admission off & $+11.3$ & $+9.4$ & $+7.7$ & $+6.3$ & $+9.1$\\
 & $[+3.6,+20.5]$ & $[+5.5,+12.8]$ & $[+4.0,+11.3]$ & $[+1.8,+12.4]$ & $[+5.1,+13.2]$\\[2pt]
Interaction & $-0.5$ & $-1.4$ & $-0.7$ & $-1.6$ & $-1.7$\\
 & $[-1.1,-0.1]$ & $[-3.1,-0.1]$ & $[-1.4,+0.2]$ & $[-3.3,-0.6]$ & $[-2.7,-1.0]$\\[2pt]
\midrule
\multicolumn{6}{@{}l}{$\Delta$Mean}\\
Pain, admission on & $+1.08$ & $+2.46$ & $+1.67$ & $+1.66$ & $+5.00$\\
 & $[-0.38,+2.87]$ & $[+0.82,+4.32]$ & $[-0.41,+3.57]$ & $[+0.80,+2.59]$ & $[+3.60,+6.30]$\\[2pt]
Pain, admission off & $-0.79$ & $+1.86$ & $+1.11$ & $+1.53$ & $+5.20$\\
 & $[-4.14,+2.02]$ & $[-0.03,+4.08]$ & $[-1.43,+3.50]$ & $[+0.40,+2.65]$ & $[+3.79,+6.51]$\\[2pt]
Interaction & $+1.87$ & $+0.60$ & $+0.56$ & $+0.13$ & $-0.21$\\
 & $[+0.47,+4.10]$ & $[+0.13,+1.09]$ & $[-0.11,+1.18]$ & $[-0.30,+0.50]$ & $[-0.36,-0.04]$\\[2pt]
Admission, Pain off & $+1.01$ & $+2.89$ & $+1.70$ & $+1.15$ & $+2.53$\\
 & $[+0.32,+1.92]$ & $[+0.88,+5.88]$ & $[+0.26,+3.75]$ & $[+0.47,+2.00]$ & $[+1.54,+3.71]$\\[2pt]
Admission, Pain on & $+2.87$ & $+3.49$ & $+2.27$ & $+1.28$ & $+2.33$\\
 & $[+1.13,+5.84]$ & $[+1.37,+6.51]$ & $[+0.36,+4.53]$ & $[+0.37,+2.22]$ & $[+1.35,+3.43]$\\[2pt]
\bottomrule
\end{tabular*}
\end{table}

The last ablation retrains the reported system without the $m_1$ observation, with the same recipe, seeds, and 120 updates, and keeps the bucketed constraint (lower block of Table~\ref{tab:exec}). All 15 seed-months stay feasible. The tail falls to $40.8\pm7.1$, $15.1\pm4.4$, and $27.8\pm2.5$, below the full system for all five seeds in every month, and the trading-day intervals of the difference exclude zero in all three months. Two further retrains remove the whole regime layer and use the constraint of the base recipe instead, once with the Pain channel and once without it. Without the regime layer and without the Pain channel, 2 of 15 seed-months are feasible. Adding the Pain channel alone restores 15 of 15, and its tail increment is positive in all 15 seed-months, with trading-day intervals that exclude zero in each of the three months.

The replay assumes that the policy's own orders do not move the market beyond what the recorded book already charged. To see what market impact would change, we add a penalty to every fill of the reported policies, the Pain-off retrain, the selector's plans, and POV, and recompute the three months (Table~\ref{tab:impact}). The policies do not react to the penalty. Two forms are used, a permanent linear impact and a transient impact decaying with time constant $\tau_{\mathrm{imp}}\in\{60,300,900\}$\,s, each at $\kappa_{\mathrm{imp}}$ from $0.25$ to $10$\,bp per 1\% of window volume. At $\kappa_{\mathrm{imp}}=1$ the permanent form charges POV $5.8$\,bp, which matches the closed form for an all-active, evenly spread sale of 12\% of the window. In every model, at every $\kappa_{\mathrm{imp}}$ up to 10, and in every seed-month, the ordering PAIN-PPO, Pain-off, selector holds and all fifteen seed-months stay feasible. The permanent form favors PAIN-PPO, which fills 14\% to 31\% of its volume passively against none for POV.

The forms and scales above are assumed, so we also estimate the market impact on these data. Following the propagator model \citep{bouchaud2004fluctuations} and the regression estimator of \citet{busseti2012calibration}, we regress 30-second mid-price returns on the current and lagged market-wide signed volume within the window, with response $f(q)=\mathrm{sgn}(q)|q|^{a}$. The exponent and a 120-lag kernel of free shape are estimated jointly on the 71{,}179 windows of June to August. Impact is concave in volume, with $a=0.49$ $[0.48,0.49]$, in line with the square-root law \citep{toth2011anomalous}. A slice whose net signed volume equals 1\% of window volume moves the mid by $16.7$\,bp after 30\,s, $11.9$\,bp after 5\,min, and $6.2$\,bp after one hour. Our own active sale enters the penalty as a shift of the slice's net market flow, scaled by a per-stock strength. Under this estimate the ordering PAIN-PPO, Pain-off, selector holds in every seed-month, all fifteen seed-months stay feasible, and the smallest seed-month tail margin of PAIN-PPO over Pain-off is $3.7$\,bp. Doubling the impact strength changes none of these (last two rows of Table~\ref{tab:impact}). In the units of Table~\ref{tab:impact}, the estimate equals a permanent coefficient with a per-stock median of $11.9$\,bp (10th percentile $7.0$, 90th percentile $22.8$), above the assumed range. We also recomputed the 16{,}051 paired verifications behind the admitted corrections under the estimated impact of each event day. Of the admitted corrections, $92.2\%$ keep a majority of positive supporting evidence, and $87.4\%$ at doubled strength. The events fall in January to May, and the impact is estimated on June to August. For reference, the permanent-impact coefficient estimated from institutional parent orders \citep{almgren2005direct}, converted with the daily volatility and window-volume share of our data, is about $1.1$\,bp ($0.9$ to $1.6$), inside the assumed range. The impact we estimate from anonymous market-wide order flow is about eleven times larger and includes the information carried by trades. The ordering of the three systems holds under both.

\begin{table}[!ht]
\caption{\textbf{A-share execution with an added market-impact penalty} ($\Delta\CVaR_{5\%}$ against POV, bp, July / August / June). Last column: smallest seed-month margin of PAIN-PPO over the Pain-off retrain. The estimated rows use the impact estimated on these data.}
\label{tab:impact}
\centering\footnotesize
\setlength{\tabcolsep}{2pt}
\begin{tabular*}{\linewidth}{@{\extracolsep{\fill}}llcccc@{}}
\toprule
Impact model & $\kappa_{\mathrm{imp}}$ & PAIN-PPO & Pain-off & Selector & Min.\ margin\\
\midrule
none & 0 & $65.0/26.3/36.0$ & $54.2/18.3/29.1$ & $23.6/8.9/14.1$ & $2.5/3.0/1.4$\\
permanent & 1 & $65.8/27.2/36.8$ & $54.7/18.8/29.5$ & $24.0/9.2/14.4$ & $2.7/3.2/1.6$\\
permanent & 10 & $73.0/34.2/43.3$ & $59.1/23.2/33.8$ & $27.6/12.1/17.0$ & $4.5/4.9/3.4$\\
transient, $\tau_{\mathrm{imp}}=60$\,s & 10 & $64.4/25.8/35.6$ & $53.7/17.9/28.6$ & $23.4/8.7/13.9$ & $2.6/3.0/1.5$\\
transient, $\tau_{\mathrm{imp}}=300$\,s & 10 & $63.6/25.0/34.7$ & $52.8/16.9/27.5$ & $22.9/8.0/13.3$ & $2.9/3.3/1.9$\\
transient, $\tau_{\mathrm{imp}}=900$\,s & 10 & $65.5/27.1/36.4$ & $53.9/17.9/28.4$ & $23.6/8.6/13.8$ & $3.5/4.0/2.5$\\
\midrule
estimated & eq.\ $11.9$ & $86.5/40.4/47.6$ & $67.8/27.9/36.2$ & $35.3/14.3/21.4$ & $5.4/3.9/3.7$\\
estimated, $\times2$ & eq.\ $23.7$ & $105.8/53.3/59.3$ & $79.4/37.1/43.1$ & $47.5/21.5/29.8$ & $8.4/3.7/5.4$\\
\bottomrule
\end{tabular*}
\end{table}

\subsubsection{Memory, training checks, and scope}
\label{app:exec-scope}

The correction memory grows during training while the teaching term stays at its cap. Across the five seeds of the reported system, the memory holds 1{,}178 to 1{,}856 entries at 60 updates and 2{,}024 to 2{,}612 at 120 updates, of which 798 to 944 carry positive authority at 120 updates. Each seed runs 11 refreshes, and a refresh verifies a median of 548 to 683 new events. The cap $\rho_{\chP}\|\gA\|$ with $\rho_{\chP}=0.9$ binds on 99.5\% to 100\% of the canonical steps, so the teaching share of the update stays at $0.9$ at updates 20, 60, and 120. The actor moves in every ten-update window. The backbone's KL rollback fires 2 to 7 times per seed over 120 updates and never on consecutive updates.

The execution runs implement the gates of Appendix~\ref{app:gates} with four choices of their own. First, the decisions probed in a tail episode are the three with the largest critic estimate of improvability,
\[
\operatorname{imp}(t)=\max_i\big|Q_\lambda(s_t,a_t+\delta_i)-Q_\lambda(s_t,a_t)\big|
\]
over a small probe grid $\{\delta_i\}$. The critic only orders the replay queries and never decides whether a correction is accepted. Second, by default an axis contributes to the corrective target and the clarity only when both $\pm\delta_{\mathrm{probe}}$ probes are feasible, which prevents mechanically one-sided corrections at action bounds. The execution runs relax this rule and let the feasible side alone contribute at a bound. With $\delta_{\mathrm{probe}}=0.1$ and $b\in[0,0.2]$, the $b$ axis is then almost always probed from one side. Third, the state key is a one-dimensional score of the standardized observation. It starts from a linear gate score fitted earlier on the same observations and, once memory holds 50 events, is refit by ridge regression to separate stored events from background states. A record joins an entry when the Gaussian kernel of their score distance (bandwidth $0.25$ standardized units) is at least $0.7$. Fourth, each supporting record $e$ is discounted by
\[
r_{\lambda,e}=\exp\!\Big(-\frac{|\log(1+\lambda_{\mathrm{now}})-\log(1+\lambda_e)|}{\tau_\lambda}\Big),
\]
the distance between the scaled dual coefficient now and when the record was formed, and pending entries count in the normalization of $L_{\chP}$.

Of the 41 training days, 14 (34\%) fall below the sharp-drop threshold, and they make up 34\% of the probed panel. They supply 58\% of the 34{,}251 verified counterfactual events across the five seeds (51\% to 65\% per seed), because a sharp-drop stock-day yields 0.53 events against 0.20 for an ordinary one. They also supply 60\% of the evidence behind authorized entries. Of the 4{,}350 entries authorized at update 120, at least 86\% carry evidence from a sharp-drop day, against 71\% if their tapes were drawn from random training days, and at most 14\% are built only from ordinary days. An entry merges a median of three tapes from different stock-days. The corrections therefore concentrate on predicted sharp-drop days without coming from a few of them.

In the sepsis simulator the memory stays small, with a median of 17 entries per seed (3 to 21, the 12 confirmatory seeds at $\lambda=0.25$). There the teaching term acts on every update at about $5\%$ of the PPO gradient norm. In neither arena does the memory freeze the policy.

The $b$ cap and the training length are fixed by rules evaluated on the January--May training months only (41 trading days, 71{,}474 stock-days, 5 seeds, 25 seed-months per candidate). The rule for the cap compares feasible seed-months first and tail gain second, and the alternative candidate is a $b\le0.3$ run. Its training-month replays use checkpoints of the submitted implementation of the same recipe, which differs from the reported system only in how the Pain gradient is combined with the PPO gradient, and the reported system keeps the value they select. $b\le0.2$ is feasible on 21 of 25 training seed-months against 18 of 25 for $b\le0.3$, so the rule takes $b\le0.2$. The tail is higher at $0.3$ by $+1.12$\,bp $[+0.34,+1.81]$, within the $2.11$\,bp band measured between two retrains of the same recipe. The rule for the training length and the numbers behind it are in Appendix~\ref{app:exec-length}. The values these rules return are used in every reported run, including September and October (Appendix~\ref{app:exec-new-months}).

No network weight was fit, and no checkpoint or seed of the reported recipe was selected, on the test months. The $m_1$ threshold and the bucket edges were set on the training months. The admission-score weight $0.25$ was set by leave-one-month-out prediction on the training months, as the weight with the largest tail whose held-out-month average mean stays within the budget. Each month has 8 to 10 trading-day clusters, 3 to 5 predicted sharp-drop days, and 2 to 4 realized ones (POV below $-20$\,bp).

\subsubsection{\texorpdfstring{Training length}{Training length}}
\label{app:exec-length}

\begingroup
\leavevmode
The comparisons above train both arms for 120 updates. To see how the comparison depends on the training length, we retrained PAIN-PPO and the Pain-off arm from scratch with the same recipe and the same five seeds, continued every run to 240 updates, and replayed the checkpoints at 60, 120, 150, 160, 180, 210, and 240 updates. This batch is used only in this subsection, and every other table and figure keeps the checkpoints of Table~\ref{tab:exec}. The first table below sets the two batches side by side at 120 updates, as $\Delta\CVaR_{5\%}$ and, below it, $\Delta$Mean against POV in bp (mean $\pm$ sample SD over 5 seeds), with the reported rows repeated from Tables~\ref{tab:exec} and~\ref{tab:exec-new-months}. The retrained PAIN-PPO is within $0.9$\,bp of the reported tail in all five months and is feasible in 25 of 25 seed-months. The retrained Pain-off arm lies $2.4$ to $5.3$\,bp below its counterpart in Table~\ref{tab:exec}, varies more across seeds, and is feasible in 22 of 25 seed-months.

\begin{center}
\footnotesize
\setlength{\tabcolsep}{3pt}
\begin{tabular*}{\linewidth}{@{\extracolsep{\fill}}lcccccc@{}}
\toprule
Arm & July & August & June & September & October & Feasible\\
\midrule
PAIN-PPO, reported & $65.0\pm4.9$ & $26.3\pm4.3$ & $36.0\pm2.3$ & $35.8\pm3.2$ & $58.7\pm3.4$ & 25/25\\
 & ($5.42\pm0.99$) & ($3.59\pm1.21$) & ($4.93\pm0.52$) & ($4.71\pm1.11$) & ($12.33\pm2.06$) & \\[2pt]
PAIN-PPO, retrained & $65.2\pm2.4$ & $25.7\pm2.8$ & $36.8\pm1.1$ & $34.9\pm1.5$ & $59.0\pm2.4$ & 25/25\\
 & ($5.49\pm1.12$) & ($3.28\pm0.76$) & ($5.20\pm0.38$) & ($4.34\pm0.54$) & ($12.39\pm2.03$) & \\[2pt]
Pain off, reported & $54.2\pm6.3$ & $18.3\pm3.3$ & $29.1\pm2.4$ & $31.1\pm2.3$ & $51.3\pm7.2$ & 25/25\\
 & ($4.34\pm1.98$) & ($1.13\pm1.13$) & ($3.25\pm1.31$) & ($3.05\pm0.89$) & ($7.33\pm3.48$) & \\[2pt]
Pain off, retrained & $50.3\pm14.8$ & $15.9\pm5.7$ & $25.9\pm6.1$ & $28.1\pm7.5$ & $46.0\pm15.5$ & 22/25\\
 & ($4.20\pm2.90$) & ($0.92\pm1.11$) & ($2.69\pm1.53$) & ($2.64\pm1.43$) & ($6.31\pm6.07$) & \\
\bottomrule
\end{tabular*}
\end{center}

The number of training updates is chosen on the training months only. The candidates are 60, 120, 150, 180, 210, and 240 updates. Among those whose one-sided 95\% lower bound on the mean improvement is above the budget, the rule takes the shortest one whose mean is not below that of the candidate with the highest mean (the 95\% interval of the difference includes zero) and whose tail is within $2.11$\,bp of the best, the band measured between two retrains of the same recipe. It selects 120 updates for PAIN-PPO and 150 for the Pain-off arm. On the training months PAIN-PPO improves the mean by $2.79$\,bp at 60 updates and by $3.31$\,bp at 120 updates, a gain of $0.52$ $[+0.34,+0.74]$\,bp that appears in each of the five training months. Beyond 120 updates the mean changes by $+0.03$, $+0.04$, $-0.01$, and $+0.15$\,bp at 150, 180, 210, and 240 updates, and every interval includes zero.

Figure~\ref{fig:exec-length} shows the test-month tail improvement against the training length, pooled over June to August, and the second table below gives the differences month by month. PAIN-PPO is above the Pain-off arm at every length. With both arms at 60 updates its worst-5\% tail is higher by $16.8$, $10.4$, and $9.8$\,bp in July, August, and June, with both at 120 updates by $14.9$, $9.8$, and $10.9$\,bp, and at the selected lengths of 120 against 150 updates by $12.8$, $8.2$, and $9.1$\,bp. All of these intervals exclude zero, as do those of September and October. PAIN-PPO is feasible for all five seeds in every month at every length, and the Pain-off arm for four or five.

\begin{figure}[!ht]
    \centering
    \includegraphics[width=0.9\linewidth]{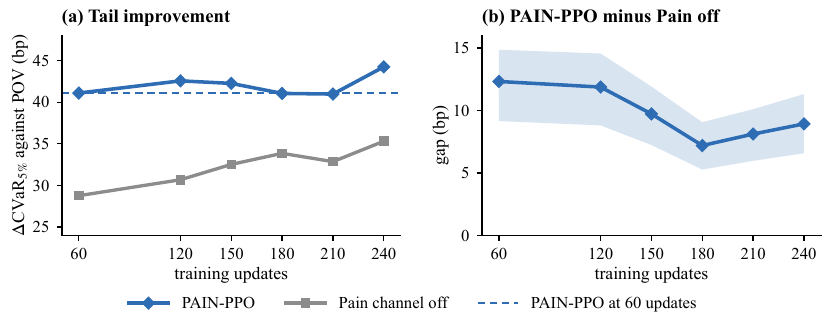}
    \caption{\textbf{A-share execution, tail improvement against training length} (retrained batch, five seeds per arm, June to August pooled). (a) Worst-5\% tail improvement against POV for PAIN-PPO and for the same system retrained with the Pain channel off, at 60 to 240 updates. Dashed, PAIN-PPO's level at 60 updates. (b) PAIN-PPO minus the Pain-off retrain at the same number of updates, on the same seeds and stock-days. Band, 95\% trading-day bootstrap interval.}
    \label{fig:exec-length}
\end{figure}

PAIN-PPO obtains its tail improvement early. After 60 updates the pooled tail improvement is $41.1$\,bp, 96\% of the $42.6$\,bp reached at 120 updates, and it exceeds that of the Pain-off arm trained for 240 updates by $7.6$ $[+4.6,+10.3]$, $4.0$ $[+1.7,+6.5]$, and $5.8$ $[+2.0,+8.7]$\,bp in July, August, and June. The mean keeps improving up to 120 updates, which is why the rule selects 120.

Counting the replays of the memory refreshes, 11 per run with about $6{,}200$ full episodes each, the 120 updates of PAIN-PPO correspond to about 154 updates of the Pain-off arm in environment interactions. With the Pain-off arm trained for 160 updates, which is at least the same budget, the tail of PAIN-PPO is higher by $11.3$ $[+5.3,+17.1]$, $7.9$ $[+5.1,+10.1]$, and $8.8$ $[+5.3,+12.0]$\,bp in July, August, and June and by $5.8$ $[+3.7,+7.7]$ and $10.0$ $[+8.3,+11.8]$\,bp in September and October. With the Pain-off arm trained for 240 updates, twice as long, it is higher by $9.7$, $5.2$, and $6.8$\,bp, and the intervals exclude zero. The mean of PAIN-PPO is also higher in point estimate in every row of the table. In wall-clock time on the same server, 120 updates of PAIN-PPO take as long as 137 to 144 updates of the Pain-off arm, and the memory refreshes account for 12\% to 17\% of the training time of PAIN-PPO.

\endgroup

The table gives PAIN-PPO minus the Pain-off arm in bp over the five seeds, with the 95\% trading-day bootstrap interval below each value. Each row names the updates of PAIN-PPO against those of the Pain-off arm, and the parentheses count the seeds of five whose tail difference is positive.
\begin{center}
\footnotesize
\setlength{\tabcolsep}{3pt}
{\leavevmode
\begin{tabular*}{\linewidth}{@{\extracolsep{\fill}}lccccc@{}}
\toprule
Updates & July & August & June & September & October\\
\midrule
\multicolumn{6}{@{}l}{$\Delta\CVaR_{5\%}$}\\
60 against 60 & $+16.8$ (5) & $+10.4$ (5) & $+9.8$ (5) & $+7.6$ (5) & $+15.0$ (5)\\
 & $[+9.1,+23.6]$ & $[+5.7,+14.0]$ & $[+6.6,+12.5]$ & $[+5.5,+9.9]$ & $[+12.6,+17.3]$\\[2pt]
120 against 120 & $+14.9$ (5) & $+9.8$ (5) & $+10.9$ (5) & $+6.8$ (5) & $+13.0$ (4)\\
 & $[+7.5,+21.9]$ & $[+5.8,+12.8]$ & $[+7.4,+14.0]$ & $[+4.6,+8.8]$ & $[+10.8,+15.4]$\\[2pt]
150 against 150 & $+12.0$ (5) & $+7.9$ (5) & $+9.2$ (5) & $+6.2$ (4) & $+10.8$ (4)\\
 & $[+6.0,+17.9]$ & $[+4.9,+10.4]$ & $[+6.2,+12.0]$ & $[+4.1,+8.5]$ & $[+9.1,+12.7]$\\[2pt]
120 against 150 (selected) & $+12.8$ (5) & $+8.2$ (4) & $+9.1$ (5) & $+6.0$ (5) & $+11.2$ (5)\\
 & $[+6.6,+19.2]$ & $[+5.2,+10.5]$ & $[+5.8,+12.2]$ & $[+4.0,+7.9]$ & $[+9.3,+13.0]$\\[2pt]
120 against 160 (budget) & $+11.3$ (4) & $+7.9$ (5) & $+8.8$ (5) & $+5.8$ (5) & $+10.0$ (4)\\
 & $[+5.3,+17.1]$ & $[+5.1,+10.1]$ & $[+5.3,+12.0]$ & $[+3.7,+7.7]$ & $[+8.3,+11.8]$\\[2pt]
120 against 240 & $+9.7$ (4) & $+5.2$ (4) & $+6.8$ (4) & $+5.5$ (3) & $+8.9$ (4)\\
 & $[+5.7,+13.1]$ & $[+3.5,+6.8]$ & $[+3.7,+9.2]$ & $[+2.8,+6.7]$ & $[+6.4,+10.9]$\\[2pt]
60 against 240 & $+7.6$ (4) & $+4.0$ (4) & $+5.8$ (4) & $+5.8$ (4) & $+6.7$ (4)\\
 & $[+4.6,+10.3]$ & $[+1.7,+6.5]$ & $[+2.0,+8.7]$ & $[+2.6,+7.8]$ & $[+3.5,+9.4]$\\[2pt]
\midrule
\multicolumn{6}{@{}l}{$\Delta$Mean}\\
60 against 60 & $+0.4$ & $+1.7$ & $+0.9$ & $+1.4$ & $+4.9$\\
 & $[-1.4,+2.4]$ & $[-0.1,+3.8]$ & $[-1.9,+3.8]$ & $[+0.5,+2.3]$ & $[+2.6,+7.1]$\\[2pt]
120 against 120 & $+1.3$ & $+2.4$ & $+2.5$ & $+1.7$ & $+6.1$\\
 & $[-0.7,+3.5]$ & $[+0.4,+4.8]$ & $[-0.4,+5.5]$ & $[+0.8,+2.8]$ & $[+3.9,+8.2]$\\[2pt]
150 against 150 & $+1.1$ & $+2.3$ & $+2.7$ & $+1.7$ & $+5.5$\\
 & $[-0.6,+3.1]$ & $[+0.7,+4.2]$ & $[+0.1,+5.3]$ & $[+0.9,+2.7]$ & $[+3.9,+7.1]$\\[2pt]
120 against 150 (selected) & $+1.4$ & $+2.1$ & $+2.4$ & $+1.6$ & $+5.8$\\
 & $[-0.5,+3.3]$ & $[+0.5,+4.1]$ & $[+0.0,+4.7]$ & $[+0.7,+2.6]$ & $[+4.1,+7.5]$\\[2pt]
120 against 160 (budget) & $+1.2$ & $+2.0$ & $+2.7$ & $+1.6$ & $+5.8$\\
 & $[-0.6,+3.2]$ & $[+0.5,+3.8]$ & $[+0.5,+4.7]$ & $[+0.7,+2.6]$ & $[+4.1,+7.4]$\\[2pt]
120 against 240 & $+2.5$ & $+1.9$ & $+3.4$ & $+1.6$ & $+6.4$\\
 & $[+0.2,+4.9]$ & $[+0.6,+3.5]$ & $[+1.5,+5.2]$ & $[+0.6,+2.9]$ & $[+4.5,+8.2]$\\[2pt]
60 against 240 & $+1.4$ & $+1.2$ & $+2.3$ & $+1.5$ & $+5.3$\\
 & $[-0.7,+3.5]$ & $[+0.4,+2.0]$ & $[+0.7,+4.0]$ & $[+0.6,+2.5]$ & $[+3.2,+7.4]$\\[2pt]
\bottomrule
\end{tabular*}}
\end{center}

\section{The Problem Class, Measured: Audit Summary and Negative-Results Register}
\label{app:audit}
\label{app:negatives}
\label{sec:testbed}

This appendix gives the measurements behind features P1 and P2 of Section~\ref{sec:intro}, all taken on the execution data before the method was built.

\label{sec:setup}
An episode sells a parent order over a fixed intraday horizon on one stock-day \emph{tape} $\tape$, replayed under a small-agent assumption with order-level queue reconstruction (Appendix~\ref{app:env}). The objective is the implementation shortfall against the arrival price $P_A$,
\[
\IS=10^4\sum_i q_i(P_i-P_A)/(Q_0P_A),
\]
where fill $i$ sells $q_i$ shares at price $P_i$ out of a parent order of $Q_0$ shares, signed so that larger is better. Policies act as bounded residuals around a deterministic \emph{Router}. The audit uses the full market from January to May 2026 ($\sim$$1.9\times10^{5}$ stock-days) on the pre-fix data build (Appendix~\ref{app:env}), and the per-axis value map uses April subsamples. Every PAIN-PPO result in Section~\ref{sec:exp-exec} uses the corrected build.

\subsection{Features P1 and P2}
\label{sec:premises}

Feature P1 is that bad outcomes are mostly the world. An exact additive decomposition of episode IS attributes about $91\%$ of the shortfall in POV's worst $5\%$ of episodes to drift and timing exposure and about $9\%$ to book-walk impact. On the corrected build over seven months the share stays between $88$ and $92\%$ for tail definitions from the worst $0.5\%$ to the worst $25\%$. The same action pays $+8.8$\,bp on a favorable day and $-9.3$\,bp on an adverse day, while the across-day average surface is flat at sub-bp scale. Punishing whatever preceded a bad outcome would therefore train almost entirely on exogenous events.

Feature P2 is that hindsight value is abundant and causal value is scarce. A pre-specified per-axis audit (Appendix~\ref{app:audit-chain}) found hindsight ceilings on almost every execution axis ($\Dk$ up to $2.3$\,bp, clustered intervals excluding zero), while causal probes were almost everywhere null or negative (Table~\ref{tab:valuemap}). A six-axis residual learner with paired credit ties the best fixed policy out of sample (difference $+0.000$\,bp). The one adaptive checkpoint with a tail gain over its matched constant breaks the mean budget under the canonical evaluation (below). No static configuration is feasible in every month, and the pooled-best static policy survives only by cross-month subsidy (per-month means $-0.98$, $-0.06$, $+0.66$). Counterfactual possibility is not a reproducible causal lesson, and the true lessons live in rare states.

\begin{table}[!ht]
\centering
\caption{Per-axis hindsight ceilings $\Dk$ versus causal probe values $\Ck$ (bp; stock-day-clustered CIs; pre-fix data build). Ceilings use 100 April stock-days with a 600-second horizon, and probes use 45 and 150 April stock-days.}
\label{tab:valuemap}
\footnotesize
\begin{tabular*}{\linewidth}{@{\extracolsep{\fill}}llrl@{}}
\toprule
Axis & Group & $\Dk$ [CI] & Causal $\Ck$ \\
\midrule
$c$ release cadence & sched. & $2.32$ [$1.88,2.84$] & $+0.07$\,--\,$+0.11$ (only survivor) \\
$p$ passive fraction & mode & $1.42$ [$1.26,1.59$] & $-0.21$ (regime-dependent) \\
$u$ urgency & sched. & $1.33$ [$1.14,1.53$] & $\approx0$ (timing beta) \\
$x$ stale rescue & resting & $1.11$ [$0.85,1.42$] & $\approx0$ (tail lever; see text) \\
$r$ queue refresh & resting & $0.79$ [$0.62,0.98$] & $\approx0$ \\
$\ell,g,e,b,L$ (five more) & --- & $0.09$--$0.65$ & null / low priority \\
\bottomrule
\end{tabular*}
\end{table}

\label{sec:backbone-result}
The audit's backbone, a bounded residual around the Router with same-tape paired credit, an episode-CVaR surrogate, and a pooled-dual mean constraint (Section~\ref{sec:pg}), produced one checkpoint that first looked deployable. On $39{,}691$ paired April episodes it was within the mean budget against POV ($-0.177$\,bp) and beat the train-selected best static risk policy by $+1.06$\,bp in $\CVaR_{5\%}$. On $19{,}854$ other April episodes its CVaR gain over its matched constant (its average action held fixed on the same tapes) was $+0.44$\,bp [$+0.26,+0.65$] (paired bootstrap, 5{,}000 resamples), concentrated in the constant's worst $1\%$ ($+1.21$). That replay drew episode windows differently and dropped stock-days with crossed books, which made the case set easier. Under the canonical protocol (four windows per stock-day, $159{,}304$ episodes, stock-day-clustered intervals) the tail gain over the static policy remains ($+0.73$\,bp [$+0.61,+0.85$]), but the mean against POV is $-0.334$\,bp [$-0.437,-0.232$], outside the budget, and the static policy is itself infeasible ($-0.318$). This single-seed, pre-fix result shows that adaptive value here is rare, conditional, and concentrated in disasters, and that this backbone paid for its tail gain with more mean than the budget allows.

\subsection{Audit Chain and Negative Results}
\label{app:audit-chain}

For each action axis $k$ with Router $\router$ and deviation grid $\Delta_k\ni0$, the audit has four layers. \textbf{Layer I}, a sequential one-deviation hindsight oracle that re-plans at every boundary on the same tape, gives an attainable clairvoyant ceiling. \textbf{Layer II}, $\Dk$, subtracts the best recalibrated constant, so a small $\Dk$ under a large ceiling means re-tuning, not learning. \textbf{Layer III}, a fixed ladder of three learners, maps causal state to counterfactual action values evaluated by full rollout ($\Ck$) as a screen. \textbf{Layer IV} is bounded 1D residual RL with pure-PPO, residual-only, and unpaired ablations. On a planted near-ceiling signal, a supervised mapping captures about half the oracle ceiling, and vanilla PPO captures none until credit assignment is repaired (dense telescoping rewards plus paired credit), after which it learns the signal on 3/4 seeds. The tested learners recover the planted signal but show no reliable gain over the best fixed baseline on the market data.

The negative-results register for the mean objective has six entries.
(i) \emph{Urgency and pacing.} Oracle headroom correlates $-0.61$ to $-0.86$ with future returns, so it measures price-timing exposure, and the optimal pacing direction flips sign from training to test data.
(ii) \emph{Passive fraction.} It passed leverage, observability, frozen-threshold deployment ($+0.72$\,bp, $t=4.6$), and fill-model robustness, but did not beat per-regime re-fit constants ($+0.65$ in-month, $+0.09$ out-of-month and not significant), because its regime is not predictable in advance.
(iii) \emph{Dynamic cancellation.} Keeping resting orders is the strongest deployable static rule, timing signals reverse out of sample (direction AUC $0.35$ to $0.41$), and the attainable amplitude is below $0.06$\,bp.
(iv) \emph{Fill assumptions.} Apparent passive alpha scales with fill-model optimism, so claims are stated on increments.
(v) \emph{Signal mining.} Direction AUC decays with horizon ($0.59\to0.54$), and volatility features track volatility rather than direction.
(vi) \emph{Cross-month fragility.} A conditioning policy that passed two months had every checkpoint infeasible on full-universe replay of a third, so feasibility is required in every month separately.

For the risk actuators, a $\pm$-branch scoring calibration overturned earlier false negatives from signed aggregation. The stale-rescue actuator $x$ acted only through the passive default removed in Appendix~\ref{app:env}, and then only as extra liquidation speed. The deployable risk levers are therefore exposure and speed, and the audited risk action space is $a=(b,p,\delta_{\mathrm{pace}})$ (participation speed, passive exposure, bounded pace residual). Each axis was verified live and non-degenerate, and $z=0$ reproduces the pure-pace anchor exactly.

\section{Full Algorithm and Implementation Details}
\label{app:impl}

Algorithm~\ref{alg:painppo} gives one iteration of PAIN-PPO, the update of Sections~\ref{sec:constraint} and~\ref{sec:arbitrate} followed by the three gates of Section~\ref{sec:verify} at a memory refresh.

\begin{algorithm}[t]
\caption{One iteration of PAIN-PPO}
\label{alg:painppo}
\begin{algorithmic}[1]
\Require Policy parameters $\theta_u$; correction memory $\mem_{u-1}$
\Ensure Updated parameters $\theta_{u+1}$; refreshed memory $\mem_u$
\State Collect an on-policy rollout $\mathcal B_u$ under $\pi_{\theta_u}$ and form $L_{\mathrm{PPO}}$
\Statex \textit{Update: PPO step with the capped correction}
\State Evaluate $L_{\chP}$ on $\mem_{u-1}$ \Comment{Eq.~\eqref{eq:pain-constraint}}
\State $\gA\gets\nabla_\theta L_{\mathrm{PPO}}$; \ $\gP\gets\nabla_\theta L_{\chP}$
\State $g_{\chP}^{\mathrm{corr}}\gets$ norm-capped correction \Comment{Eq.~\eqref{eq:pain-update}}
\State $\theta_{u+1}\gets\textsc{OptimizerStep}\big(\theta_u,\ g_{\mathrm{final}}=\gA+g_{\chP}^{\mathrm{corr}}\big)$
\Statex \textit{Memory refresh, on the snapshot $\theta_u$}
\State $\mem_u\gets\mem_{u-1}$
\If{memory refresh is scheduled}
    \Statex \hspace{\algorithmicindent}\textit{Gate 1: tail screening}
    \State Select the episodes of $\mathcal B_u$ in the failure tail and the decisions $(t,a_0,\omega)$ to probe in them
    \Statex \hspace{\algorithmicindent}\textit{Gate 2: paired replay}
    \For{each selected decision $(t,a_0,\omega)$}
        \State $G_i\gets\Delta_t(a_i;a_0,\omega)$ for the local probes $a_1,\ldots,a_K$ \Comment{Eq.~\eqref{eq:cfgain}}
        \State $h_i,\,a^\star\gets$ excess gains and corrective target; keep the record if some $h_i>0$ \Comment{Eq.~\eqref{eq:verified-correction}}
    \EndFor
    \Statex \hspace{\algorithmicindent}\textit{Gate 3: recurrence}
    \State Pool each record with the stored records at matching states into an entry $j$
    \State $n_j\gets$ number of distinct realizations that support entry $j$
    \State Authorize entry $j$ if $n_j\ge n_{\min}$ and these realizations agree on the direction; commit $\mem_u$
\EndIf
\end{algorithmic}
\end{algorithm}

\subsection{Backbone and Action Parameterization}

The backbone (channel A) is PPO \citep{schulman2017ppo} with GAE \citep{schulman2015gae} ($\gamma=0.99$, $\lambda_{\mathrm{GAE}}=0.95$) and Adam \citep{kingma2015adam}. In risk-sensitive tasks the advantage is the Lagrangian advantage $\widehat A_t^{\,\mathrm{risk}}$ of Section~\ref{sec:pg}, a tail term plus a mean term normalized by their RMS. The critic is a value regressor, and the tail term uses the stop-gradient batch quantile as its threshold. The advantage is \emph{not} clipped at $\pm3$RMS, because clipping removes the deepest tail, which a CVaR objective needs. For the plug-in tail weight $A=\alpha^{-1}\mathbf 1\{J\le\nu\}(J-\nu)$ with $\nu=\mathrm{VaR}_\alpha(J)$, the Rockafellar--Uryasev representation \citep{rockafellar2000cvar,rockafellar2002general} gives
\[
\E|A|=\tfrac1\alpha\E[(\nu-J)_+]=\nu-\CVaR_\alpha(J),
\qquad
\{|A|>c\}=\{J<\nu-\alpha c\}\quad(c>0),
\]
so truncating $A$ to $\max(A,-c)$ would clip exactly the episodes more than $\alpha c$ below the VaR.

In execution, the policy is a bounded residual around the reference policy. With latent Gaussian heads $z=(z_b,z_p)$ and scaling vector $s_{\mathrm{act}}$, the executed action is
\[
a=\mathrm{clip}\big(a^{\mathrm{ref}}+s_{\mathrm{act}}\odot\tanh z\big),
\]
so $z=0$ reproduces the reference. The retention constraint of Eq.~\eqref{eq:pain-constraint} is defined on $z$, whose gradient survives at physical clip boundaries.

Physical actions are mapped back to latents as follows. Let
\[
D_s(z)=\operatorname{clip}\big(a^{\mathrm{ref}}(s)+s_{\mathrm{act}}\odot\tanh z\big)
\]
be the actor's physical decoder. Its numerical inverse normalizes the residual, clips it to $[-1+\delta_z,1-\delta_z]$ with $0<\delta_z<1$, and applies $\operatorname{artanh}$,
\[
I_s(a)=\operatorname{artanh}\!\left(\operatorname{clip}\!\left((a-a^{\mathrm{ref}}(s))\oslash s_{\mathrm{act}},-1+\delta_z,1-\delta_z\right)\right),
\]
where $\oslash$ is element-wise division. Probe targets and factual actions are canonicalized by the round trip $\mathcal C_s(a)=D_s(I_s(a))$, and the stored latent is $I_s(\mathcal C_s(a))$. The implementation checks that $\mathcal C_s(\mathcal C_s(a))=\mathcal C_s(a)$. This gives a finite representative even where clipping makes the decoder non-injective. Unreachable targets are clipped to the boundary, and corrective displacements are computed after canonicalization.

For discrete actions, the verified alternative $a_j^\star$ of Eq.~\eqref{eq:pain-constraint} can be a set of actions. In the sepsis simulator it is the set $S_j$ of actions that agree with the verified correction on its treatment axes, and $\pi_\theta(a_j^\star\mid s_j)=\sum_{a\in S_j}\pi_\theta(a\mid s_j)$. The constraint is
\[
\psi_j(\theta)=m_j-\pi_\theta(a_j^\star\mid s_j)\le0,
\]
with $m_j=\eta$ while a correction is being learned. The constraint is one-sided, so a probability above $m_j$ costs nothing. The sepsis simulator and the Guarded Maze use $\eta=0.5$. The retention forks of Section~\ref{sec:exp-stress} and Appendix~\ref{app:maze-retention} set $m_j$ to the probability reached at the fork, which holds a learned correction at its level, and the maze forks set $m_j=0.9$ for corrections formed after the fork. Replay baselines store all three axes of the shared action space, so the single-axis rehearsal arm (\texttt{rehearsal\_1ax}) was added as a matched control.

In the execution task, the actor is an MLP over per-step book features and the regime observation, with two Gaussian heads decoded to $(b,p)$ through the bounded residual. The scaled dual coefficient $\lambda$ of the mean budget is updated from the constraint slack, one $\lambda$ per regime bucket, and the budget is enforced per $m_1$-bucket on non-crash buckets only. The admission layer is a gradient-boosted tree over 33 pre-open features, labeled by counterfactual menu replays. Rejected stock-days execute pure POV from step 0, and the evaluation uses exactly this protocol.

\subsection{The Three Gates and the Correction Memory}
\label{app:gates}

This subsection states the three gates of Section~\ref{sec:verify} in order and then the memory weights. The rules are the same in all four arenas, and the table at the end gives each arena's settings.

\subsubsection{Gate 1: tail screening}

Only episodes in the failure tail of the current batch are inspected, and a few decisions are probed in each of them. The tail is a batch quantile or a fixed loss floor. Severity decides \emph{what gets inspected}, never \emph{how strongly} a lesson acts.

\subsubsection{Gate 2: paired replay}

The $K$ probes are local changes of the executed action $a_0$, namely per-axis shifts of $\pm\delta_{\mathrm{probe}}$ for continuous actions and the other actions for discrete ones. Each probe is replayed on the recorded realization $\omega$, which gives its gain $G_i$ (Eq.~\eqref{eq:cfgain}). Pairing removes everything the action does not control. If $J(a;\omega)=X(\omega)+f(a;\omega)$ with $X(\omega)$ independent of the action, the difference cancels $X(\omega)$ exactly,
\[
J(a';\omega)-J(a;\omega)=f(a';\omega)-f(a;\omega).
\]
Eq.~\eqref{eq:verified-correction} then subtracts the verifier tolerance and the gain $G_{\mathrm{com}}$ shared by the whole probe set, which points to no particular action. This centering is conservative and can weaken a record in which most probes improve. With exactly two probes the median is their mean, so when both gains are positive only the better probe keeps a positive excess gain. The excess gains $h_i$ give three numbers for the record,
\[
\begin{gathered}
h_{\max}=\max_i h_i,
\qquad
C_{\mathrm{dir}}=\Big\|\sum_i h_i\hat v_i\Big/\Big(\sum_i h_i+\epsilon_{\mathrm{num}}\Big)\Big\|,\\
P=\big(1-e^{-h_{\max}/s_P}\big)\,C_{\mathrm{dir}}\in[0,1),
\end{gathered}
\]
where $\hat v_i$ is the unit direction of probe $i$. The headroom $h_{\max}$ is the gain of the best verified change. The clarity $C_{\mathrm{dir}}$ is near one when a single direction helps and near zero when opposite changes help equally. The strength $P$ is an ordinal score with scale $s_P$, not a calibrated probability. A record with negligible strength is discarded.

\subsubsection{Gate 3: recurrence across realizations}

A record from one realization is provisional. Records whose states share a key and whose directions agree are pooled into an entry $j$, which keeps the number $n_j$ of distinct realizations that support it. A new record is handled by one of four rules.

\begin{center}
\footnotesize
\begin{tabular*}{\linewidth}{@{\extracolsep{\fill}}>{\raggedright\arraybackslash}p{5.4cm}>{\raggedright\arraybackslash}p{7.8cm}@{}}
\toprule
New record & Rule \\
\midrule
Same state and direction, same realization & keep the stronger record, $n_j$ unchanged \\
Same state and direction, new realization & average the executed action and the target with weights $n_j$ to $1$, then $n_j\gets n_j+1$ \\
Same state, opposite direction & count it against the entry and multiply the strength of its records by $1-P/2$ \\
No matching state & open a pending entry with $n_j=1$ \\
\bottomrule
\end{tabular*}
\end{center}

In the third rule $P$ is the strength of the new record. A realization therefore never votes twice, and a direction that flips across realizations never consolidates. The entry is authorized when
\[
n_j\ge n_{\min}
\qquad\text{and}\qquad
A_j=\frac{s_j-1/K}{1-1/K}\ge A_{\min},
\]
where $s_j$ is the share of the entry's evidence that supports its leading direction and $K$ is the number of alternative directions. The share is counted per realization in the corridor and the execution line and weighted by verified gain in the maze and the sepsis simulator. $A_j=0$ at chance and $A_j=1$ when every realization agrees. With a few realizations per state, $A_{\min}$ is a constant fixed before training. In the sepsis simulator each candidate is re-tested on $n$ fresh realizations, at least 40 and at most $1{,}500$, and $A_{\min}$ is the one-sided 95\% statistical bound. With $d_i$ the paired return difference on realization $i$,
\[
A_j=\frac{\sum_i d_i}{\sum_i|d_i|},
\qquad
m_{\mathrm{eff}}=\frac{(\sum_i|d_i|)^2}{\sum_i d_i^2},
\qquad
A_j\sqrt{m_{\mathrm{eff}}}>1.645\,c_n,
\]
where $m_{\mathrm{eff}}$ is the effective number of realizations on which the override changes the outcome and $c_n=\sqrt{n/(n-1+1.645^2)}$ lies between $0.98$ and $1$. This is algebraically the requirement that the one-sided 95\% lower confidence bound of the mean paired gain be positive. The threshold on $A_j$ thus shrinks as $1/\sqrt{m_{\mathrm{eff}}}$, and among admitted corrections the number of outcome-changing realizations ranges from 3 to 520. The strength of an entry combines the mean strength $\bar P_j$ of its records with its support,
\[
P_j=\bar P_j\big(1-e^{-n_j/n_{\mathrm{scale}}}\big).
\]
With $n_{\mathrm{scale}}=2$, an entry seen on one realization has $39\%$ of its mean strength and one seen on three has $78\%$.

A simple calculation motivates the gate. If a stable correction agrees with its direction on each new realization with probability at least $\frac12+\kappa$ and a hindsight one with probability at most $\frac12$, then requiring agreement on a fraction $\frac12+\frac\kappa2$ of $m$ independent realizations errs with probability at most $e^{-m\kappa^2/2}$ in either direction, by Hoeffding's inequality. The values of $n_{\min}$, $A_{\min}$, and $n_{\mathrm{scale}}$ are design values inspired by this calculation, not calibrated significance levels, and the precision we report is measured against environment ground truth.

\subsubsection{Memory weights and forgetting}

The weight of an authorized entry in Eq.~\eqref{eq:pain-constraint} is
\[
w_j(u)=P_j\,\gamma_j^{\,u-u_j},
\qquad
\gamma_j=\min\big(\gamma_{\max},\,\gamma_{\min}+(1-\gamma_{\min})P_j\big),
\]
where $u_j$ is the last update at which the entry was re-verified. A stronger entry is forgotten more slowly, and re-verification resets its age. A pending entry has $w_j=0$ and does not teach. An arena that does not score evidence strength has $\bar P_j=1$, and one whose memory does not decay has $\gamma_j=1$. In the maze, authorized entries enter $L_{\chP}$ with equal weight.

\subsubsection{Settings in the four arenas}

The table below lists the settings of each arena, gate by gate. The corridor key bins its observation by segment type, two-step time buckets, and average-speed buckets of width $0.25$. The sepsis key is the 144-state projection that the policy observes. Appendix~\ref{app:exec-scope} describes the execution key and critic. The number of alternatives $K$ is two in the corridor and the execution runs and four in the maze. In the arenas' own units the agreement thresholds are a conflict rate of at most $0.3$ in the execution runs, a sign agreement of at least $0.7$ in the corridor, and a purity of at least $0.6$ in the maze.

\begin{center}
\footnotesize
\setlength{\tabcolsep}{3pt}
\begin{tabular*}{\linewidth}{@{\extracolsep{\fill}}>{\raggedright\arraybackslash}p{2.1cm}*{4}{>{\raggedright\arraybackslash}p{\dimexpr(\linewidth-2.1cm-8\tabcolsep)/4\relax}}@{}}
\toprule
 & Execution & Corridor & Sepsis & Maze \\
\midrule
\multicolumn{5}{@{}l}{\emph{Gate 1: tail screening}}\\
Episodes inspected & stock-days below $-60$\,bp, every 10 updates & worst 10\% of the batch & every death among 12{,}000 tapes & worst 5\% of the batch \\
Decisions probed & top 3 by the critic & every step & 4 at random & 4 at random \\
\midrule
\multicolumn{5}{@{}l}{\emph{Gate 2: paired replay}}\\
Probes & $\pm0.1$ on $(b,p)$ & $\pm0.2$ on $v$ & 7 other actions & 3 other actions \\
Continuation & probe held to the end & later actions as executed & frozen warm-start policy & current policy, common random numbers \\
\midrule
\multicolumn{5}{@{}l}{\emph{Gate 3: recurrence}}\\
State key & learned score, kernel $\ge0.7$ & segment, time, and speed bins & observed state & grid cell \\
Support and agreement & $n_j\ge2$, $A_j\ge0.4$ & $n_j\ge2$, $A_j\ge0.7$ & $n_j\ge40$, $A_j\sqrt{m_{\mathrm{eff}}}>1.645\,c_n$ & $n_j\ge2$, $A_j\ge0.47$ \\
\midrule
\multicolumn{5}{@{}l}{\emph{Memory and update}}\\
Forgetting & $\gamma_j\in[0.9,0.99]$ & re-formed each batch & one build & none \\
Retention $\eta$ & $0.5$ & $0.5$ & $0.5$ & $0.5$ ($0.9$ after the fork) \\
Cap $\rho_{\chP}$ & $0.9$ & $0.25$ & $0.05$ & $1$ \\
\bottomrule
\end{tabular*}
\end{center}

The admission parameters can be chosen without labels. They sit on the admission side, so none of them depends on the update rule or needs ground-truth labels in a new environment. The retention level $\eta$ is fixed at $0.5$ (the maze retention fork teaches corrections formed after the fork to $0.9$, as in the submitted version). The support floor $n_{\min}$ comes from an evidence-only pass that forms and verifies candidates without teaching. It is the smallest number of distinct realizations per key that most keys reach within one or two refreshes, which is $2$ in the execution runs, the maze, and the corridor. The sepsis simulator, whose verification pool is fixed by protocol, uses the statistical threshold of the third gate. Where labels exist, precision rises and recall falls monotonically in $n_{\min}$ (Appendix~\ref{app:corridor-gate-sweep}). Without labels, the hold-out reproduction rate, the share of admitted entries whose direction is re-verified on fresh realizations (Appendix~\ref{app:screening}), takes the place of precision. The saturation count $n_{\mathrm{scale}}$ is of the same order as $n_{\min}$ and only sets how fast authority saturates (Table~\ref{tab:corridor-oat}). The agreement threshold of the third gate is fixed before training from the number of alternatives, and we report its sensitivity instead of selecting it (Table~\ref{tab:config-tiers}). The matching bandwidth is the smallest value in standardized state space that lets the median key reach $n_{\min}$ within one refresh ($0.25$ with kernel threshold $0.7$ in the execution runs). Too small a bandwidth authorizes no key, and too large a one merges unlike situations; both show in the number of authorized entries and in the share of opposing evidence. The verifier tolerance is the progress floor plus twice the noise standard deviation estimated from repeated probes of the same action on the same realization (Appendix~\ref{app:corridor-gate-sweep}). Two sanity checks need no labels. In a world where no action changes the outcome the method must admit nothing, which is the $\lambda=1$ control of the sepsis simulator (Table~\ref{tab:ablation-map}, Appendix~\ref{app:sepsis}). The direction of the authorized entries must also reproduce on fresh realizations more often than that of a random selection of the same size (Appendix~\ref{app:screening}).

\subsection{Update, Arbitration, and Replay}
\label{app:update}

The capped update of Section~\ref{sec:arbitrate} is one choice of gradient scaling. More generally, with coefficients held fixed within each update,
\begin{equation}
\label{eq:general-update}
g_u=\xi_u\gA+\tau_u\gP,\qquad \xi_u\in[0,1],\quad\tau_u\ge0.
\end{equation}
Equation~\eqref{eq:pain-update} is the case $\xi_u=1$ and $\tau_u=\min\{\alpha_{\chP},\rho_{\chP}\|\gA\|/\|\gP\|\}$ when $\gP\ne0$, with $\tau_u=0$ otherwise. Equivalently,
\[
g_u=\nabla_\theta\big(\xi_uL_{\mathrm{PPO}}+\widetilde\beta_uL_{\chP}\big)\big|_{\theta_u},
\qquad
\widetilde\beta_u=\tau_u\ge0.
\]
Optimizer-side step-size control, including KL-based control, is separate from these weights. Proposition~\ref{prop:regularization-retention} states the capped case and its norm bound, and the separation results use the same instantiation. The aggregated gradient $g_u$ goes to the optimizer, and the deployment objective (CVaR subject to the mean budget) is never replaced by $L_{\mathrm{PPO}}+\beta L_{\chP}$.

\label{app:update-history}
Every arena uses Eq.~\eqref{eq:pain-update} with $\alpha_{\chP}=1000$ and the $\rho_{\chP}$ given by the rule of Appendix~\ref{app:canonical-crossarena}. Appendix~\ref{app:canonical-crossarena} reports the calibration and the confirmation runs.

Memory refresh happens every $U$ updates, strictly \emph{after} the actor step (Algorithm~\ref{alg:painppo}). The verifier freezes the actor snapshot from the event's episode and reuses all recorded randomness. In execution, continuations use deterministic mean actions, and each probe branch holds the probe action from step $t$ to the end of the episode, so the measured gain is the value of holding the alternative. The other arenas change a single step and continue by the rule in the settings table of Appendix~\ref{app:gates}. Stochastic continuations reuse the tape's base sampling variables at their regenerated states (Section~\ref{sec:cfaccess}). With $\mem_0=\varnothing$ and $\xi_u=1$, the early updates are gradient-identical to the backbone, and a self-test asserts this to machine precision (max $|\Delta g_{\chA}|=0.0$).

Both $J(a;\omega,t)$ and $J(a_0;\omega,t)$ use the same recorded randomness. The replayed baseline need not equal a logged return generated by a different continuation rule. Replay is exact for the specified continuation when the dynamics and the relevant randomness are fully captured. An approximate replay environment yields a replay-model counterfactual instead, and historical replay also requires the small-agent assumption of Appendix~\ref{app:exec}.

Appendix~\ref{app:theory-instance} specifies the instance of Proposition~\ref{prop:shared-separation}: a binary comparator with a factual control, a zero logit margin, one frozen constraint, and bounded-gap re-verification of both supporting records. These choices make no claim about the experimental configurations above. Appendix~\ref{app:tail-instance} specifies the instance of Theorem~\ref{thm:tail-instance} in the same way, with exact tail screening, a probability constraint at level $\eta$, and one frozen entry.

\subsection{\texorpdfstring{One Update in Four Arenas: Calibration Rule and Results}{One Update in Four Arenas: Calibration Rule and Results}}
\label{app:canonical-crossarena}

\begingroup
\leavevmode
Table~\ref{tab:config-tiers} sorts every quantity of the implementation into three groups: constants of the algorithm, the same in all four arenas; quantities set per arena, with how each is set; and the interface that the task supplies.

\begin{table}[!ht]
\caption{\textbf{The configuration in three groups.} C, E, S, and M are the corridor, the execution line, the sepsis simulator, and the Guarded Maze. The last column varies the quantity over the stated values and counts the seeds that stay feasible (C), the seed-months that stay feasible (E), or the seeds that converge (M).}
\label{tab:config-tiers}
\centering\footnotesize
\setlength{\tabcolsep}{3pt}
\begin{tabular*}{\linewidth}{@{\extracolsep{\fill}}>{\raggedright\arraybackslash}p{1.9cm}>{\raggedright\arraybackslash}p{3.5cm}>{\raggedright\arraybackslash}p{2.3cm}>{\raggedright\arraybackslash}p{5.1cm}@{}}
\toprule
Quantity & Value & Set by & Sensitivity \\
\midrule
\multicolumn{4}{@{}l}{\emph{Constants, the same in all arenas}}\\
Update & Eq.~\eqref{eq:pain-update} & fixed & Table~\ref{tab:crossarena} \\
$\alpha_{\chP}$ & $1000$ & fixed & C, $100$ to $10{,}000$: 19/20 bit-identical \\
$\eta$ & $0.5$ ($0.9$ after the maze fork) & fixed & C, $0.3$ to $0.9$: 39/40 \\
$n_{\min}$ & $2$ & evidence-only pass & C, Appendix~\ref{app:corridor-gate-sweep}; M, $1$ to $4$: 18 to 19/20; E, $1$ and $4$: 15/15 \\
\midrule
\multicolumn{4}{@{}l}{\emph{Set per arena}}\\
$\rho_{\chP}$ & C $0.25$, E $0.9$, S $0.05$, M $1$ & rule below & Table~\ref{tab:crossarena} \\
$\epsilon_{\mathrm{noise}}$ & C $0.3$, E and M $0$ & repeated probes & C, Appendix~\ref{app:corridor-gate-sweep}; M, $0$ to $3$: 18 to 20/20 \\
$A_{\min}$ & C $0.7$, E $0.4$, M $0.47$, S $1.645\,c_n/\sqrt{m_{\mathrm{eff}}}$ & alternatives $K$ & C, $0.4$ and $1.0$: 39/40; M, purity $0.5$ and $0.7$: 103 and 102 against 105/120 \\
$n_{\mathrm{scale}}$ & C and E $2$, S $40$ & order of $n_{\min}$ & C, $1$, $4$, equal weights: 39/40 \\
\midrule
\multicolumn{4}{@{}l}{\emph{Interface supplied by the task}}\\
Tail, probes, key & Appendix~\ref{app:gates} & action space, replay & no Gate 1: C at $\sigma=5$, $+3.4$ against $+51.3$; M, 0 against 18/20 \\
Forgetting & Appendix~\ref{app:gates} & recurrence & M, frozen memory: 50 against 27 of 68 relapse \\
\bottomrule
\end{tabular*}
\end{table}

The agreement thresholds $A_{\min}$ of the third gate (Appendix~\ref{app:gates}) were fixed before training, and Table~\ref{tab:config-tiers} retrains each arena one step to either side. In the corridor the feasible count does not change, and the largest tail change, $-0.08$ at a threshold of $0.4$, is small against the median gain of $47.4$ over the backbone. In the maze, purity $0.5$ and $0.7$ are indistinguishable from $0.6$ in the tail. Relaxing the maze threshold further to purity $0.40$ lowers the result (99 seeds converge, paired tail change $-1.25$ $[-1.78,-0.95]$), so the gate does work and cannot be loosened freely.

Table~\ref{tab:corridor-oat} varies the corridor's retention level and evidence weight one at a time around the final configuration. All six variants keep the default's feasible count, and the median paired tail change stays within $0.17$, against the default's median gain of $47.4$ over the backbone.  In the execution line each setting requires retraining the whole system, and only the support floor was varied. At $n_{\min}=1$ and $4$ the tail differs from the default by $+0.9$, $+1.6$, and $+0.8$\,bp and by $-0.9$, $0.0$, and $-0.2$\,bp in July, August, and June, inside the rerun noise of about $2$\,bp.

\begin{table}[!ht]
\caption{\textbf{One-at-a-time sensitivity in the corridor} (40 seeds, exact verifier, wide budget). Each row changes one quantity. Paired difference: variant minus default in $\CVaR_{5\%}$, median with a bootstrap 95\% interval.}
\label{tab:corridor-oat}
\centering\footnotesize
\begin{tabular*}{\linewidth}{@{\extracolsep{\fill}}llccc@{}}
\toprule
Quantity & Value & Paired difference [95\%] & Wins : losses ($p$) & Feasible \\
\midrule
default & $0.5$; $s=2$ & --- & --- & 39/40 \\
Retention level $\eta$ & $0.3$ & $-0.17$ $[-0.34,-0.04]$ & 12 : 28 ($0.017$) & 39/40 \\
 & $0.7$ & $-0.01$ $[-0.16,0.12]$ & 20 : 20 ($1.0$) & 39/40 \\
 & $0.9$ & $+0.02$ $[-0.13,0.09]$ & 22 : 18 ($0.64$) & 39/40 \\
Evidence weight & $s=1$ & $-0.07$ $[-0.28,-0.01]$ & 13 : 27 ($0.038$) & 39/40 \\
 & $s=4$ & $+0.05$ $[-0.04,0.15]$ & 23 : 17 ($0.43$) & 39/40 \\
 & equal weights & $-0.13$ $[-0.26,-0.05]$ & 8 : 32 ($1.8\times10^{-4}$) & 39/40 \\
\bottomrule
\end{tabular*}
\end{table}

\begin{table}[!ht]
\caption{\textbf{One update, four arenas.} Eq.~\eqref{eq:pain-update} with $\alpha_{\chP}=1000$, $\eta=0.5$, and the arena's $\rho_{\chP}$, set by the rule below except in the execution line, where it is matched to the training logs. The corridor entry is the median $\Delta\CVaR_{5\%}$ and the execution entry is the Pain increment over seed-months.}
\label{tab:crossarena}
\centering\footnotesize
\setlength{\tabcolsep}{3pt}
\begin{tabular*}{\linewidth}{@{\extracolsep{\fill}}ll>{\raggedright\arraybackslash}p{5.2cm}>{\raggedright\arraybackslash}p{5.5cm}@{}}
\toprule
Arena & $\rho_{\chP}$ & Main result & Retention or noise \\
\midrule
Corridor & $0.25$ & $+42.6$, 18/20 feasible & noise, $\rho_{\chP}=1$: $+47.6$, $+45.2$ ($\sigma=1.5$, $5$) \\
Execution & $0.9$ & $+8.60$\,bp, positive and feasible in 15/15 & Sept., Oct.: $+4.7$, $+7.4$\,bp, 10/10 feasible \\
Sepsis & $0.05$ & $+0.0449$ (16 seeds), $+0.0329$ (20 fresh) & fork: probability $0.999$ against $0.75$ to $0.80$ \\
Maze & $1$ & 20/20 converge, Return Capping 16 & fork: 27 against 62 of 68 relapse \\
\bottomrule
\end{tabular*}
\end{table}

The cap $\rho_{\chP}$ is the only quantity of the update rule set per arena. On a calibration block of 20 seeds disjoint from every reported seed, run $\rho_{\chP}\in\{0.05,0.1,0.25,0.5,1\}$. Keep the values with at least 18 of 20 seeds feasible under the arena's pre-registered mean criterion, take the one with the largest median tail gain (near-ties go to the smaller value), and run only that value on a fresh confirmation block. With a noisy verifier the rule is applied at the target noise level, because the dose that the cap admits depends on the noise. The execution line, where one retraining costs GPU-hours, does not run the block scan. It sets $\rho_{\chP}$ by matching the teaching share in the reference run's training logs, a shortcut that never reads a test month.

\endgroup

In the corridor calibration scan, $\rho_{\chP}=0.05$ loses more than half of the gain obtained at $0.25$. The execution line has no comparison that varies only $\rho_{\chP}$ under the final configuration, so its results do not identify a budget threshold.

Table~\ref{tab:cost-budget} compares the calibrated budgets with the cost-to-budget ratio of Section~\ref{sec:theory-budget}. It reports how often the cap binds when a correction is active, the teaching share, and the measured ratio on active calls. In each third of training and in all five settings, the measured ratio lies below the calibrated $\rho_{\chP}$. These are averages along trajectories trained with their respective budgets. They do not identify the minimum budget needed in an arena, predict the trajectory under a different budget, or establish the uniform regional condition in Proposition~\ref{prop:regional}. A pooled ratio near zero also hides variation across updates: in the exact-verifier corridor the per-update ratio has quartiles $-0.18$ and $+0.17$ and exceeds $0.36$ in one update in ten.

The retention forks provide a separate check of the effect of continued correction updates. In the maze fork of Appendix~\ref{app:maze-retention}, 62 of 68 seeds relapse with the Pain channel off against 27 with $\rho_{\chP}=1$. In the corridor, 40 fresh seeds were trained as in the main table for 60 updates and then continued for 60 more with the cap either kept at $0.25$ or set to zero. For the corrections received in the last ten updates before the split, we measure how far the policy mean at their stored observations has moved in the corrected direction relative to a PPO run of the same seed. A seed relapses when less than half of that movement remains at update 120. Of the 39 seeds with a positive movement, 11 relapse without the budget against 2 with it (paired exact test, $p=0.004$), and the median share retained is $0.65$ against $1.15$. This corridor test was registered before the runs. The result supports the role of continued correction updates in retention; Eq.~\eqref{eq:cost-budget} does not itself predict these finite-time relapse rates.

The comparison in Table~\ref{tab:cost-budget} is post hoc and was not pre-registered. Its ranges summarize training thirds, not confidence intervals for a threshold. All four arenas use Adam, whereas Eq.~\eqref{eq:cost-budget} describes the specified Euclidean update. The teaching share over all calls is also distinct from $\rho^\star$: in the maze it is $0.022$ late in training, against $0.24$ for the ratio on active calls.

\begin{table}[!ht]
\caption{\textbf{Measured cost-to-budget ratio against the calibrated cap.} Ranges are over the first, middle, and last third of training, pooled over seeds. Binding and $\rho^\star$ are computed on the calls where a correction is active, and the teaching share on all calls. The corridor share includes its mean-budget throttle. Sepsis and maze ratios are approximate: the sepsis correction gradient includes the KL anchor, and the maze logs hold per-round summaries without gradient norms, so its ratio changes with the weighting of rounds. The execution ratio is the per-round mean, and 110 snapshots give $0.27$ to $0.78$.}
\label{tab:cost-budget}
\centering\footnotesize
\begin{tabular*}{\linewidth}{@{\extracolsep{\fill}}lcccc@{}}
\toprule
Arena & $\rho_{\chP}$ & Cap binds & Teaching share & Measured $\rho^\star$ \\
\midrule
Corridor, exact verifier & $0.25$ & $0.97$ to $1.00$ & $0.23$ to $0.25$ & $-0.011$ to $+0.004$ \\
Corridor, noisy verifier & $1$ & $0.98$ to $1.00$ & $0.95$ to $1.00$ & $-0.10$ to $+0.014$ \\
Sepsis & $0.05$ & $0.78$ to $0.90$ & $0.040$ to $0.045$ & $-0.069$ to $-0.034$ \\
Maze & $1$ & $0.88$ to $0.90$ & $0.022$ to $0.19$ & $+0.22$ to $+0.24$ \\
Execution & $0.9$ & $\ge0.998$ & $0.36$ to $0.90$ & $0.58$ to $0.65$ \\
\bottomrule
\end{tabular*}
\end{table}

\subsubsection{\texorpdfstring{Local Predictions and Empirical Checks}{Local Predictions and Empirical Checks}}
\label{app:theory-checks}
\begingroup
For the Euclidean update in Proposition~\ref{prop:one-step}, define the signed net correction and the corresponding first-order change of the frozen memory loss by
\[
\begin{aligned}
\mathrm{net}_t&:=\|g_{\chP,t}^{\mathrm{corr}}\|+\langle\hat g_{\chP,t},g_{\chA,t}\rangle,\\
\Delta L_{\chP,t}^{(1)}&:=-\eta_t\langle g_{\chP,t},g_{\mathrm{final},t}\rangle
=-\eta_t\|g_{\chP,t}\|\,\mathrm{net}_t.
\end{aligned}
\]
Thus $\mathrm{net}_t>0$ gives a negative first-order change, and $\mathrm{net}_t<0$ gives a positive one. At $\rho_{\chP}=1$, a binding cap implies $\mathrm{net}_t\ge0$. These statements concern the Euclidean candidate step, not the finite change produced by Adam.

Eq.~\eqref{eq:pain-constraint} also gives an optimizer-independent bound on each entry's violation. Write $a_j=w_j/(\sum_{k\in\mem_{u-1}}w_k+\epsilon_{\mathrm{num}})$ for its coefficient in that equation. Nonnegativity of the summands gives
\[
L_{\chP}(\theta)=\sum_{j\in\mem_{u-1}}a_j[\psi_j(\theta)]_+^2
\quad\Longrightarrow\quad
[\psi_j(\theta)]_+\le\sqrt{L_{\chP}(\theta)/a_j},\qquad a_j>0.
\]
This is an a posteriori bound given the loss and weights; it does not predict the loss reached by training. Table~\ref{tab:theory-checks} separates these algebraic and local conclusions from the empirical checks available in each arena.

\begin{table}[!ht]
\caption{\textbf{Local theoretical predictions and empirical checks.} The direction statements assume $g_{\chP,t}\neq0$ and $\eta_t>0$. Corridor percentages compare the Euclidean first-order direction with the actual Adam loss change. Sepsis reports the terminal violations that the entrywise bound controls; maze reports condition coverage; execution lacks a matched one-step check.}
\label{tab:theory-checks}
\centering\footnotesize
\setlength{\tabcolsep}{3pt}
\renewcommand{\arraystretch}{1.15}
\begin{tabular*}{\linewidth}{@{\extracolsep{\fill}}>{\raggedright\arraybackslash}p{1.35cm}>{\raggedright\arraybackslash}p{5.55cm}>{\raggedright\arraybackslash}p{6.05cm}@{}}
\toprule
Arena & Theoretical conclusion & Empirical check \\
\midrule
Corridor & $\mathrm{net}_t>0\Rightarrow\Delta L_{\chP,t}^{(1)}<0$;\newline $\mathrm{net}_t<0\Rightarrow\Delta L_{\chP,t}^{(1)}>0$\newline (net correction determines the first-order sign) & Loss decreases in $63.6\%$ of the predicted-decrease group and increases in $68.3\%$ of the predicted-increase group. \\
\addlinespace
Sepsis & $[\psi_j]_+\le\sqrt{L_{\chP}/a_j}$\newline (aggregate loss bounds each entry's violation) & After $1{,}600$ further updates, the violation is positive in 87 of $1{,}148$ entry--fork records and at most $0.032$. \\
\addlinespace
Maze & $\rho_{\chP}=1$ and a binding cap\newline $\Rightarrow\Delta L_{\chP,t}^{(1)}\le0$\newline (no first-order increase at full budget) & The cap binds on $88$--$90\%$ of active calls. No paired one-step loss check is available. \\
\addlinespace
Execution & $\mathrm{net}_t>0\Rightarrow\Delta L_{\chP,t}^{(1)}<0$\newline (correction exceeds the opposing projection) & Not directly checked: snapshots are five training rounds apart, rather than consecutive actor steps. \\
\bottomrule
\end{tabular*}
\end{table}

\paragraph{Corridor: direction check.}
For 40 exact-verifier seeds at $\rho_{\chP}=0.25$, we compare adjacent actor steps within the same training round, keeping the memory fixed. We use the correction after the mean-budget throttle in $\mathrm{net}_t$ and retain calls at which the cap binds before throttling. The predicted-decrease group contains $4{,}826$ steps and the predicted-increase group $2{,}255$. Their median relative loss changes are $-5.4\%$ and $+6.6\%$, respectively. Adam, the finite step size, and the implementation's additional anchor outside the capped channels separate the actual update from the Euclidean step in Eq.~\eqref{eq:one-step}; the sign agreement is a diagnostic of local alignment, not a verification of that identity for Adam.

\paragraph{Sepsis: entrywise check.}
We use the fixed-memory retention fork of Appendix~\ref{app:sepsis}: 24 seeds, four fractions of stored-state exposure, and $1{,}600$ updates on normal-oxygen admissions after the fork. As specified in Appendix~\ref{app:impl}, the retention target $m_j$ is the verified-action-set probability at the common fork policy. We reconstruct this fork memory loss from the terminal policy and stored targets and weights. The common weight normalization cancels in $L_{\chP}/a_j$. The 287 stored entries give $1{,}148$ entry--fork records across the four fractions. At the end of the fork, the verified-action-set probability falls short of its target in 87 of them, by at most $0.032$. These records describe retention at the end of the fork, not the probabilistic installation or retention conditions of Proposition~\ref{prop:regional}.

\paragraph{Scope.}
Table~\ref{tab:theory-checks} is a post-hoc comparison, not a pre-registered test of four arena-level performance predictions. The maze binding rates describe how often one hypothesis of the full-budget direction statement holds. They do not establish the corresponding direction for the actual Adam step. Execution logs do not resolve the required one-step comparison. None of these checks establishes a budget threshold or the uniform regional conditions of Proposition~\ref{prop:regional}.
\endgroup

\end{document}